\documentclass{article}
\usepackage[T1]{fontenc}
\usepackage{graphicx}
\usepackage{hyperref}

\usepackage[preprint]{icml2027}
\usepackage{amsmath,amssymb,amsthm}
\newtheorem{theorem}{Theorem}
\newtheorem{lemma}{Lemma}
\icmltitlerunning{Terminal and Periodic Extrapolation in Gradient Descent}

\begin{document}
\twocolumn[
\icmltitle{Terminal and Periodic Extrapolation in Gradient Descent}
\begin{icmlauthorlist}
\icmlauthor{Kang Liu}{xjtu,cfar}
\end{icmlauthorlist}
\icmlaffiliation{xjtu}{School of Future Technology, Xi'an Jiaotong University, Xi'an, China}
\icmlaffiliation{cfar}{Centre for Frontier AI Research (CFAR), Agency for Science, Technology and Research (A*STAR), Singapore}
\icmlcorrespondingauthor{Kang Liu}{kanyo@foxmail.com}
\icmlkeywords{gradient descent, extrapolation, smooth convex optimization, worst-case analysis}
\vskip 0.3in
]
\printAffiliationsAndNotice{}

\begin{abstract}
Gradient evaluations often dominate the computational cost of first-order optimization. A simple way to make further progress without additional evaluations is to extrapolate along the displacement accumulated over several gradient descent (GD) steps. We study how much this free step is worth and how its value depends on when it is taken. For smooth convex objectives, we measure the gain by the number of additional steps ordinary GD would need to match the worst-case gradient norm guarantee. We show that the optimal gain from extrapolating once along the full displacement vanishes in two or more dimensions as the gradient budget grows. Even deterministic postprocessing of the entire GD trajectory can guarantee only a bounded gain. Extrapolating during the run, however, changes where subsequent gradients are evaluated. We establish conditions under which the gains from successive extrapolations add exactly, eventually surpassing the limits of postprocessing. This leads to a periodic extrapolation algorithm that provably improves upon GD at the same step size without prior knowledge of the gradient budget.
\end{abstract}

\section{Introduction}\label{sec:intro}

Gradient descent (GD) is a fundamental first-order method in machine learning and large-scale optimization \citep{nesterov2004,bottou2018}. Consider a convex function with an \(L\)-Lipschitz gradient, and let \(x_N\) be the \(N\)th iterate of fixed-step GD starting from \(x_0\). A natural alternative to returning \(x_N\) is to move farther along the displacement \(x_N-x_0\) \citep{luner2025}, yielding
\begin{small}
\begin{equation}
    z_c:=x_0+c(x_N-x_0),~~ c\ge 1.
    \label{eq:terminal-output}
\end{equation}
\end{small}We call this operation \emph{extrapolation}. Computing \(z_c\) requires no additional gradient evaluations, yet a suitable choice of \(c\) can strictly improve the worst-case bound on the output gradient norm. We measure this improvement in \emph{equivalent steps}. A gain of one equivalent step means that, with \(N\) gradient evaluations, we match the worst-case guarantee of ordinary GD after \(N+1\) evaluations at the same step size. This measure also admits fractional gains.

We first consider extrapolating once, at the end of the run. This \emph{terminal extrapolation} uses only the two endpoints of the trajectory. For every fixed step size in \((0,2/L)\), we show that the optimal gain depends fundamentally on the dimension. In one dimension, the gain approaches a positive constant as \(N\) grows. In two or more dimensions, it vanishes even when the coefficient is chosen optimally in advance for each budget. Access to intermediate iterates can prevent this decay. For instance, extrapolating along the displacement of the last two steps can yield a constant gain for all sufficiently large budgets. Nevertheless, even a deterministic rule using the entire history of function values and gradients to select any output point can guarantee only a bounded gain, regardless of how long GD runs.

\begin{figure}[h]
\centering
\includegraphics[width=0.9\columnwidth]
{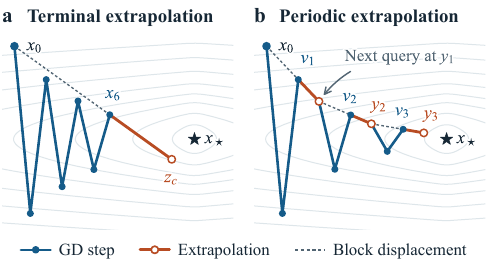}
\caption{Terminal and periodic extrapolation with six gradient queries. Both use the same step size and coefficient.}
\label{fig:intro-mechanism}
\end{figure}

The limitation of such postprocessing is that it leaves the entire sequence of gradient queries unchanged. Extrapolating during the run allows us to evaluate the next gradient at the extrapolated point. This observation motivates \emph{periodic extrapolation}. After each block of GD steps, we extrapolate along the block displacement and use the resulting point to start the next block. Figure~\ref{fig:intro-mechanism} illustrates the two mechanisms under the same gradient budget. We prove that, for suitable coefficients, the gains in equivalent steps add exactly across blocks, even when the blocks differ in length. Moreover, in two or more dimensions, sufficiently long blocks can individually attain the optimal terminal gain for their length to leading order. Repeating a fixed block with a positive gain therefore yields a cumulative gain that grows linearly with the number of blocks and eventually exceeds what any deterministic postprocessing rule can guarantee from the original GD trajectory. This linear accumulation improves the constant in the \(O(1/N)\) worst-case gradient norm bound \citep{THG,chikhi}.

At larger step sizes, a coefficient suitable for repeated extrapolation may be too aggressive for the first few iterations. Early iterates can oscillate, in which case extrapolating immediately may increase the worst-case gradient norm. We derive an explicit extrapolation rule for any fixed period. The prescribed step size determines how long to run ordinary GD before activating feedback, while the step size and period together determine how far to extrapolate. The resulting algorithm requires no advance knowledge of the query budget and strictly improves on the worst-case guarantee of GD at the end of every complete cycle after warm-up. For two-step cycles, a sharper analysis allows a larger extrapolation coefficient and greater gain per cycle.

\vspace{-0.4cm}

Our main contributions are as follows.

\begin{enumerate}

\item \textbf{Optimal terminal gains}
(Section~\ref{sec:terminal}).
We determine the sharp asymptotic gain from terminal extrapolation for every fixed step size in \((0,2/L)\) and characterize its dependence on dimension and step size.

\item \textbf{Additivity of periodic gains}
(Section~\ref{sec:feedback}).
We establish sharp worst-case bounds for periodic extrapolation and identify conditions under which gains add exactly across blocks. Repeating a block with a fixed positive gain under these conditions eventually surpasses the limits of deterministic postprocessing.

\item \textbf{A budget-independent algorithm}
(Section~\ref{sec:general}).
We derive an explicit extrapolation rule for any fixed period and stable step size, with sharper guarantees for two-step cycles. We establish convergence of the iterates and show that periodic extrapolation with a fixed period and coefficient preserves the standard stationarity rate of SGD under suitable step sizes.

\end{enumerate}

\section{Related Work}\label{sec:related}

\subsection{Extrapolation and Feedback}

Extrapolation is a classical technique for accelerating the convergence of iterative methods. In optimization, it can improve an estimate by combining iterates from a single trajectory \citep{rna} or estimates obtained at different iteration budgets \citep{bach2021}. Extrapolated estimates can also be fed back into the iteration, as in Anderson acceleration \citep{anderson1965} and online regularized nonlinear acceleration \citep{onlineRNA}.

A particularly simple form of feedback operates on the displacement accumulated over several updates. In fixed-point theory, \citet{cegielski2012} study extrapolation after a cycle of operators and establish convergence guarantees. Related mechanisms appear in machine learning. Lookahead \citep{lookahead} interpolates between the endpoints of a block of optimization steps, whereas FedExP \citep{fedexp} extrapolates aggregated local updates in federated learning. For \(1<c<2\), two-step extrapolation also coincides with the two-stage Runge--Kutta--Chebyshev recurrence of \citet{rkcd} under suitable parameter choices. How much feedback can gain over postprocessing a completed trajectory under the same gradient budget remains open.

\subsection{Worst-Case Analysis of Gradient Descent}

Performance estimation \citep{DT} and smooth convex interpolation \citep{THG} provide a framework for deriving sharp finite-step guarantees for first-order methods. Within this framework, \citet{luner2025} show that extrapolating along the full displacement of GD can improve the worst-case objective error by the equivalent of a growing number of additional GD steps. For the gradient norm, their numerical results suggest that the optimal coefficient can exceed the threshold up to which a Huber function attains the worst case, leaving the sharp asymptotic gain undetermined.

Recent work has also established how sharp guarantees compose across sequences of gradient updates \citep{gsw,chikhi}. While these results concern the design and analysis of step-size schedules, periodic extrapolation introduces a different composition problem: determining when the gains obtained from individual blocks are preserved and accumulated through feedback.

\section{Problem Setup}\label{sec:setup}

We consider a convex function \(f\colon\mathbb R^d\to\mathbb R\) with an \(L\)-Lipschitz gradient. Assume that \(f\) has a minimizer \(x_\star\) and that \(\|x_0-x_\star\|\le D\), where \(L,D>0\) and \(\|\cdot\|\) denotes the Euclidean norm. We write \(f_\star:=f(x_\star)\). Given a budget of \(N\) gradient queries, our primary performance measure is the worst-case gradient norm \(\sup_{f,x_0}\|\nabla f(z)\|\)
at the output \(z\), where the supremum ranges over all functions and initial points satisfying these assumptions. The gradient at the output is used only for evaluation and need not be queried by the algorithm.

Our baseline is ordinary GD with a fixed step size \(h/L\), where \(0<h<2\). Starting from \(x_0\), it generates \(N\) iterates via
\(x_{i+1}:=x_i-\frac{h}{L}\nabla f(x_i), ~ i=0,\ldots,N-1.\)
These \(N\) queries occur at \(x_0,\ldots,x_{N-1}\). The endpoint \(x_N\) is determined by the last update, and its function value and gradient are not part of the query record. Our primary comparison fixes both the GD step size and the gradient budget.

\paragraph{Terminal postprocessing and periodic feedback.}
We distinguish two ways of using the available gradient queries. Under \emph{terminal postprocessing}, all query points coincide with those of ordinary GD, and the output is chosen after the run. Terminal extrapolation in~\eqref{eq:terminal-output} is one example. More generally, a deterministic rule may use the known parameters \(L,D,h,N\) and the complete record
\begin{small}
\[
    \mathcal T_N
    :=\bigl((x_i,f(x_i),\nabla f(x_i))\bigr)_{i=0}^{N-1}
\]
\end{small}to return any point in \(\mathbb R^d\) without an additional query. Neither \(x_\star\) nor \(f_\star\) is known.

Under \emph{periodic feedback}, we divide the updates into blocks. Let \(y_0\) denote the point at which periodic feedback begins, with \(y_0=x_0\) if no warm-up is used. In block \(j\), we take \(k_j\) ordinary GD steps from \(y_{j-1}\) to reach \(v_j\) and then compute
\begin{small}
\begin{equation}
    y_j:=y_{j-1}+c_j(v_j-y_{j-1}),
    ~~ c_j\ge 1.
    \label{eq:feedback-update}
\end{equation}
\end{small}The next block makes its first gradient query at \(y_j\). The block lengths and extrapolation coefficients are specified in advance and may vary across blocks. When \(k_j=k\) for all \(j\), we call \(k\) the \emph{period} and each block a \emph{cycle}. Setting \(c_j=1\) recovers an ordinary GD block. Both approaches use the same gradient budget, but feedback allows extrapolation to influence subsequent gradient queries.

\paragraph{Equivalent steps.}
For every fixed \(h\in(0,2)\), the exact worst-case gradient norm of ordinary GD is
\begin{small}
\begin{equation}
    \sup_{f,x_0}\|\nabla f(x_N)\|
    =\frac{LD}{1+hN}
    \label{eq:gd-baseline}
\end{equation}
\end{small}for all sufficiently large \(N\). More precisely, this expression holds whenever \(|1-h|^N(1+hN)\le 1.\)
Appendix~\ref{app:prelim} derives the upper bound from the history inequality of \citet[Eq.~(5)]{chikhi} by rescaling the objective and shows that a one-dimensional Huber function attains equality. For \(h\in(0,1]\), the condition holds for every \(N\ge 1\).

Whenever~\eqref{eq:gd-baseline} holds, we say that a method gains \(a\) \emph{equivalent steps} over ordinary GD if its exact worst-case gradient norm at the same budget satisfies
\begin{small}
\begin{equation}
    \sup_{f,x_0}\|\nabla f(z)\|
    =\frac{LD}{1+h(N+a)}.
    \label{eq:equivalent-steps}
\end{equation}
\end{small}Extending~\eqref{eq:gd-baseline} to real step counts allows for fractional gains, with \(a>0\) indicating a strictly better worst-case guarantee at the same query budget.

\paragraph{The potential gain from extrapolation.}
To see where an improvement might come from, consider a block of \(k\) GD steps along which all queried gradients equal a common vector \(g\). The displacement of ordinary GD is then \(-hkg/L\). Extrapolating by a factor of \(c\) gives a displacement of \(-hckg/L\), exactly what \(ck\) steps would produce if the gradient remained constant. This suggests a gain of \(k(c-1)\) equivalent steps without additional evaluations.

Two difficulties arise when the gradients vary along the trajectory. First, the accumulated displacement may become poorly aligned with the negative gradient at the endpoint, limiting how far one can extrapolate. Second, even if extrapolation improves the worst-case gradient norm of a single block, this guarantee alone does not determine how well the next block will perform. The next block starts at a new point whose distance to a minimizer also matters. Establishing that gains accumulate therefore requires a guarantee that carries information from one block to the next.

\section{Optimal Gains of Terminal Extrapolation}\label{sec:terminal}

For a single extrapolation along the full displacement, the constant-gradient calculation in Section~\ref{sec:setup} suggests a gain of \(\alpha:=N(c-1)\) steps. We seek the largest gain we can guarantee when the gradients vary.

Fix \(0<h<2\). In~\eqref{eq:terminal-output}, we allow \(c\) to depend on the budget \(N\) but require it to be chosen before observing the trajectory. Let \(W_{N,h,d}(c):=\sup_{f,x_0}\frac{\|\nabla f(z_c)\|}{LD}.\)
At budgets for which~\eqref{eq:gd-baseline} holds, the optimal gain in equivalent steps is
\begin{small}
\begin{equation}\label{eq:optimal-gain}
 E_{N,d}(h):=\frac{1}{h}
 \left(\frac{1}{\inf_{c\ge1}W_{N,h,d}(c)}-1\right)-N .
\end{equation}
\end{small}

\begin{theorem}[Optimal terminal gain]\label{thm:terminal}
For every fixed \(h\in(0,2)\), as \(N\to\infty\),
\begin{small}
\[
 \begin{aligned}
 E_{N,1}(h)&\longrightarrow \frac{\min\{1,2-h\}}{h},\\
 E_{N,d}(h)&\sim \frac{C_h}{\sqrt{\log N}}
                 ~~(d\ge2\text{ fixed}),
 \end{aligned}
\]
\end{small}where \(C_h:=1/h\) for \(0<h\le1\) and
\(C_h:=\sqrt{2/h-1}\) for \(1<h<2\).
\end{theorem}

The proof treats \(d=1\) in Appendix~\ref{sec:scalar} and \(d\ge2\) in Appendices~\ref{app:attain} and~\ref{sec:plane}.

At the standard step size \(1/L\), the optimal gain approaches one step on the line and vanishes even in the plane. Changing the step size changes the constants but preserves this distinction. On the line, gradients can reverse sign when an iterate crosses a minimizer. In the plane, gradients can turn gradually over the course of the run, so the full displacement can be poorly aligned with the negative gradient at the endpoint.

\subsection{The Huber Bound}\label{sec:attainable}

The constant-gradient trajectory of Section~\ref{sec:setup} can occur on a smooth convex objective. Normalize \(L=D=1\), take \(x_0=1\), and place a minimizer at zero. If all queries and the output have derivative \(q>0\), then \(z_c=1-hcNq\). Smoothness requires \(z_c\ge q\). The largest possible \(q\) therefore satisfies \(1-hcNq=q\).

Equality requires the derivative to grow at unit rate from zero to \(q\) and then stay constant up to \(x_0\). This gives the Huber function \(\phi_q\) with derivative
\(\phi_q'(x):=\max\{-q,\min\{x,q\}\}\). With \(q=1/(1+hcN)\), every query lies on the linear part and the output lands exactly at the junction \(z_c=q\). Embedding this example along one coordinate gives
\begin{small}
\begin{equation}\label{eq:huber-bound}
 W_{N,h,d}(c)\ge \frac{1}{1+hcN}.
\end{equation}
\end{small}Thus \(\alpha=N(c-1)\) is an upper bound on the gain at any prescribed \(c\). Whenever equality holds in~\eqref{eq:huber-bound}, this gain is realized in the worst case.

\paragraph{Overshooting in one dimension.}
Increasing \(c\) lowers the Huber bound but can carry the output past a minimizer. For \(h\le1\), the largest overshoot occurs on the quadratic \(f(x)=x^2/2\), where \(x_N=(1-h)^N\). To examine a potential gain of \(\alpha\) steps, fix \(\alpha>0\) and set \(c:=1+\alpha/N\). The output gradient norms on both examples are of order \(1/N\). Multiplying by \(N\) gives
\begin{small}
\[
    N|f'(z_c)|\longrightarrow\alpha~
        \text{(quadratic)},~~
    \frac{N}{1+hcN}\longrightarrow\frac{1}{h}~
        \text{(Huber)}.
\]
\end{small}For \(\alpha>1/h\), the quadratic alone rules out an improvement over ordinary GD for all sufficiently large \(N\).

For \(h>1\), the last GD update can itself cross the minimizer. Take \(f'(x)=\min\{x,q\}\) with \(q=1/[1+h(N-1)]\). The first \(N-1\) steps reach \(q\), and the last step takes the iterate to \(-(h-1)q\). Extrapolation extends this overshoot. Now \(N|f'(z_c)|\) tends to \(\alpha+(h-1)/h\), which reaches the Huber limit \(1/h\) at \(\alpha=(2-h)/h\). Optimizing the exact one-dimensional curves in Proposition~\ref{prop:scalar} shows that both thresholds are asymptotically attainable.

\subsection{The Effect of Changing Direction}\label{sec:planar}

In higher dimensions we need two comparisons. First, we identify a range of coefficients for which the Huber example attains the worst case. Beyond this range, the worst-case gradient norm may exceed the Huber value at the same \(c\) and still improve on the best guarantee within the range. This is possible because the Huber bound in~\eqref{eq:huber-bound} continues to decrease with \(c\). To control the optimum over \emph{all} coefficients, we also compare larger extrapolations directly with ordinary GD.

\begin{lemma}[Two comparisons for terminal extrapolation]\label{lem:huber}
Fix \(d\ge2\), \(0<h<2\), and \(0<a<C_h<b\). For all sufficiently large \(N\), writing \(\alpha=N(c-1)\), we have
\begin{small}
\[
\begin{aligned}
0\le\alpha\le\frac{a}{\sqrt{\log N}}
 &\ \Longrightarrow\ W_{N,h,d}(c)=\frac{1}{1+hcN},\\
\alpha\ge\frac{b}{\sqrt{\log N}}
 &\ \Longrightarrow\ W_{N,h,d}(c)>\frac{1}{1+hN}.
\end{aligned}
\]
\end{small}At \(h=1\), for every \(N\ge1\) there is a threshold \(a_N>0\) such that equality in~\eqref{eq:huber-bound} holds if and only if \(0\le\alpha\le a_N\), with \(a_N\sqrt{\log N}\to1\).
\end{lemma}

For the first comparison, we apply the uniform bound in Proposition~\ref{ap:long} (Appendix~\ref{app:attain}) to the entire run as a single block. Smooth convex interpolation \citep{THG} limits how far the accumulated displacement can deviate from the displacement we would obtain by taking the same number of steps with the gradient fixed at its endpoint value. Bounding the squared deviation introduces a harmonic sum over the trajectory. The resulting term scales as \(\alpha^2\log N\), which explains the critical scale \(1/\sqrt{\log N}\).

For the second comparison, Appendix~\ref{sec:plane} constructs a planar objective whose gradients turn enough along the trajectory to make larger extrapolations detrimental. The Huber derivative is the projection onto an interval. Replacing the interval by a convex polygon in the plane lets the projected gradients turn along its edges. Choosing the edges appropriately realizes the required sequence of gradients on a single smooth convex objective. At \(h=1\), Appendix~\ref{app:terminal} proves the finite-budget statement and characterizes \(a_N\) by the scalar equation~\eqref{eq:huber-root}.

By the first comparison, choosing \(\alpha=a/\sqrt{\log N}\) realizes the full gain of \(\alpha\) steps. The second rules out all \(\alpha\ge b/\sqrt{\log N}\) in~\eqref{eq:optimal-gain}, and the Huber example bounds every remaining gain by \(\alpha\). Thus, for all sufficiently large \(N\), \(a\le\sqrt{\log N}\,E_{N,d}(h)\le b.\)
Letting \(a\uparrow C_h\) and \(b\downarrow C_h\) yields the higher-dimensional limit in Theorem~\ref{thm:terminal}.

\section{Fixed Trajectories and Periodic Feedback}\label{sec:feedback}

Theorem~\ref{thm:terminal} considers a single displacement on a fixed GD trajectory. We first allow the output to depend on the entire trajectory. We then let the extrapolated point determine the next query, keeping the step size and query budget fixed.

\subsection{The Limit of Postprocessing}\label{sec:record}

Even the complete record \(\mathcal T_N\) can leave two objectives indistinguishable. They may agree in value and gradient at every query yet have minimizers far enough apart that no single output has a small gradient on both.

\begin{lemma}[Complete GD record]\label{lem:record}
Fix \(0<h<2\). For any deterministic rule \(\mathcal A\) that returns an arbitrary point using only \(\mathcal T_N\) and the known parameters, in every dimension and for every \(N\ge1\),
\begin{small}
\begin{equation}\label{eq:record-bound}
 \sup_{f,x_0}\|\nabla f(\mathcal A(\mathcal T_N))\|
 \ge \frac{LD}{1+hN+(2-h)} .
\end{equation}
\end{small}
\end{lemma}

Appendix~\ref{app:record} proves Lemma~\ref{lem:record} in arbitrary dimension. To see how the ambiguity arises on the line, take \(L=D=1\), \(x_0=0\), and \(g=1/[3+h(N-1)]\). Translate two copies of \(\phi_g\) so their minimizers are \(-1\) and \(-1+2g\). Shift their values vertically so their right linear pieces coincide. The last query is at \(-(N-1)hg=-1+3g\), exactly where the common linear piece begins. All \(N\) observations are identical. The rule must return the same point on both functions, at distance at least \(g\) from one minimizer and hence with gradient magnitude \(g\) on that function.

At budgets satisfying~\eqref{eq:gd-baseline}, each additional GD step increases the denominator by \(h\). Thus the gain is at most
\begin{small}
\begin{equation}\label{eq:record-cap}
 B_h:=\frac{2-h}{h}.
\end{equation}
\end{small}At \(h=1\), this gives the one-step limit. Appendix~\hyperref[pf:scalar-rule]{\ref*{app:record}} gives a rule that attains it on the line. Its construction uses the ordering of points in one dimension.

\subsection{Additivity Across Blocks}\label{sec:additivity}

Now let each block start at the previous extrapolated point. After \(n\) ordinary GD steps and \(m\) blocks of~\eqref{eq:feedback-update}, write
\(N:=n+\sum_{j=1}^m k_j,~~ \alpha_j:=k_j(c_j-1).\)
Here \(n=0\) means immediate feedback. The Huber example limits the total gain to \(\sum_j\alpha_j\). Attaining this sum requires each block to preserve all earlier gains.

\begin{theorem}[Additivity of periodic gains]\label{thm:additive}
Fix \(0<h<2\). Under any of the following schedules, the gain after \(m\) blocks is exactly
\begin{small}
\begin{equation}\label{eq:additive-gain}
 A_m=\sum_{j=1}^m k_j(c_j-1).
\end{equation}
\end{small}
\begin{itemize}
\item \emph{Long blocks.} Fix \(0<a<C_h\). With \(n=0\), it suffices that every \(k_j\) is sufficiently large (depending only on \(h\) and \(a\)) and \(0\le\alpha_j\le a/\sqrt{\log k_j}\).
\item \emph{Arbitrary lengths.} After any positive even number \(n\) of ordinary GD steps satisfying \(|1-h|^n(1+hn)\le1\), it suffices that \(0\le\alpha_j\le B_h/(5\sqrt{k_j})\). For \(h\le1\), this condition also permits \(n=0\).
\item \emph{Standard step size.} At \(h=1\), one may start immediately with \(0\le\alpha_j\le a_{k_j}\) from Lemma~\ref{lem:huber}.
\end{itemize}
In each case, putting \(S_m:=h(N+A_m)\), the exact worst-case values in every dimension are
\begin{small}
\begin{equation}\label{eq:periodic-bounds}
\begin{aligned}
 \sup_{f,x_0}\|\nabla f(y_m)\|&=\frac{LD}{1+S_m},\\
 \sup_{f,x_0}(f(y_m)-f_\star)&=\frac{LD^2}{2+4S_m}.
\end{aligned}
\end{equation}
\end{small}
\end{theorem}

The proof in Appendix~\ref{app:blocks} shows how the leading constant \(C_h\) in Theorem~\ref{thm:terminal} carries over to the long-block schedule. For \(d\ge2\), choose \(\alpha_j=a/\sqrt{\log k_j}\) in the long-block schedule. The fraction of the optimal terminal gain contributed by block \(j\) is
\begin{small}
\[
    \frac{\alpha_j}{E_{k_j,d}(h)}
    =\frac{a}{C_h}+o(1)
    ~~ (k_j\to\infty).
\]
\end{small}By choosing \(a\) close to \(C_h\), we can retain nearly all of the optimal gain from extrapolating each block alone. Proposition~\ref{pr:test} yields the sufficient bound for arbitrary block lengths, which need not be tight.

\paragraph{Accumulating progress.}
A single-block gradient bound depends on the distance to a minimizer at the start of the block. It gives no direct control of this distance at the next starting point. We track the distance, objective error, and gradient norm together. In units where \(L=D=1\), \(x_\star=0\), and \(f_\star=0\), define
\begin{small}
\begin{equation}\label{eq:potential}
 \Phi_t(x):=\|x\|^2+2t f(x)+t(t+1)\|\nabla f(x)\|^2.
\end{equation}
\end{small}The index \(t\) measures accumulated progress, with \(h\) units per equivalent GD step. A block of \(k\) ordinary steps with a gain of \(k(c-1)\) extra steps should therefore advance the index by \(hk+hk(c-1)=hck\). For a block starting at \(x\) and ending at the extrapolated point \(z\), we establish
\begin{small}
\begin{equation}\label{eq:block-shift}
    \Phi_{t+hck}(z)\le\Phi_t(x).
\end{equation}
\end{small}Appendix~\ref{app:blocks} verifies~\eqref{eq:block-shift} at the indices reached by each schedule in Theorem~\ref{thm:additive}. Starting from \(\Phi_{hn}(y_0)\le1\), each block advances the index by \(hck\) while preserving the contributions of all earlier blocks. Thus \(\Phi_{S_m}(y_m)\le1\). Since \(\Phi_t(x)\ge(1+t)^2\|\nabla f(x)\|^2\), the gradient bound follows. The same potential also controls the objective error, as shown in~\eqref{ap:readout} after rescaling.

For any given \(m\), a single Huber function with slope \(1/(1+S_m)\) keeps every query on its linear piece and attains the gradient bound at \(y_m\). A slope of \(1/(1+2S_m)\) attains the objective bound (Appendix~\hyperref[pf:sharpness]{\ref*{app:prelim}}).

\subsection{Separation in Six Queries}\label{sec:separation}

By~\eqref{eq:record-bound} and~\eqref{eq:periodic-bounds}, feedback guarantees a strictly smaller worst-case gradient norm than any deterministic output rule on the original GD record whenever \(A_m>B_h\). At \(h=1\), consider blocks of two steps. To exceed one step in three blocks, we need \(2(c-1)>1/3\). The threshold in Lemma~\ref{lem:huber} satisfies \(2/5<a_2<1/2\) (Appendix~\hyperref[pf:pair-interval]{\ref*{app:terminal}}). Extending each displacement by one fifth gives \(c=6/5\) and \(2(c-1)=2/5\), meeting both requirements.

Extrapolating only the last pair gains \(2/5\) of a step for every \(N\ge2\) (Appendix~\hyperref[pf:last-pair]{\ref*{app:blocks}}). Repeating the operation gains \(2/5\) per pair. At two queries, both rules return the same point. If the run continues, the terminal rule makes its third query at \(x_2\), whereas periodic feedback makes it at \(x_0+(6/5)(x_2-x_0)\). After six queries, feedback gains \(6/5\) steps and exceeds the one-step limit. This accumulation improves the constant in \(O(1/N)\) bound at step size \(1/L\).

\section{Extrapolation Algorithm}\label{sec:general}

To turn Theorem~\ref{thm:additive} into an algorithm, we fix a period \(k\) and use the same coefficient after each block. For \(0<h<2\), the warm-up length depends only on \(h\), and the coefficient depends on \(h\) and \(k\). Neither requires advance knowledge of the query budget.

\subsection{A Prescribed Warm-up}

The starting time matters when a GD step crosses a minimizer. A quadratic and a Huber function illustrate the two regimes that determine our warm-up.

Normalize \(L=D=1\) and consider ordinary GD starting at \(1\) on two examples. On the quadratic \(f(x)=x^2/2\), the gradient norm after \(n\) steps is \(|1-h|^n\). For \(h\) close to \(2\), the iterates alternate across zero and this term decays slowly. On a Huber function with threshold \(1/(1+hn)\), the gradient norm at the same budget is \(1/(1+hn)\).

Following the arbitrary-length condition in Theorem~\ref{thm:additive}, we choose the first positive even budget at which the gradient norm on the quadratic is no larger than the Huber value. This gives
\begin{small}
\begin{equation}\label{eq:warmup}
    n_h:=\min\{n\in\{2,4,\ldots\}: |1-h|^n(1+hn)\le1\}.
\end{equation}
\end{small}This length is finite for every \(0<h<2\) (Appendix~\ref{app:prelim}), with \(n_h=2\) for \(h\le3/2\) (Appendix~\hyperref[pf:start]{\ref*{app:general}}). It depends only on the step size and provides a sufficient, though potentially nonminimal, warm-up for the rules below.

\subsection{Arbitrary Periods}\label{sec:arbitrary-periods}

Fix any period \(k\ge1\). After the prescribed warm-up, Theorem~\ref{thm:additive} guarantees that the gains add exactly whenever \(k(c-1)\le\frac{B_h}{5\sqrt{k}}.\)
Taking the largest coefficient certified by this condition gives
\begin{small}
\begin{equation}\label{eq:period-coefficient}
    c_{h,k}
    :=1+\frac{B_h}{5k^{3/2}}
    =1+\frac{2-h}{5hk^{3/2}}.
\end{equation}
\end{small}

\paragraph{The algorithm.}
Take \(n_h\) ordinary GD steps of size \(h/L\) and set \(y_0:=x_{n_h}\). In each subsequent cycle \(r\ge1\), take \(k\) GD steps at the same step size from \(y_{r-1}\) to \(v_r\), then set
\begin{small}
\(
    y_r:=y_{r-1}+c_{h,k}(v_r-y_{r-1}).
\)
\end{small}Start the next cycle at \(y_r\). Once the step size and period are specified, both the warm-up length and the extrapolation coefficient are fixed. Extrapolation requires no additional gradient evaluation.

\paragraph{Accumulated gains.}
After \(r\) complete cycles, the total number of gradient evaluations and the cumulative gain are
\begin{small}
\begin{equation}\label{eq:period-gain}
    N=n_h+rk,~~
    A_r=\frac{rB_h}{5\sqrt{k}}.
\end{equation}
\end{small}The exact worst-case gradient norm and objective error follow from~\eqref{eq:periodic-bounds} with \(S_r=h(N+A_r)\). Every complete cycle therefore yields a strict improvement over ordinary GD at the same step size and budget. Moreover, \(A_r>B_h\) whenever \(r>5\sqrt{k}.\)
Thus, for every fixed period, sufficiently many cycles yield a strictly smaller worst-case gradient norm than any deterministic postprocessing of the original GD trajectory can guarantee.

\subsection{Sharper Guarantees for Two-Step Cycles}
\label{sec:two-step}

For \(k=2\), the general coefficient in~\eqref{eq:period-coefficient} yields a gain of \(B_h/(5\sqrt{2})\) per cycle, requiring eight cycles to exceed \(B_h\). A sharper analysis of two-step blocks allows a larger coefficient under the same warm-up.

By~\eqref{eq:additive-gain}, a two-step block contributes \(2(c-1)\) equivalent steps when the gains add. To exceed the bound in~\eqref{eq:record-cap} in three cycles, we target half of \(B_h\) per cycle. This gives
\begin{small}
\begin{equation}\label{eq:general-coefficient}
    2(c_h-1)=\frac{B_h}{2},~~
    c_h:=1+\frac{2-h}{4h}.
\end{equation}
\end{small}

Applying this coefficient immediately can worsen the guarantee. Take \(L=D=1\), \(h=3/2\), and the Huber function \(\phi_{2/5}\). Starting at \(1\), GD visits \(2/5\) and then \(-1/5\). The second update has already crossed the minimizer. With \(c_h=13/12\), extrapolation takes the output to \(-3/10\). Its gradient norm is \(0.30\), above the worst-case GD value of \(0.25\) at the same budget.

\begin{theorem}[Two-step feedback]\label{thm:general}
For every \(0<h<2\), after the warm-up in~\eqref{eq:warmup}, the exact bounds~\eqref{eq:periodic-bounds} hold for any prescribed sequence of two-step coefficients \(1\le c_j\le c_h\). In particular, using \(c_h\) throughout gives, after \(r\ge1\) complete cycles,
\begin{small}
\begin{equation}\label{eq:general-worst-case}
    \begin{aligned}
        N=n_h+2r,~ A_r=\frac{r(2-h)}{2h},~
        S_r=hN+\frac{r(2-h)}{2}.
    \end{aligned}
\end{equation}
\end{small}
\end{theorem}

The proof uses the potential in~\eqref{eq:potential}. Ordinary GD gives \(\Phi_{hn_h}(y_0)\le\Phi_0(x_0)\). For a two-step block, Appendix~\hyperref[pf:pair-shift]{\ref*{app:general}} establishes~\eqref{eq:block-shift} for every \(t\ge hn_h\) and every \(c\in[1,c_h]\). The warm-up thus ensures that the potential inequality holds from the first pair onward, with each subsequent cycle advancing the index by \(2hc\).

With the fixed coefficient in~\eqref{eq:general-coefficient}, the first complete cycle strictly improves on the worst-case guarantee of GD. Two cycles reach the bound \(B_h\) on the gain from postprocessing. From the third cycle onward, at every cycle endpoint the worst-case gradient norm is strictly smaller than any deterministic rule can guarantee from the original GD record at the same step size and budget.

At \(h=1\), two warm-up steps allow \(c_h=5/4\), raising the gain per pair from \(2/5\) to \(1/2\). Including the warm-up, this rule exceeds the one-step limit after eight queries. The immediate rule in Section~\ref{sec:separation} does so after six.

\paragraph{Remark (Relation to the step size).}
When the gradient is constant, extrapolating a two-step displacement by \(c\) produces the same displacement as taking two GD steps of size \(hc/L\). This correspondence extends to the exact worst-case guarantees. Under the assumptions of Theorem~\ref{thm:general}, consider ordinary GD with the same \(n_h\) warm-up steps and a step size of \(hc_j/L\) throughout each subsequent pair \(j\). At every complete cycle, the two methods have identical worst-case gradient norms and objective errors (Appendix~\hyperref[pf:matched]{\ref*{app:general}}). Their query points can differ within a pair, which can lead to different outcomes on individual objectives.

\subsection{Convergence}\label{sec:convergence}

\paragraph{Deterministic gradients.}
For either of the fixed-period rules above, let \(c\) denote the prescribed coefficient. At every complete cycle, \(S_r=hn_h+hc(N-n_h).\)
Since the warm-up length is independent of the budget, both the worst-case gradient norm and the objective error decay as \(O(1/N)\). In particular, the ratio of the worst-case gradient norms of periodic extrapolation and ordinary GD converges to \(1/c\) as \(N\to\infty\).

Proposition~\ref{ap:convprop} in Appendix~\ref{app:conv} establishes convergence of the cycle endpoints and intermediate iterates to a common minimizer. For any fixed period \(k\) and coefficient \(c\ge1\), a sufficient condition is \(k(c-1)<\frac{2-h}{h}.\)
Both prescribed coefficients satisfy this condition even without warm-up. The warm-up serves the stronger purpose of guaranteeing an improvement over GD from the first active cycle.

\paragraph{Stochastic gradients.}
Periodic extrapolation also admits a convergence guarantee for stochastic gradients. Suppose that \(f\) is smooth and bounded below, and that the gradient estimates are conditionally unbiased with variance bounded by \(\sigma^2\). Under the same condition on the period, coefficient, and normalized step size, Proposition~\ref{ap:station} in Appendix~\ref{app:noise} establishes a stationarity bound that also applies to nonconvex objectives.

For \(k\) and \(c\) fixed independently of the budget, choosing \(\eta_N=\Theta(N^{-1/2})\) gives the standard \(O(N^{-1/2})\) rate for the average expected squared gradient norm at the query points. The deterministic two-step coefficient grows as the step size shrinks. With \(h:=L\eta_N\), we have \(hc_h=(3h+2)/4\to1/2\), so the variance term in~\eqref{ap:stationbound} approaches \(\sigma^2\).

The gain at the final output is more sensitive to noise. For smooth convex objectives, Proposition~\ref{prop:chain-noisy-separation} shows that the separation in Section~\ref{sec:separation} persists at finite budgets under the noise condition~\eqref{ap:noisewindow}. The quadratic example in Appendix~\hyperref[pf:noise-example]{\ref*{app:noise}} illustrates how repeated extrapolation can amplify the stationary error under persistent noise.

\section{Numerical Experiments}\label{sec:experiments}

We first quantify how much of the optimal terminal gain can be earned repeatedly across blocks. We then study how the period and the extrapolation coefficient affect progress on individual convex problems, and when this progress translates into fewer gradient calls. Appendix~\ref{app:numerics} reports additional experiments on the timing and strength of feedback, as well as its behavior under stochastic gradients. Code is available at \url{https://github.com/Kanyooo/GDExtrapolation-}.

\subsection{Terminal Gains and Periodic Feedback}

\begin{figure}[h]
\centering
\includegraphics[width=0.9\columnwidth]{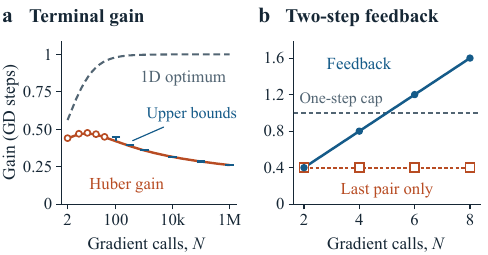}
\caption{Worst-case gains at step size \(1/L\).
\textbf{(a)} Bounds and numerical estimates of the optimal terminal gain for \(d\ge2\).
\textbf{(b)} Terminal and periodic extrapolation with \(c=6/5\), compared with the postprocessing limit.}
\label{fig:mechanism}
\end{figure}

\paragraph{The optimum at finite budgets.}
The orange curve in Figure~\ref{fig:mechanism}(a) shows the gain \(a_N\) obtained at the endpoint of the Huber interval, \(c=1+a_N/N\) (Lemma~\ref{lem:huber}). Its decline alone leaves open how much a larger coefficient might gain. Indeed, at five small budgets, we obtain slightly higher estimates by searching over coefficients and solving a performance estimation problem (PEP) for each one \citep{DT,THG}.

At six budgets from \(100\) to \(10^6\) calls, we bound the optimum over \emph{all} \(c\ge1\) in every dimension \(d\ge2\). Appendix~\ref{app:finite} gives certified bounds
\begin{small}
\[
    L_N\le a_N\le E_{N,d}(1)\le U_N.
\]
\end{small}The blue ticks mark \(U_N\). Even the upper bound at \(N=320\) is below \(0.397\) steps, whereas the Huber endpoint already gives more than \(0.420\) steps at \(N=100\). The same separation holds for each consecutive pair of marked budgets. Thus the optimum itself decreases across these budgets, while the one-dimensional optimum approaches one step. At \(N=10^6\), the gap between the Huber endpoint and the optimum is below \(6\times10^{-6}\) steps.

The same bounds quantify how much of the optimum carries over to repeated blocks. By Theorem~\ref{thm:additive}, using \(c=1+a_k/k\) on every block of length \(k\) adds \(a_k\) steps per block. As the gain per block shrinks, the fraction of the optimal terminal gain that we can guarantee per block grows. Its lower bound \(L_k/U_k\) rises from \(93.45\%\) at \(k=100\) to \(99.997\%\) at \(k=10^6\).

\vspace{-0.4cm}

\paragraph{The effect of feedback.}
Figure~\ref{fig:mechanism}(b) isolates the effect of feedback by fixing the displacement to the last two steps and the coefficient to \(6/5\). The PEP estimates track the two predictions from Section~\ref{sec:separation}. The gain stays at \(0.4\) steps when extrapolation affects only the output and grows by \(0.4\) steps per pair under feedback. At six calls, only feedback exceeds the one-step bound. Appendix~\ref{app:standard-pep} describes the estimates. Appendices~\ref{sec:finite} and~\ref{app:launch} examine terminal extrapolation and periodic feedback at other step sizes.

\subsection{Period Length and Gradient Calls}

We use full gradients for logistic regression on Wisconsin breast cancer data, ridge regression on diabetes data, and softmax regression on handwritten digits \citep{scikit}. For each task, we use five fixed subsets containing \(80\%\) of the data and eight normalized step sizes \(h\) from \(0.5\) to \(1.99\). All methods start at zero and use the same subsets, giving 120 paired settings (Appendix~\ref{app:tasks}).

\paragraph{Period and coefficient.}
Shortening the period in~\eqref{eq:period-coefficient} changes two things at once. Feedback occurs more often, and the rule allows a larger coefficient. To separate these effects, we compare five periods over \(W=160\) calls after the same warm-up. Each period divides \(W\), so every method ends on a complete cycle. At each \(h\), we first use \(c_{h,k}\) and then fix the coefficient at \(c_{h,32}\), the largest value the rule permits for all five periods.

\begin{table}[!htb]
\centering
\caption{Median reduction (\%) in gradient norm relative to GD at \(n_h+160\) calls across 120 settings. The first row uses the coefficient for each period. The second holds it fixed across periods at each step size.}
\label{tab:period}
\small
\renewcommand{\arraystretch}{1.05}
\setlength{\tabcolsep}{2pt}
\begin{tabular*}{\columnwidth}{@{\extracolsep{\fill}}lccccc@{}}
\hline
Period \(k\) & 2 & 4 & 8 & 16 & 32 \\
\hline
Rule \(c_{h,k}\)  & 1.978 & 0.716 & 0.262 & 0.099 & 0.039 \\
Fixed \(c_{h,32}\) & 0.031 & 0.032 & 0.033 & 0.035 & 0.039 \\
\hline
\end{tabular*}
\end{table}
\vspace{-0.2cm}

For a common admissible \(c\), each of the \(W/k\) blocks contributes \(k(c-1)\) equivalent steps. The total worst-case gain \(W(c-1)\) is therefore independent of \(k\), although the trajectories can differ. With \(c_{h,k}\), shorter periods gave larger reductions in gradient norm in all 120 settings (Table~\ref{tab:period}). Fixing the coefficient reversed the ordering in every setting, but the median absolute difference between \(k=2\) and \(k=32\) fell from \(1.94\) to \(0.0036\) percentage points. Thus the advantage of short periods on these problems largely disappeared once we held the coefficient fixed.

\paragraph{Calls to a common target.}
For two-step cycles we now use the sharper coefficient \(c_h\) from Theorem~\ref{thm:general}. In each setting, the target is the gradient norm attained by GD after \(n_h+W\) calls, with \(W=40\) or \(160\). We evaluate outputs offline at every even budget and record the first time each method reaches or falls below this target.

We compare the prescribed rule with ordinary GD and two variants keeping \(c_h\) fixed. One extrapolates only the last pair at each checkpoint, and the other starts feedback immediately. A fourth control runs GD at \(h/L\) during warm-up, then switches to \(hc_h/L\). This matches the displacement of two-step feedback under a constant gradient.

\begin{table}[!htb]
\centering
\caption{Calls to target in 120 paired settings per budget. Each row compares two-step feedback after warm-up with one control. For example, at \(W=40\), feedback needed fewer calls than GD in 75 settings and tied it in 45.}
\label{tab:crossings}
\small
\renewcommand{\arraystretch}{1.05}
\setlength{\tabcolsep}{1.5pt}
\begin{tabular*}{\columnwidth}{@{\extracolsep{\fill}}lccc@{\hspace{9pt}}ccc@{}}
\hline
& \multicolumn{3}{c}{\(W=40\)} & \multicolumn{3}{c}{\(W=160\)} \\
\cline{2-4}\cline{5-7}
Control & Fewer & Same & More & Fewer & Same & More \\
\hline
GD at \(h/L\) & 75 & 45 & 0 & 105 & 15 & 0 \\
Last pair only & 75 & 45 & 0 & 105 & 15 & 0 \\
No warm-up & 0 & 105 & 15 & 0 & 100 & 20 \\
GD at \(hc_h/L\) & 20 & 100 & 0 & 5 & 115 & 0 \\
\hline
\end{tabular*}
\end{table}
\vspace{-0.2cm}

Extrapolating only the last pair always reached the target at the same checkpoint as GD. With feedback, median savings relative to GD rose from 2 calls at \(W=40\) to 10 at \(W=160\) (Table~\ref{tab:crossings}). The larger-step GD control tied feedback in 100 and 115 settings, respectively.

\paragraph{From fractional gains to whole cycles.}
Each pair of calls advances the worst-case guarantee by \(2c_h\) equivalent GD steps. To match the guarantee of \(W\) ordinary steps after warm-up, we need \(\lceil W/(2c_h)\rceil\) cycles. This gives a reference saving of \(\Delta_{\mathrm{wc}}(h,W):=W-2\left\lceil\frac{W}{2c_h}\right\rceil.\)
The targets in Table~\ref{tab:crossings} use the observed GD norm on each problem. Even so, the savings matched this reference in 110 of 120 settings at \(W=40\) and all 120 at \(W=160\).

At \(h=1.9\), feedback reduced the gradient norm at both budgets in all 15 settings. Yet it saved a pair of calls only at the longer budget. The rounding in \(\Delta_{\mathrm{wc}}\) explains this pattern. With \(c_h=77/76\), 38 calls after warm-up are worth \(38.5\) GD steps, whereas 158 are worth just over 160.

\paragraph{The role of warm-up.}
Skipping warm-up saved one extra pair in 15 settings at \(W=40\) and 20 at \(W=160\), with ties elsewhere. The protection from warm-up is most visible at short horizons. At \(h=1.5\), immediate feedback on the Huber example in Section~\ref{sec:two-step} exceeds the two-call GD bound by \(20\%\). By the fourth call, the PEP estimates for both starts lie below the GD bound (Appendix~\ref{app:launch}).
\section{Conclusion}
\label{sec:conclusion}

For any fixed step size in \((0,2/L)\), the optimal gain from terminal extrapolation vanishes in two or more dimensions as the query budget grows. Even a deterministic rule with access to the complete GD trajectory can guarantee only a bounded gain. Two objectives can agree in value and gradient at every queried point yet behave differently beyond the observed trajectory. When the extrapolated point becomes the starting point of the next block, the next scheduled gradient query captures the local behavior of the objective at that point. Subsequent iterates adjust accordingly, allowing suitably chosen extrapolation gains to add exactly across blocks, even when their lengths differ. This distinction highlights a degree of freedom in the design of first-order methods. With a fixed gradient budget, the information already obtained can be used both to improve the current output and to decide where to acquire information next.

\section*{AI Use Statement}
The authors conceived the problem, established the core worst-case and periodic extrapolation theory, designed all experiments, and made all final revisions. Large language models were used to assist as follows: Gemini Neon for manuscript polishing and simulated peer review; ChatGPT 6.2-Astra for technical details, the stochastic-gradient extension, and writing most of the experimental code; and ChatGPT 6.3-Astra for proof review and experimental rigor checks. The authors take full responsibility for all content, proofs, code, and results in this paper.

\section*{Impact Statement}
This paper presents theoretical work aimed at advancing the mathematical understanding of extrapolation in gradient descent. Because the study focuses on worst-case optimization theory, it does not directly engage with ethical concerns in physical-world deployments, and we do not foresee specific negative societal impacts that must be highlighted here. While the resulting periodic extrapolation framework has the potential to inform methods that accelerate the training of AI models, the algorithms developed in this work remain preliminary, and their immediate practical impact is limited.
\bibliographystyle{icml2027}
\bibliography{bibo}

\twocolumn
\appendix
\allowdisplaybreaks[2]
\providecommand{\ip}[2]{\langle #1,#2\rangle}
\providecommand{\toprule}{\hline}
\providecommand{\midrule}{\hline}
\providecommand{\bottomrule}{\hline}
\makeatletter
\@ifundefined{proposition}{\newtheorem{proposition}{Proposition}}{}
\makeatother
\numberwithin{equation}{section}
\setlength{\emergencystretch}{1.2em}
\raggedbottom

\makeatletter
\newcommand{\appsection}[1]{%
  \section{#1}\def\@currentlabelname{#1}%
  \Hy@writebookmark{}{\thesection.\space #1}{\@currentHref}{1}{toc}}
\newcommand{\appsubsection}[1]{%
  \subsection{#1}\def\@currentlabelname{#1}%
  \Hy@writebookmark{}{\thesubsection\space #1}{\@currentHref}{2}{toc}}
\makeatother
\pdfbookmark[0]{Appendix contents}{app.contents}
\section*{Appendix Contents}
\begingroup
\setlength{\parindent}{0pt}
\setlength{\parskip}{0pt}
\newcommand{\appgroup}[3]{%
  \par\addvspace{1.7em}%
  \noindent\hyperref[#1]{\bfseries\makebox[1.65em][l]{\ref*{#1}}\nameref*{#1}}%
  \hfill\hyperref[#1]{\bfseries\pageref*{#1}}\par
  \vspace{0.36em}{\color{black!35}\hrule height 0.38pt}\vspace{0.35em}%
  {\small\hyperref[#2]{Section~\ref*{#2}}\hfill\textcolor{black!70}{#3}\par}
  \vspace{0.48em}}
\newcommand{\appitem}[1]{%
  \noindent\hyperref[#1]{\makebox[2.4em][l]{\ref*{#1}}\textcolor{black}{\nameref*{#1}}}%
  \nobreak\hspace{0.45em}{\color{black!40}\dotfill}\hspace{0.35em}%
  \hyperref[#1]{\makebox[1.2em][r]{\pageref*{#1}}}\par
  \vspace{0.6em}}
\appgroup{app:allsteps}{sec:terminal}{Theorem~\ref{thm:terminal} and Lemma~\ref{lem:huber}}
\appitem{app:prelim}
\appitem{sec:scalar}
\appitem{app:attain}
\appitem{sec:plane}
\appitem{app:terminal}

\appgroup{app:feedback}{sec:feedback}{Lemma~\ref{lem:record} and Theorem~\ref{thm:additive}}
\appitem{app:record}
\appitem{app:blocks}

\appgroup{app:rule}{sec:general}{Theorem~\ref{thm:general} and convergence}
\appitem{app:general}
\appitem{app:conv}
\appitem{app:noise}

\appgroup{app:numerics}{sec:experiments}{Figure~\ref{fig:mechanism} and Tables~\ref{tab:period}--\ref{tab:crossings}}
\appitem{app:standard-pep}
\appitem{app:finite}
\appitem{sec:finite}
\appitem{app:launch}
\appitem{app:tasks}
\appitem{app:empirical}
\endgroup
\newpage

\appsection{Terminal extrapolation}\label{app:allsteps}
The proof of Theorem~\ref{thm:terminal} starts with the exact optimum on the line. In higher dimensions we identify coefficients that attain the Huber bound and use a planar construction to rule out larger gains beyond the asymptotic threshold. At the standard step size we determine the exact interval of equality for every budget. We fix \(h\) throughout. Constants in the asymptotic estimates may depend on \(h\) and the margin from the threshold.

\appsubsection{Normalization and sharp GD bounds}\label{app:prelim}
\paragraph{Normalization.}
The change of variables \(u\mapsto[f(x_\star+Du)-f_\star]/(LD^2)\) reduces the deterministic proofs to \(L=D=1\), \(x_\star=0\) and \(f_\star=0\). Gradients have units of \(LD\) and objective errors have units of \(LD^2\). The unit ball constraint applies to the initial point of the run. Subsequent blocks may start outside this ball.

Put \(\lambda:=1/h\), \(F:=hf\), \(\kappa:=2\lambda-1=B_h>0\) and \(\gamma:=(1-\lambda)_+/\kappa\), where \(r_+:=\max\{r,0\}\). Then \(F\) has a \(1/\lambda\)-Lipschitz gradient and the GD update is \(x_{i+1}:=x_i-g_i\), where
\begin{small}
\[
 g_i:=\nabla F(x_i),~~ F_i:=F(x_i),~~ s_i:=\|g_i\|^2.
\]
\end{small}
In these units the potential becomes
\begin{small}
\[
 \Psi_t(x):=\Phi_{ht}(x)=\|x\|^2+2tF(x)+t(t+\lambda)\|\nabla F(x)\|^2 .
\]
\end{small}
An index increment of one in \(\Psi\) corresponds to one ordinary GD step. In arguments with \(\Phi\) we revert to \(f\) and indicate the change of scale.

\paragraph{Interpolation.}
For any \(x,y\), smooth convex interpolation \citep{THG} gives
\begin{small}
\begin{equation}\label{ap:interpol}
 \begin{aligned}
 F(x)-F(y)&\ge\langle\nabla F(y),x-y\rangle\\
 &~+\tfrac{\lambda}{2}\|\nabla F(x)-\nabla F(y)\|^2 .
 \end{aligned}
\end{equation}
\end{small}
Indeed, subtract the affine tangent at \(y\) and apply the smoothness upper bound to one step of length \(\lambda\) on the resulting nonnegative function. Adding the two orientations gives cocoercivity. In particular,
\begin{small}
\begin{align*}
 s_i-s_{i+1}&\ge\kappa\|g_i-g_{i+1}\|^2,\\
 2(F_i-F_{i+1})&\ge s_i+s_{i+1}+(\lambda-1)\|g_i-g_{i+1}\|^2\\
 &\ge s_i+s_{i+1}-\gamma(s_i-s_{i+1}).
\end{align*}
\end{small}

\paragraph{An ordinary GD prefix.}
For a positive integer \(n\), let \(\bar h_n\in(1,2)\) be the unique root of
\((\bar h_n-1)^n(1+n\bar h_n)=1\). Existence and uniqueness follow by strict monotonicity on \((1,2)\). The condition \(|1-h|^n(1+nh)\le1\) implies \(h\le \bar h_n\). For \(0<h\le1\) the condition always holds since \((1-h)^n\le e^{-nh}\). For \(1<h<2\), once the condition holds it persists at every larger budget, because \(u\mapsto\log(1+hu)/u\) is decreasing for \(u>0\). In particular, \(n_h\) in~\eqref{eq:warmup} is finite and \(\bar h_n\to2\).

Assume now that the prefix satisfies \(|1-h|^n(1+nh)\le1\), so \(h\le\bar h_n\). We use the constant-step interpolation inequality of \citet[Eq.~(5), Sec.~4.3]{chikhi}. The objective \(F/\bar h_n\) has Lipschitz gradient constant at most one, and taking steps of size \(\bar h_n\) on it generates exactly \(x_0,\ldots,x_n\). Substituting \(g_i/\bar h_n\) for its gradients and using \((\bar h_n-1)^{-n}=1+n\bar h_n\) gives
\begin{small}
\begin{equation}\label{ap:history}
 \begin{aligned}
 2\sum_{i<n}(F_i-F_n)&\ge (1-1/\bar h_n)\sum_{i<n}s_i\\
 &~+n(n+1/\bar h_n)s_n .
 \end{aligned}
\end{equation}
\end{small}
Here and below sums with \(i<n\) over query points start at \(i=0\).
Define the residual
\begin{small}
\[
 R_n:=2\sum_{i<n}(F_i-F_n)+(\lambda-1)\sum_{i<n}s_i-n(n+\lambda)s_n .
\]
\end{small}
Using \(2\langle x_i,g_i\rangle\ge2F_i+\lambda s_i\) in the distance recursion and applying~\eqref{ap:history} gives
\begin{small}
\begin{equation}\label{ap:residual}
 \begin{aligned}
 &\|x_0\|^2-\Psi_n(x_n)\ge R_n\\
 &~\ge (\lambda-1/\bar h_n)\sum_{i<n}(s_i-s_n)\ge0 .
 \end{aligned}
\end{equation}
\end{small}
For \(n=0\) we take \(R_0=0\) and \(\Psi_0(x_0)=\|x_0\|^2\).

\paragraph{Recovering both performance measures.}
For \(t\ge0\) and \(g=\nabla F(y)\), we have
\begin{small}
\begin{equation}\label{ap:readout}
 \Psi_t(y)\ge\max\big\{(t+\lambda)^2\|g\|^2,(4t+2\lambda)F(y)\big\}.
\end{equation}
\end{small}
The gradient bound uses \(\|y\|\ge\lambda\|g\|\) and \(F(y)\ge\lambda\|g\|^2/2\). For the objective bound, the difference is
\begin{small}
\begin{align*}
 &\|y-(t+\lambda)g\|^2\\
 &~+2(t+\lambda)\big(\langle y,g\rangle-F(y)-\lambda\|g\|^2/2\big)\ge0
\end{align*}
\end{small}
by~\eqref{ap:interpol}. In particular, if \(\Psi_t(y)\le1\) and \(S=ht\), the corresponding bounds in the original units are \(LD/(1+S)\) and \(LD^2/(2+4S)\).

\paragraph{Composition and equality.}
\leavevmode\phantomsection\label{pf:sharpness}Consider a prefix of \(n\) ordinary steps satisfying~\eqref{ap:residual}, followed by prescribed blocks. In each block let \(x\) be its starting point and \(z\) its output. If at the incoming index \(t\) the block satisfies
\begin{small}
\begin{equation}\label{eq:shift}
 \Psi_{t+ck}(z)\le\Psi_t(x),
\end{equation}
\end{small}
then iterating from \(t=n\) yields \(\Psi_{N+A_m}(y_m)\le1\) with \(A_m\) as in~\eqref{eq:additive-gain}. This is the shift in~\eqref{eq:block-shift} expressed in units of GD steps.

For any fixed endpoint the upper bounds are attained separately by one-dimensional Huber functions
\begin{small}
\[
 \phi_p(u):=\begin{cases}
             u^2/2,& |u|\le p,\\
             p|u|-p^2/2,& |u|>p .
           \end{cases}
\]
\end{small}
Start at \(1\) and take \(0<p\le1/(1+S)\) with \(S=h(N+A_m)\). With the constant derivative \(p\), each ordinary step moves by \(hp\), and a complete extrapolated block moves by \(hckp\). Since \(c\ge1\), no intermediate query moves farther than the corresponding output. The final point \(1-Sp\ge p\) confirms that the entire construction stays on the linear branch. Taking \(p=1/(1+S)\) attains the gradient bound. For \(p=1/(1+2S)\) the objective error equals \(p(1-Sp)-p^2/2=1/(2+4S)\). Embedding the example along one coordinate handles every dimension. With no feedback blocks this proves~\eqref{eq:gd-baseline}. With one or more blocks it reduces the proof of~\eqref{eq:periodic-bounds} to verifying~\eqref{eq:shift} at the required indices.

\appsubsection{Optimal gains in one dimension}\label{sec:scalar}
Use the original normalized objective $f$ with $L=D=1$, choose a minimizer at zero and reflect so that $0\le x_0\le1$. In this subsection $g:=f'$ and $x_{i+1}=x_i-hg(x_i)$. Write $\delta:=c-1$ and $H(c):=1/(1+chN)$.

\begin{proposition}[One-dimensional worst case]\label{prop:scalar}
For all integers $N\ge1$ and $c\ge1$, if $0<h\le1$ then
\begin{small}
\[
 W_{N,h,1}(c)=\max\{H(c),\,c[1-(1-h)^N]-1\}.
\]
\end{small}
If $1<h<2$, set $r:=h-1$, let $\ell$ be the largest odd integer at most $N$, and put
\begin{small}
\[
 B:=\max\left\{\frac{r}{1+h(N-1)},\;\frac{r^\ell}{1+h(N-\ell)}\right\}.
\]
\end{small}
Then
\begin{small}
\begin{equation}\label{eq:scalar}
 W_{N,h,1}(c)=\max\{H(c),\,cr^N-\delta,\,\delta+cB,\,h\delta\}.
\end{equation}
\end{small}
\end{proposition}

\begin{proof}
We have $g(0)=0$, $g$ nondecreasing and $|g(x)|\le |x|$. If $x_0=0$ all gradients vanish, so suppose $x_0>0$. If all iterates stay nonnegative and $z_c\ge0$, the iterates precede $z_c$ in descending order. Hence $1\ge x_0=z_c+ch\sum_{i<N}g(x_i)\ge(1+chN)g(z_c)$. For $0<h\le1$, $x_N\ge (1-h)^N x_0$. When $z_c<0$, this gives $|g(z_c)|\le -z_c\le c[1-(1-h)^N]-1$. The Huber example and the unit quadratic attain the active branches.

Suppose now $1<h<2$. If an iterate hits zero, $|g(z_c)|\le\delta$. Otherwise count the $m$ strict sign changes. Each group of $n$ updates ending in a sign change, without intervening sign changes, contracts the distance from its initial value $A$ to at most $rA/[1+h(n-1)]$. Indeed, if the gradient magnitude just before crossing is $p$, then $A\ge[1+h(n-1)]p$ by monotonicity, and the overshoot is at most $rp$.

Let $k$ be the number of updates after the last crossing, with $k=N$ when $m=0$. Put $M:=N-m-k$, $y:=|x_N|$ and $v:=|g(x_N)|\le y$. At the start of this final segment the magnitude $A$ satisfies
\begin{small}
\[
 A\le\frac{r^m x_0}{1+hM},~~ A\ge y+hkv .
\]
\end{small}
The first inequality follows by multiplying the crossing bounds and dropping products of nonnegative terms in the denominator.

\emph{Odd $m$.} We have $x_N<0$. Since $z_c=x_N-\delta(x_0+y)$, Lipschitz continuity gives $|g(z_c)|\le\delta x_0+v+\delta y$. If $hk\delta\le1$, then
\begin{small}
\begin{align*}
 &c(y+hkv)-(1+hk)(v+\delta y)\\
 &~=(1-hk\delta)(y-v)\ge0 .
\end{align*}
\end{small}
Thus
\begin{small}
\[
 |g(z_c)|\le\delta+\frac{cr^m}{1+h(N-m)}\le\delta+cB .
\]
\end{small}
The last ratio is log-convex in $m$, so its maximum on $[1,\ell]$ occurs at an endpoint. If $hk\delta>1$, then $v+\delta y\le \delta A\le\delta r$, giving the bound $h\delta$.

\emph{Even $m$.} We have $x_N>0$. If $z_c<0$ then $|g(z_c)|\le\delta$. Otherwise let $q=g(z_c)\in[0,1]$. As $A\ge(\delta x_0+q)/c+hkq$, we can combine this with the upper bound for $A$ and divide by $x_0>0$. Using $q/x_0\ge q$ gives
\begin{small}
\begin{align*}
 cr^m &\ge(1+hM)(\delta+q+chkq)\\
      &\ge\delta+q+ch(N-m)q ,
\end{align*}
\end{small}
where $\delta+q\ge cq$. Let $Q:=\max\{H(c),cr^N-\delta\}$. The function
$s\mapsto cr^s-\delta-[1+ch(N-s)]Q$ is convex. Its values at $0$ and $N$ are nonpositive, hence $q\le Q$.

\emph{Attainment.} Set $x_0=1$. The Huber example realizes $H(c)$. For even $N$, the unit quadratic realizes the second term whenever it is positive. For odd $N$ that term is dominated by $\delta+cB$. For $j=1$ or $j=\ell$, take
$g(x)=\min\{x,[1+h(N-j)]^{-1}\}$.
The first $N-j$ updates reach $[1+h(N-j)]^{-1}$. The remaining $j$ updates give $x_N=-r^j/[1+h(N-j)]$, attaining the relevant term in $\delta+cB$. Finally $f(x)=\tfrac12\operatorname{dist}(x,[-r,0])^2$ gives $x_1=-r$, so $x_N=-r$ and $|g(z_c)|=h\delta$. All examples are convex and have $1$-Lipschitz derivative.
\end{proof}

\paragraph{Optimizing the coefficient.}
For $0<h\le1$ the two branches intersect at the unique optimum $c_N$. They give $c_N\to1$ and
\begin{small}
\begin{align*}
 E_{N,1}(h)&=N(c_N-1)\\
           &=N H(c_N)+Nc_N(1-h)^N\to1/h .
\end{align*}
\end{small}
For $1<h<2$, the maximum of the first two terms in~\eqref{eq:scalar} decreases strictly, and the maximum of the other two increases strictly. The optimum is their intersection if the decreasing envelope is larger at $c=1$, and $c=1$ otherwise. For fixed $h$ and large $N$, $B=r/[1+h(N-1)]$ and $r^N<H(1)$. Let $c_N$ solve $H(c_N)=c_N-1+c_NB$. Then $1<c_N<1+1/(hN)$ and
\begin{small}
\[
 N(c_N-1)=N H(c_N)-Nc_N B\to (1-r)/h.
\]
\end{small}
At this crossing $N h(c_N-1)\to1-r<1/h$ since $h(2-h)<1$. Thus $h(c_N-1)<H(c_N)$ eventually, and $c_N r^N-(c_N-1)<H(c_N)$ eventually as well. This gives the optimal scalar limit in Theorem~\ref{thm:terminal}.
In particular, for $h=1$ the gain $e_N:=N(c_N-1)$ is the positive solution of $e_N(N+1+e_N)=N$. This gives the dashed curve in Figure~\ref{fig:mechanism}(a).

\appsubsection{The Huber bound in higher dimensions}\label{app:attain}
To prove the first comparison in Lemma~\ref{lem:huber}, we split the trajectory into a long prefix and a short final segment. The prefix determines the logarithmic scale of the gain. Combining this estimate with a bound on the final gradients gives the constant \(C_h\).

\subsubsection*{Gradient variation along a GD prefix}\label{sec:history}
Use \(F=hf\), \(\Psi_t=\Phi_{ht}\) and the notation of Appendix~\ref{app:prelim}. Here we evaluate all gradients at ordinary GD iterates, including the prefix endpoint. We compare the displacement along the prefix with the displacement obtained by holding the gradient fixed at its final value. The first estimate below suffices for a single block. The other two control how much progress carries over across blocks.

For a prefix of length $n$, recall $F_i=F(x_i)$, $s_i=\|g_i\|^2$ and the residual $R_n$ in~\eqref{ap:residual}. Write
\begin{small}
\begin{align*}
 A&:=\sum_{i<n}(g_i-g_n),& B&:=\sum_{i<n}\|g_i-g_n\|^2,\\
 W_i&:=s_i-s_n,& E&:=\tfrac12 W_0+\sum_{i=1}^{n-1}W_i.
\end{align*}
\end{small}
For sufficiently large $n$, the distance recursion gives $0\le R_n\le X_n:=\|x_0\|^2-\Psi_n(x_n)$. Uniformly over objectives and dimensions, we have
\begin{small}
\begin{align}
 \|A\|^2&\le(\log n+O_h(1))R_n,~ B=O_h(R_n),\label{eq:long-R}\\
 \|A\|^2&\le n(\tfrac12\log n+O_h(1))E,~ B\le O_h(n)E,\label{eq:long-E}\\
 \|A\|^2&\le n^2(\tfrac12\log n+O_h(1))W_0.\label{eq:long-W}
\end{align}
\end{small}

\paragraph{Weights for the residual.}
By smooth convex interpolation and cocoercivity,
\begin{small}
\begin{align*}
 s_i-s_{i+1}&\ge(2\lambda-1)\|g_i-g_{i+1}\|^2,\\
 2(F_i-F_{i+1})&\ge s_i+s_{i+1}-\gamma(s_i-s_{i+1}).
\end{align*}
\end{small}
In particular $W_i\ge0$. For $\lambda\ge1$ take the initial prefix length
$p=0$. Otherwise choose $p$ fixed and sufficiently large that the balanced
step $\bar h_p$ defined by $(\bar h_p-1)^p(1+p\bar h_p)=1$, $1<\bar h_p<2$, exceeds $h$.
The history inequality in~\eqref{ap:history}, applied to
$F/\bar h_p$ with step $\bar h_p$, gives
\begin{small}
\[
 2\sum_{i<p}(F_i-F_p)\ge (1-1/\bar h_p)\sum_{i<p}s_i+p(p+1/\bar h_p)s_p.
\]
\end{small}
Hence $R_p\ge\eta\sum_{i<p}(s_i-s_p)$ for $\eta:=\lambda-1/\bar h_p>0$.
For $p=0$ take $R_0=0$ and $\eta=0$. Direct subtraction gives
\begin{small}
\begin{align*}
 \frac{R_{i+1}-R_i}{i+1}
 &=2(F_i-F_{i+1})+(i+\lambda-1)s_i\\
 &~ -(i+1+\lambda)s_{i+1}\\
 &\ge(i+\lambda-\gamma)(s_i-s_{i+1}).
\end{align*}
\end{small}
Summing for $p\le i<n$ yields $R_n\ge\sum_{i<n}k_i W_i$, where
\begin{small}
\[
 k_i:=\begin{cases}
 \eta,&i<p,\\
 (p+1)(p+\lambda-\gamma)-p\eta,&i=p,\\
 2i+\lambda-\gamma,&i>p.
 \end{cases}
\]
\end{small}
Taking $p$ large enough in the case $\lambda<1$ makes all weights positive,
with $k_i=2i+O_h(1)$ and $k_i\asymp_h i+1$.

\paragraph{The three weights.}
For any nonnegative weights $v_i$ with $v_0>0$, put $S_v:=\sum_{i<n}v_iW_i$, $r_i:=n-i$ and $M_{-1}:=0$. Define
\begin{small}
\begin{align*}
 M_i&:=\frac{\sum_{j=0}^i v_j}{r_i+\gamma},\\
 p_i&:=M_i-M_{i-1}=\frac{v_i+M_i}{r_i+1+\gamma}.
\end{align*}
\end{small}
Telescoping the function decreases and interpolating from $x_i$ to $x_n$ gives
\begin{small}
\begin{align*}
 &2\sum_{j=i}^{n-1}s_j-(1+\gamma)W_i\\
 &~\le 2(F_i-F_n)\\
 &~\le 2\left\langle g_i,\sum_{j=i}^{n-1}g_j\right\rangle
   -\lambda\|g_i-g_n\|^2.
\end{align*}
\end{small}
Rearranging, multiplying by $p_i$ and summing over $i$ gives
\begin{small}
\[
 S_v\ge\sum_{i<n}p_i\left(\sum_{j=i}^{n-1}\|g_i-g_j\|^2+
                                  \lambda\|g_i-g_n\|^2\right).
\]
\end{small}
Let $a_i:=r_i^{-1}\sum_{j=i}^{n-1}g_j$, $a_n:=g_n$, $d_i:=a_i-a_{i+1}$.
Removing one vector from a suffix shows that
$\sum_{j=i}^{n-1}\|g_j-a_i\|^2=\sum_{j=i}^{n-1}r_j(r_j-1)\|d_j\|^2$.
Also $g_i-a_i=(r_i-1)d_i$. Thus $S_v\ge \sum_{i<n} D_i\|d_i\|^2$ with
\begin{small}
\[
 D_i:=\begin{cases}
 r_i(r_i-1)[(r_i-1)p_i+M_i],&i<n-1,\\
 \lambda p_{n-1},&i=n-1 .
 \end{cases}
\]
\end{small}
Since $A=n\sum_{i<n}d_i$, it follows that
\begin{small}
\begin{align*}
 \|A\|^2&\le n^2 S_v\sum_{i<n}D_i^{-1},\\
 B&\le S_v\max_{i<n}\frac{r_i(r_i-1)}{D_i}+\frac{\|A\|^2}{n}.
\end{align*}
\end{small}
The three choices of $v_i$ give the following reciprocal
estimates. All implied constants can depend on $h$. Write $r=r_i$,
$j=i+1$.
\begin{itemize}
\item For $v_i=k_i$, the cumulative weight is $j^2+O_h(j)$.
The formula for $D_i$ gives $D_i\asymp_h jnr$ and
$D_i=2jnr[1+O_h(1/j+1/r)]$. Hence
$n^2\sum D_i^{-1}=\sum n/(2jr)+O_h(1)=\log n+O_h(1)$. Indeed the sum of errors is bounded by a constant times $\sum_{i<n}(1/j+1/r)^2=O(1)$. Also $\max_i r_i(r_i-1)/D_i=O_h(1)$, proving the bound on $B$ in~\eqref{eq:long-R}.
\item For $v_0=1/2$ and $v_i=1$ otherwise,
$M_i=(i+1/2)/(r+\gamma)$. For $i\ge1$ this gives
$D_i\asymp_h nr$ and $D_i=r(n+i)[1+O_h(1/r)]$.
Also $D_0\asymp_h n^2$. Thus
$\sum D_i^{-1}=\sum_{r=1}^n [r(2n-r)]^{-1}+O_h(1/n)
=(\tfrac12\log n+O_h(1))/n$.
The bound on $B$ follows from $\max_i r_i(r_i-1)/D_i=O_h(1)$.
\item For $v_0=1$ and $v_i=0$ otherwise, $M_i=1/(r+\gamma)$.
For $i\ge1$ we get $D_i\asymp_h r$ and
$D_i=2r[1+O_h(1/r)]$. Also $D_0\asymp_h n^2$.
Consequently $\sum D_i^{-1}=\tfrac12\log n+O_h(1)$.
\end{itemize}
The comparability bounds include $r=1$ by the separate formula for
$D_{n-1}$ and justify inversion even at the endpoints.
This proves~\eqref{eq:long-R}--\eqref{eq:long-W}.

\subsubsection*{The contribution of the final gradients}\label{sec:tail}

Write $\alpha:=N(c-1)$, $\delta:=c-1$, $S:=N+\alpha$ and $q:=\nabla F(z_c)$. Counting backward from the last query, set
\begin{small}
\begin{align*}
 u_j&:=g_{N-j}-q,~~ G_j:=\|g_{N-j}\|^2-\|q\|^2,\\
 w&:=\delta\sum_{j=1}^N u_j,
\end{align*}
\end{small}
where $1\le j\le N$. Then $G_j$ is nondecreasing in $j$, and
\begin{small}
\[
 x_{N-j}-z_c=(j+\alpha)q+w+\sum_{k=1}^j u_k.
\]
\end{small}
The following estimate explains the change at $h=1$. For $h\ge1$ a single comparison at the last query suffices. For $h<1$ we combine several comparisons.

\begin{lemma}[Tail comparison]\label{lem:tail}
Let $P:=C_h^{-2}$. For every $\varepsilon>0$ there exist a fixed integer $m\ge1$ and $\rho>0$, depending only on $h,\varepsilon$, such that, for $N\ge m$ and $0\le\alpha\le1$,
\begin{small}
\[
 G_m\ge -(P+\varepsilon)\|w\|^2+\rho\sum_{j=1}^m\|u_j\|^2 .
\]
\end{small}
Also $G_1\ge-\|w\|^2/(2\lambda-1)$.
\end{lemma}
\begin{proof}
Cocoercivity between $x_{N-j}$ and $z_c$ gives
\begin{small}
\begin{equation}\label{eq:reverse}
 \begin{aligned}
 (j+\alpha)G_j&\ge(j+\alpha+2\lambda)\|u_j\|^2\\
 &~-2\left\langle w+\sum_{k=1}^j u_k,u_j\right\rangle .
 \end{aligned}
\end{equation}
\end{small}
For $j=1$ the right side becomes $(2\lambda-1+\alpha)\|u_1\|^2-2\ip{w}{u_1}$. Completing the square proves the bound for $G_1$. If $1/2<\lambda\le1$, take $m=1$ and retain a sufficiently small fixed fraction of the positive quadratic term before completing the square. This gives the desired coefficient $P+\varepsilon$ since $P=(2\lambda-1)^{-1}$.

For $\lambda>1$, put $a_j:=(1-1/\lambda)^{j-1}$ for $1\le j\le m$. Multiply~\eqref{eq:reverse} by $a_j$ and sum. For each pair $k<j$, use
$2\ip{u_j}{u_k}\le\|u_j\|^2+\|u_k\|^2$.
The coefficient of $\|u_j\|^2$ becomes
\begin{small}
\[
 (2\lambda-1+\alpha)a_j-\sum_{k=j+1}^m a_k
 \ \ge\ (\lambda+\alpha)a_j .
\]
\end{small}
By monotonicity of $G_j$, writing $Z:=\sum_{j=1}^m (j+\alpha)a_j$, we conclude for $0<\tau<\lambda$ that
\begin{small}
\[
 Z G_m\ge\tau\sum_{j=1}^m a_j\|u_j\|^2
 -\frac{\sum_{j=1}^m a_j}{\lambda+\alpha-\tau}\|w\|^2 .
\]
\end{small}
The ratio $(\sum a_j)/(\sum j a_j)$ tends to $1/\lambda$ as $m\to\infty$. Taking $\tau$ small and then $m$ large gives a coefficient at most $\lambda^{-2}+\varepsilon$ after division by $Z$. The coefficient of the positive term is bounded below by $\tau a_m/\sum_{j=1}^m(j+1)a_j>0$.
\end{proof}

\subsubsection*{Attainability and the long-block inequality}\label{ap:longproof}
We track the incoming progress \(t\) to prove both the first comparison in Lemma~\ref{lem:huber} and the long-block case of Theorem~\ref{thm:additive}. Let \(k\) denote the block length.
\begin{proposition}[Long blocks at a fixed step size]\label{ap:long}
For every $0<a<C_h$ there exists an integer $K=K(h,a)$ such that every
block of length $k\ge K$ with
\begin{small}
\[
 0\le \alpha=k(c-1)\le \frac{a}{\sqrt{\log k}}
\]
\end{small}
satisfies, for $z=x_0+c(x_k-x_0)$ and $s=ck$,
\begin{small}
\[
 \Psi_{t+s}(z)\le\Psi_t(x_0)
 ~~\text{if } t=0 \ \text{or}\ t\ge\gamma.
\]
\end{small}
In particular, these blocks can be concatenated in any order from the
initial point, with independently prescribed lengths and coefficients.
\end{proposition}

\begin{proof}
Set $\delta:=c-1=\alpha/k$, $q:=\nabla F(z)$, $P:=C_h^{-2}$. Choose
$\varepsilon>0$ so small that
$\xi:=(P+\varepsilon)(1+\varepsilon)a^2<1$.
Indexing the gradients backward, write
\begin{small}
\begin{align*}
 u_j&:=g_{k-j}-q, & G_j&:=s_{k-j}-\|q\|^2,\\
 U&:=\sum_{j=1}^k u_j, & w&:=\delta U .
\end{align*}
\end{small}
Lemma~\ref{lem:tail} gives an integer $m\ge1$ and a constant $\rho>0$ depending only on $h,\varepsilon$. With $V:=\sum_{j=1}^m\|u_j\|^2$, for $k\ge m$ and $0\le\alpha\le1$ we have
\begin{small}
\begin{equation}\label{eq:long-tail}
 \begin{aligned}
 G_m&\ge-(P+\varepsilon)\|w\|^2+\rho V,\\
 G_j&\ge G_1\ge-\|w\|^2/(2\lambda-1).
 \end{aligned}
\end{equation}
\end{small}
Take $n=k-m$ in~\eqref{eq:long-R}--\eqref{eq:long-W}, increasing $K$ so that $k>m$, the prefix is sufficiently long and $\alpha\le1$. Then
$U=A+n u_m+\sum_{j=1}^m u_j$, so
\begin{small}
\[
 \|w\|^2\le(1+\varepsilon)\delta^2\|A\|^2+O_\varepsilon(\alpha^2)V .
\]
\end{small}
Since $\alpha\le a/\sqrt{\log k}$, we have $\alpha=o(1)$ and $\alpha^2\log n\le a^2$. The three estimates therefore give
\begin{small}
\begin{align}
 (P+\varepsilon)n^2\|w\|^2&\le(\xi+o(1))R_n+o(1)n^2V,\label{eq:long-dR}\\
 (P+\varepsilon)n\|w\|^2&\le(\xi/2+o(1))E+o(1)nV,\label{eq:long-dE}\\
 (P+\varepsilon)\|w\|^2&\le(\xi/2+o(1))W_0+o(1)V.\label{eq:long-dW}
\end{align}
\end{small}
All $o(1)$ terms below are uniform over objectives, dimensions and the
stated coefficient range as $k\to\infty$.

\paragraph{Zero incoming progress.}
Let $D:=\|x_0\|^2-\Psi_s(z)$. Combining $x_0-z=c\sum_{i<k}g_i$
with $2\langle x_i,g_i\rangle\ge2F_i+\lambda s_i$ gives
\begin{small}
\begin{align*}
 D/c&\ge2\sum_{i<k}(F_i-F(z))+(\lambda-1)\sum_{i<k}s_i\\
 &~-\delta\Big\|\sum_{i<k}g_i\Big\|^2-k(s+\lambda)\|q\|^2.
\end{align*}
\end{small}
For $1\le j\le m$, use
\begin{small}
\begin{align*}
 F_{k-j}-F(z)&\ge(j+\alpha)\|q\|^2+\tfrac{\lambda}{2}\|u_j\|^2\\
 &~+\left\langle q,w+\sum_{\ell=1}^j u_\ell\right\rangle.
\end{align*}
\end{small}
Split the first $n$ function differences through $F_n$, and apply this
last bound also to $n(F_n-F(z))$ at $j=m$. The terms
$2k\langle q,w\rangle$ cancel with the mixed term in
$-\delta\|kq+U\|^2$. Substituting $2\langle q,u_j\rangle=G_j-\|u_j\|^2$
gives
\begin{small}
\begin{align*}
 D/c\ge{}&R_n+n(n+\lambda)G_m+\lambda n\|u_m\|^2-\delta\|U\|^2\\
 &+\sum_{j=1}^m(k+\lambda-j)G_j\\
 &+\sum_{j=1}^m(\lambda-k+j-1)\|u_j\|^2.
\end{align*}
\end{small}
By~\eqref{eq:long-R}, $\delta\|U\|^2=O(\delta\log n)R_n+O(\alpha k)V$.
Using~\eqref{eq:long-tail} and~\eqref{eq:long-dR}, we conclude
\begin{small}
\[
 D/c\ge (1-\xi-o(1))R_n+(\rho-o(1))n^2 V\ge0 .
\]
\end{small}

\paragraph{Positive incoming progress.}
Write $G:=s_0-\|q\|^2$ and $H:=F_0-F(z)-s\|q\|^2$.
By~\eqref{eq:long-tail} and~\eqref{eq:long-dW},
\begin{small}
\begin{align*}
 G&=W_0+G_m\\
  &\ge(1-\xi/2-o(1))W_0+(\rho-o(1))V\ge0 .
\end{align*}
\end{small}
Telescoping the ordinary function decreases up to $n$, and then
using the interpolation bound for $F_n-F(z)$, gives
\begin{small}
\[
 H\ge \sum_{i<n}W_i-\tfrac{1+\gamma}{2}W_0+nG_m+
     \left\langle q,w+\sum_{j=1}^m u_j\right\rangle .
\]
\end{small}
The identity $2\langle q,u_j\rangle=G_j-\|u_j\|^2$ and the bound $\sum_{j=1}^k\|u_j\|^2\le V+2B+2nV$ give
\begin{small}
\begin{align*}
 &2\left\langle q,w+\sum_{j=1}^m u_j\right\rangle\\
 &~\ge(m+\alpha)G_1-V-\delta(V+2B+2nV).
\end{align*}
\end{small}
Thus the inner product
is bounded below by $-O(\|w\|^2+V+\delta n E)$ by~\eqref{eq:long-tail} and~\eqref{eq:long-E}.
The coefficient of $W_0$ after adding $(\gamma+\lambda)G/2$ is
$(1+\lambda)/2\ge1/2$. We obtain from~\eqref{eq:long-dE}
\begin{small}
\begin{align*}
 &H+\tfrac{\gamma+\lambda}{2}G\\
 &~\ge E+[n+(\gamma+\lambda)/2]G_m\\
 &~~-O(\|w\|^2+V+\delta nE)\\
 &~\ge(1-\xi/2-o(1))E+(\rho-o(1))nV\ge0 .
\end{align*}
\end{small}
Finally $\Psi_t(x_0)-\Psi_{t+s}(z)=D+2tH+t(t+\lambda)G$.
The three bounds prove the claim at $t=0$ and every $t\ge\gamma$.
Increase $K$ so that $K>\max\{\gamma,n_h\}$. Then the first block, started at $t=0$, leaves progress at least $K$. Every subsequent block starts at progress above $\gamma$.
\end{proof}
With $k=N$, $t=0$ and $s=Nc$, the preceding proposition gives
$\Psi_s(z_c)\le\|x_0\|^2\le1$. Applying~\eqref{ap:readout} and dividing the gradient by $h$ gives $W_{N,h,d}(c)\le1/(1+hcN)$. Equality follows from~\eqref{eq:huber-bound}. This proves the first asymptotic comparison in Lemma~\ref{lem:huber}.

\appsubsection{A matching planar construction}\label{sec:plane}
To prove the second comparison in Lemma~\ref{lem:huber}, we construct a convex function whose gradients are projections onto a polygon in the plane. We choose the vertices to approach equality in the harmonic estimate in Appendix~\ref{sec:history}. A shift of the transverse coordinates accounts for the two regimes in Lemma~\ref{lem:tail}.

Fix $b>C_h$ and put $\nu:=\min\{\lambda,2\lambda-1\}$. All constants may depend on $h,b$.
Let \(A:=\lambda+1\). For \(\alpha\ge A\), the original objective \(f(x)=x^2/2\), \(x_0=1\), gives
\begin{small}
\[
 \begin{aligned}
 |\nabla f(z_c)|&=|1-c+c(1-h)^N|\\
 &\ge \frac{A}{N}(1-|1-h|^N)-|1-h|^N\\
 &>\frac{1}{1+hN}
 \end{aligned}
\]
\end{small}
for all sufficiently large \(N\). Hence it suffices to treat
\(b/\sqrt{\log N}\le\alpha\le A\). In what follows, all estimates are uniform on this interval.

\paragraph{A scalar profile.}
The scaled output gradient is \(e=(1,0)^\top\). We first construct the transverse coordinates \(y_i\) and their increments \(u_i\). The second coordinates of the query gradients will be proportional to \(u_i\). We then solve for the first coordinates. Put
\begin{small}
\[
 \begin{gathered}
 \delta:=\alpha/N,~ c:=1+\delta,~ T:=N+\alpha+\lambda,\\
 L_i:=T-i,~~ r_i:=L_i-\lambda=N+\alpha-i.
 \end{gathered}
\]
\end{small}
For \(0\le i<N\), abbreviate \(j:=N-i\), and write \(\ell:=\log N\).
Choose a fixed \(\sigma\ge\max\{20\lambda+4,2\lambda^2\}\). Define
\begin{small}
\[
 v_N:=\frac{\delta}{\nu+\alpha},~~
 \beta:=(\nu-\lambda)v_N,~~ v_0:=\frac{c-\beta}{T}.
\]
\end{small}
Let \(d_i:=v_i-v_{i+1}=K/[(i+\sigma)(j+\sigma)]\). The endpoint conditions give
\begin{small}
\[
 v_0-v_N=\frac{\nu}{T(\nu+\alpha)},~~
 K:=\frac{v_0-v_N}{H},
\]
\end{small}
where partial fractions yield
\begin{small}
\[
 H:=\sum_{i=0}^{N-1}\frac1{(i+\sigma)(N-i+\sigma)}
   =\frac{2\ell+O(1)}{N}.
\]
\end{small}
Hence \(K\asymp 1/\ell\) and \(d_i\asymp1/[(i+1)j\ell]\).
Set \(y_i:=L_i v_i+\beta\), \(u_i:=y_i-y_{i+1}\) for \(i<N\), and \(u_N:=0\). In particular, \(y_0=c\), \(y_N=\delta\) and \(\sum_{i<N}u_i=1\). Write
\begin{small}
\[
 Y_i:=y_i-\lambda u_i,~~ t_i:=\frac{Y_i}{r_i},~~
 \Delta u_i=u_i-u_{i+1}.
\]
\end{small}
Direct substitution gives, for \(i<N\),
\begin{small}
\[
 u_i=v_i+(L_i-1)d_i,~
 t_i=v_{i+1}+\frac{(1-\lambda)L_i d_i+\beta}{r_i}.
\]
\end{small}
The shift \(\beta\) vanishes for \(h\le1\). For \(h>1\), it changes the terminal profile value \(v_N\) while keeping \(y_N=\delta\).

\paragraph{Ordering with a margin.}
Write \(a_i=1+\lambda/r_i\) for \(i<N\). For \(i<N-1\), the bounds
\begin{small}
\[
 \frac{i+\sigma}{i+1+\sigma}\le\frac{d_{i+1}}{d_i}\le 1+\frac1{j-1+\sigma}
\]
\end{small}
give, since \(0<L_i-2\le j-1+\sigma\),
\begin{small}
\[
 \begin{aligned}
 d_i\le \Delta u_i&=2d_i+(L_i-2)(d_i-d_{i+1})\\
 &\le\left(2+\frac{L_i-2}{i+1+\sigma}\right)d_i .
 \end{aligned}
\]
\end{small}
Since \(\beta\le0\),
\begin{small}
\[
 t_i-t_{i+1}
 \ge d_{i+1}+(1-\lambda)(a_i d_i-a_{i+1}d_{i+1}).
\]
\end{small}
If \(\lambda\le1\), this is at least \(\lambda^2 d_{i+1}\) because \(a_{i+1}\le1+\lambda\).
If \(\lambda>1\), then \(a_i\le a_{i+1}\) and \(d_i/d_{i+1}\le1+1/\sigma\) give the lower bound
\([1-(\lambda^2-1)/\sigma]d_{i+1}\ge d_{i+1}/2\).
Thus \(t_i-t_{i+1}\gtrsim d_i\) for both regimes. Moreover
\begin{small}
\[
 t_{N-1}=v_N\left(1+\frac{\nu-\lambda}{1+\alpha}\right)
        +O(1/(N\ell))>0
\]
\end{small}
since \(v_N\gtrsim1/(N\sqrt{\ell})\) and \(\nu-\lambda>-1/2\).
The formulas above imply
\begin{small}
\[
 \begin{gathered}
 r_{i+1}d_i\asymp\frac1{(i+1)\ell}~ (i<N-1),\\
 0<t_i\lesssim1/N,~~ 0<u_i\lesssim\frac1N+\frac1{(i+1)\ell}.
 \end{gathered}
\]
\end{small}

\paragraph{The profile energy.}
Set
\begin{small}
\[
 \begin{gathered}
 b_i:=\sum_{k=i}^{N-1}t_k\Delta u_k,~~ Q:=c^2-2cTB,\\
 B:=\sum_{i<N} b_i=\sum_{i<N}(i+1)t_i\Delta u_i.
 \end{gathered}
\]
\end{small}
The \(b_i\) are positive and nonincreasing, \(b_i=O(u_i/N)\), and \(B=O(1/N)\).
We claim that
\begin{small}
\begin{equation}
 \begin{aligned}
 Q&=\frac{\nu^2/\ell-\alpha^2[1+2(\nu-\lambda)/(1+\alpha)]}
      {(\nu+\alpha)^2}\\
 &~+O\left(\frac1{\ell^2}+\frac{\alpha}{\ell}\right).
 \end{aligned}
 \label{eq:energy}
\end{equation}
\end{small}
To prove~\eqref{eq:energy}, sum by parts using \(u_N=0\) and
\(2v_i d_i=v_i^2-v_{i+1}^2+d_i^2\). This yields
\begin{small}
\[
 \begin{aligned}
 B_0&=\sum_{i<N}(i+1)v_{i+1}\Delta u_i\\
 &=\sum_{i<N}[v_i-(i+1)d_i]u_i\\
 &=\frac{T v_0^2}{2}+\frac{(2N-T)v_N^2}{2}
   -\sum_{i<N}[(i+1)L_i-T/2]d_i^2 .
 \end{aligned}
\]
\end{small}
The coefficient in the last sum differs from \((i+\sigma)(j+\sigma)\) by \(O(N)\). Since \(\sum_{i<N} d_i^2=O(1/(N^2\ell^2))\), the sum is
\begin{small}
\[
 K^2 H+O(1/(N\ell^2))
 =\frac{\nu^2}{2N(\nu+\alpha)^2\ell}+O(1/(N\ell^2)).
\]
\end{small}
For \(j\ge2\), the ordering bound implies
\(\Delta u_i=O((1+j/(i+1))d_i)\).
For \(j=1\), \(\Delta u_{N-1}=v_N+O(1/(N\ell))\). Hence
\begin{small}
\[
 \begin{aligned}
 \sum_{i<N}(i+1)\frac{L_i}{r_i}d_i\Delta u_i
 &=O\left(\frac1{N\ell^2}+\frac{\alpha}{N\ell}\right),\\
 \sum_{i<N}\frac{i+1}{r_i}\Delta u_i
 &=\frac{N v_N}{1+\alpha}+O(1/\ell).
 \end{aligned}
\]
\end{small}
Indeed, for \(j\ge2\) the first sum is bounded by a constant times \(N\sum_i d_i^2\), and the second by a constant times
\(\ell^{-1}\sum_{j=2}^{N}(1/j^2+1/[j(N-j+1)])\).
Inserting the formula for \(t_i\) into \(B\) gives
\begin{small}
\[
 B=B_0+\frac{\beta N v_N}{1+\alpha}
       +O\left(\frac1{N\ell^2}+\frac{\alpha}{N\ell}\right).
\]
\end{small}
In \(Q=c^2-2cTB\), the \(v_0\) contribution leaves \(c^2-c(c-\beta)^2=O(1/N)\). The remaining endpoint and shift terms are
\begin{small}
\[
 \begin{aligned}
 -cT(2N-T)v_N^2&=-\frac{\alpha^2}{(\nu+\alpha)^2}+O(1/N),\\
 -\frac{2cT\beta N v_N}{1+\alpha}
 &=-\frac{2(\nu-\lambda)\alpha^2}{(1+\alpha)(\nu+\alpha)^2}+O(1/N).
 \end{aligned}
\]
\end{small}
Together with the sum of squares this proves \eqref{eq:energy}.

The shift can also be understood by first leaving \(\nu\) free in
\((\lambda-1/2,\lambda]\). On the scale \(\alpha=b/\sqrt{\ell}\), \eqref{eq:energy} switches sign at \(b=\nu/\sqrt{1+2(\nu-\lambda)}\) to leading order. This ratio is minimized at \(\nu=\min\{\lambda,2\lambda-1\}\), which gives \(C_h\).
For the entire interval \(b/\sqrt{\ell}\le\alpha\le A\), the remainder in \eqref{eq:energy} divided by \(\alpha^2\) is \(O(1/\ell+1/\sqrt{\ell})\). Using \(\nu\le\lambda\) gives
\begin{small}
\[
 \frac{(\nu+\alpha)^2 Q}{\alpha^2}
 \le\frac{\nu^2}{b^2}-[1+2(\nu-\lambda)]+o(1).
\]
\end{small}
Since \(b>C_h\), we obtain, for some fixed \(\eta>0\) and all sufficiently large \(N\), \(Q\le-\eta\alpha^2 .\)

\paragraph{Realization by planar projections.}
Let \(s:=4N/(\eta\alpha)\), so \(s=O(N\sqrt{\ell})\).
Consider the box \(1-2s b_i\le p_i\le1\) for \(0\le i<N\), and fix \(p_N=1\).
All entries in the box are positive since \(s b_0=O(1/\sqrt{\ell})\).
Define
\begin{small}
\[
 R_i(p):=\lambda+\delta\sum_{k<N}p_k+\sum_{k=i+1}^{N-1}p_k+(1-\lambda)p_i.
\]
\end{small}
Uniformly throughout the box,
\begin{small}
\[
 \begin{aligned}
 \left|\frac{R_i}{r_i}-1\right|
 &\le\frac{2s}{r_i}\left(\delta B+\frac{(N-i-1)B}{N}
                       +|1-\lambda| b_i\right)\\
 &=O(\sqrt{\ell}/N).
 \end{aligned}
\]
\end{small}
Here the mean of any suffix of the nonincreasing \(b_i\) is at most \(B/N\), and \(u_i/(N-i)=O(1/N)\).
Therefore the continuous map
\begin{small}
\[
 \mathcal T_i(p):=1-s\sum_{k=i}^{N-1}\frac{Y_k}{R_k(p)}\Delta u_k
\]
\end{small}
maps the box into itself. Indeed, for large $N$ the bound on $R_i/r_i$ puts $Y_i/R_i$ between $0$ and $2t_i$, and the increments $\Delta u_i$ are positive. Take a Brouwer fixed point and write \(T_i=Y_i/R_i\). Then
\begin{small}
\[
 \begin{gathered}
 p_i-p_{i+1}=-sT_i\Delta u_i,\\
 \sum_{i<N}(1-p_i)=sB[1+O(\sqrt{\ell}/N)] .
 \end{gathered}
\]
\end{small}
The slopes \(T_i\) remain strictly decreasing. For \(i<N-1\), the fixed point equations and \(R_i-R_{i+1}=(1-\lambda)p_i+\lambda p_{i+1}\) imply
\begin{small}
\[
 \begin{aligned}
 R_{i+1}(T_i-T_{i+1})&=r_{i+1}(t_i-t_{i+1})\\
 &~+t_i-p_iT_i-\lambda s T_i^2\Delta u_i.
 \end{aligned}
\]
\end{small}
The first term is bounded below by a constant times \(r_{i+1}d_i\gtrsim 1/(N\ell)\).
Since \(p_i\le1\), the middle difference is bounded below by \(-|t_i-T_i|=-O(\sqrt{\ell}/N^2)\). Also \(s T_i^2=O(\sqrt{\ell}/N)\) and
\(\Delta u_i=O(r_{i+1}d_i)\). Both adverse terms are \(o(r_{i+1}d_i)\).

Now define \(e=(1,0)^\top\), \(g_i=(p_i,\sqrt{s}\,u_i)^\top\) for \(0\le i\le N\), and
\begin{small}
\[
 \begin{gathered}
 x_0:=\lambda e+c\sum_{i<N}g_i,~~ x_i:=x_0-\sum_{k<i}g_k,\\
 n_i:=x_i-\lambda g_i=(R_i,\sqrt{s}Y_i)^\top~(i<N).
 \end{gathered}
\]
\end{small}
In this construction $g_N=e$ denotes the target gradient at $z_c$ and $g_i$ for $i<N$ denote the query gradients. The fixed point equation gives \(\langle n_i,g_i-g_{i+1}\rangle=0\).
The decreasing slopes imply that \(\langle n_i,g_j-g_{j+1}\rangle\) has the sign of \(T_i-T_j\), because \(\Delta u_j>0\).
Summing edges shows \(\langle n_i,g_i-g_j\rangle\ge0\) for every \(j\le N\). For \(i<N\), both coordinates of \(n_i\) and \(g_i\) are positive, so the supporting inequality also holds for the origin.
Thus for \(\mathcal K=\operatorname{conv}\{0,g_0,\ldots,g_N\}\), the function
\begin{small}
\[
 F(x):=\max_{g\in\mathcal K}\left\{\langle x,g\rangle-\frac{\lambda}{2}\|g\|^2\right\}
\]
\end{small}
has minimizer zero and gradient \(\operatorname{proj}_{\mathcal K}(x/\lambda)\). It generates the prescribed \(N\) gradients and gives \(z_c=\lambda e\), \(\nabla F(z_c)=e=g_N\). Indeed, completing the square identifies the unique maximizing vector as the indicated projection. For any increment \(u\), the change in \(F\) lies between its inner products with the maximizing vectors at \(x\) and at \(x+u\). Nonexpansiveness of projection makes the difference at most \(\|u\|^2/\lambda\), proving differentiability and the required Lipschitz bound.

Finally,
\begin{small}
\[
 \begin{aligned}
 \|x_0\|^2
 &=\left(T-csB[1+O(\sqrt{\ell}/N)]\right)^2+s c^2\\
 &=T^2+sQ+O(\ell)\\
 &\le(N+\lambda+\alpha)^2-4N\alpha+O(\ell)\\
 &<(N+\lambda)^2.
 \end{aligned}
\]
\end{small}
The error term follows from \(sB=O(\sqrt{\ell})\), and in the last comparison \(N\alpha\gtrsim N/\sqrt{\ell}\). Scaling \(F\) to \(\|x_0\|^{-2}F(\|x_0\|\cdot)\) and scaling the starting point by \(1/\|x_0\|\) gives the required strict lower bound for \(F\). Returning to \(f=F/h\) and embedding the plane in \(\mathbb R^d\) completes the construction.

\paragraph{Optimality over all preset coefficients.}
Fix $0<a<C_h<b$. The Huber example bounds the gain by $\alpha$ whenever $\alpha\le b/\sqrt{\log N}$. For larger $\alpha$, the planar or quadratic example gives a negative gain. Proposition~\ref{ap:long} and~\eqref{eq:huber-bound} give equality at $\alpha=a/\sqrt{\log N}$. Thus $a\le\sqrt{\log N}\,E_{N,d}(h)\le b$ for large $N$. Letting $a$ and $b$ approach $C_h$ proves the higher-dimensional claim of Theorem~\ref{thm:terminal}.

\appsubsection{The Huber interval at unit step size}\label{app:terminal}
For \(h=1\) we characterize equality in~\eqref{eq:huber-bound} at every finite budget, proving the last assertion of Lemma~\ref{lem:huber}. Here \(F=f\) and \(\Psi_t=\Phi_t\). We retain the normalization \(L=D=1\), \(x_\star=0\) and \(f_\star=0\).
Write \(z:=z_c\), \(q:=\nabla f(z)\), \(f_z:=f(z)\), \(g_i:=\nabla f(x_i)\), and \(f_i:=f(x_i)\). Thus
\begin{small}
\[
 x_i=x_0-\sum_{j<i}g_j,~~ z=x_0-c\sum_{j=0}^{N-1}g_j .
\]
\end{small}
Set \(\alpha=N(c-1)\) and define
\begin{small}
\[
 T:=1+Nc=N+1+\alpha,~ d_i:=(2i+1)T-2i(i+1).
\]
\end{small}
In particular, \(A:=A_N(\alpha)=\alpha^2+\alpha(1+\alpha)^2/N\) and \(H:=H_N(\alpha)=T\sum_{i=0}^{N-1}1/d_i\).
Sums over query indices run from \(0\) to \(N-1\) unless stated otherwise.

\subsubsection*{An interpolation identity}

The potential \(\Phi_t\) in~\eqref{eq:potential} retains the function value and distance terms used in Appendix~\ref{app:blocks}. For a convex function with a \(1\)-Lipschitz gradient, the interpolation inequality of \citet{THG} gives
\begin{small}
\[
 \begin{aligned}
 f(a)-f(b)-\langle\nabla f(b),a-b\rangle
 \ge \tfrac12\|\nabla f(a)-\nabla f(b)\|^2.
 \end{aligned}
\]
\end{small}
Apply this inequality first to \((0,x_i)\) and \((z,x_i)\), then to consecutive queries and to \((x_{N-1},z)\). The resulting slacks are all nonnegative, with
\begin{small}
\begin{align*}
 B_i&:=\langle g_i,x_i\rangle-f_i-\tfrac12\|g_i\|^2,\\
 C_i&:=f_z-f_i+\langle g_i,x_i-z\rangle-\tfrac12\|g_i-q\|^2,\\
 E_i&:=f_i-f_{i+1}-\tfrac12(\|g_i\|^2+\|g_{i+1}\|^2)
                         ~(i<N-1),\\
 E_{N-1}&:=f_{N-1}-f_z-\langle q,x_{N-1}-z\rangle\\
         &~-\tfrac12\|g_{N-1}-q\|^2 .
\end{align*}
\end{small}
Let \(\ell_i:=Nc-i\) and choose the nonnegative multipliers
\begin{small}
\[
 \begin{gathered}
 P_i:=2c,~~ R_i:=2c\left(\frac{T^2}{\ell_i(\ell_i+1)}-1\right),\\
 T_i:=\frac{2cT(i+1)}{\ell_i},~~ T_{-1}:=0.
 \end{gathered}
\]
\end{small}
Set \(\omega_i:=T_i-T_{i-1}=2cT^2/[\ell_i(\ell_i+1)]\), and let \(K\) be the symmetric matrix with entries
\begin{small}
\[
 \begin{aligned}
 K_{ii}&:=c^2-c\omega_i+T_i,\\
 K_{ij}&:=c^2-\frac{c}{2}(\omega_i+\omega_j)+\frac{\omega_j}{2}
 ~(i<j).
 \end{aligned}
\]
\end{small}
For \(u_i:=g_i-q\) and any symmetric matrix \(W\), write
\([W]_u:=\sum_{i,j}W_{ij}\langle u_i,u_j\rangle\). We claim that
\begin{small}
\begin{equation}\label{eq:block-cert-distance}
 \begin{aligned}
 &\Phi_0(x_0)-\Phi_{Nc}(z)\\
 &~=\sum_i(P_i B_i+R_i C_i+T_i E_i)+[K]_u .
 \end{aligned}
\end{equation}
\end{small}
Indeed, the coefficients of the \(f_i\) cancel because \(P_i+R_i=T_i-T_{i-1}\), and the coefficient of \(f_z\) is \(-2Nc\).
Substituting the expressions for \(x_i,z\) and writing \(g_i=q+u_i\), we subtract the weighted sum from the potential difference. All terms containing \(x_0\) or \(q\) cancel. The remaining coefficients of \(\|u_i\|^2\) and \(\langle u_i,u_j\rangle\) for \(i<j\) are \(c^2-c\omega_i+T_i\) and \(2c^2-c(\omega_i+\omega_j)+\omega_j\), respectively.

\subsubsection*{Reduction to a weighted sum of squares}

Define \(U:=\sum_i u_i\), \(y_i:=cU-\sum_{j<i}u_j\), and \(v_i:=y_i/(T-i)\) for \(0\le i\le N\).
Then
\begin{small}
\begin{equation}\label{tt:energy}
 \begin{aligned}
 \relax [K]_u&=cT\sum_{i=0}^{N-1}d_i\|v_i-v_{i+1}\|^2\\
       &~-\frac{cA}{(1+\alpha)^2}\|U\|^2.
 \end{aligned}
\end{equation}
\end{small}
To verify the identity, consider one scalar coordinate. Write \(w_i=(i+1)/(Nc-i)\) and set \(w_{-1}=u_N=0\). Summation by parts gives
\begin{small}
\begin{align*}
 \mathcal B
 &=\sum_i w_i(u_i-u_{i+1})y_{i+1}\\
 &=cU\sum_i(w_i-w_{i-1})u_i-\sum_i w_i u_i^2\\
 &~-\sum_i(w_i-w_{i-1})u_i\sum_{j<i}u_j .
\end{align*}
\end{small}
Since \(T_i=2cTw_i\) and \(\omega_i=2cT(w_i-w_{i-1})\), we have \([K]_u=c^2U^2-2cT\mathcal B\).
Substitution of \(u_i=y_i-y_{i+1}\) yields
\begin{small}
\[
 \begin{aligned}
 \mathcal B&=-\tfrac12\sum_i d_i(v_i-v_{i+1})^2\\
 &~+\frac{y_0^2}{2T}+\frac{(N-\alpha-1)y_N^2}{2(1+\alpha)^2}.
 \end{aligned}
\]
\end{small}
In this expansion, the cross terms and interior diagonal terms follow from
\(w_i+w_{i-1}=d_i/[(T-i)(T-i-1)]\) and \(d_{i-1}+d_i=4i(T-i)\), respectively.
The coefficients of \(y_0^2\) and \(y_N^2\) are \(0\) and \(-N/(1+\alpha)\).
Using \(y_0=cU\), \(y_N=(c-1)U\), and \(T(N-\alpha-1)=N^2-(1+\alpha)^2\) proves~\eqref{tt:energy}.

Each \(d_i=(2i+1)(T-i)-i\) is positive. Since \(v_0-v_N=U/[T(1+\alpha)]\), weighted Cauchy--Schwarz gives
\begin{small}
\begin{equation}\label{tt:energy-bound}
 [K]_u\ge\frac{c}{(1+\alpha)^2}(H^{-1}-A)\|U\|^2 .
\end{equation}
\end{small}
Equality holds when the increments \(v_i-v_{i+1}\) are proportional to \(1/d_i\).
In particular, \(AH\le1\) implies \(K\succeq0\). By~\eqref{eq:block-cert-distance},
\begin{small}
\[
 \Phi_{Nc}(z)\le\Phi_0(x_0)=\|x_0\|^2 .
\]
\end{small}
Smoothness implies \(\|z\|\ge\|q\|\), and interpolation with \(a=z,b=0\) gives \(f_z\ge\|q\|^2/2\).
Thus \(\Phi_{Nc}(z)\ge T^2\|q\|^2\).
From \(x_0=1\), the one-dimensional Huber function of threshold \(1/T\) has gradient \(1/T\) at every query and at \(z=1/T\). It follows that \(W_{N,1,d}(c)=1/T\) whenever \(AH\le1\).

\subsubsection*{A planar construction at finite amplitude}

When \(AH>1\), the equality case in~\eqref{tt:energy-bound} with \(U=1\) gives a negative quadratic form. We embed the corresponding scalar sequence in a planar GD trajectory on a single smooth convex function. The amplitude \(s\) determines the size of its transverse component. Taking \(s\) small locates the endpoint of the Huber interval. Finite choices of \(s\) yield the upper bounds in Figure~\ref{fig:mechanism}(a).

\paragraph{The scalar sequence.}
For \(N\ge1\) and \(\alpha>0\), put \(\delta:=\alpha/N=c-1\) and take the equality case
\begin{small}
\begin{equation}\label{tt:profile}
 \begin{aligned}
 v_i&:=\frac{c}{T}-\frac{1}{(1+\alpha)H}\sum_{j<i}\frac{1}{d_j},\\
 y_i&:=(T-i)v_i~(0\le i\le N),\\
 u_i&:=y_i-y_{i+1}~(i<N).
 \end{aligned}
\end{equation}
\end{small}
Then \(y_0=c\), \(y_N=\delta\), and \(\sum_i u_i=1\). Set \(u_N=0\).
The \(v_i\) decrease strictly to \(v_N=\delta/(1+\alpha)>0\).
At the two ends we obtain
\begin{small}
\begin{equation}\label{tt:global-endpoints}
 \begin{aligned}
 u_0&=\frac{c}{T}+\frac{1-1/T}{(1+\alpha)H},\\
 u_{N-1}&=\frac{1}{1+\alpha}\left(\delta+\frac{\alpha+2}{d_{N-1}H}\right).
 \end{aligned}
\end{equation}
\end{small}
For \(0\le i<N-1\), expanding \((T-i)d_{i+1}-(T-i-2)d_i=2T(T-i-1)\) gives
\begin{small}
\[
 u_i-u_{i+1}=\frac{2T(T-i-1)}{(1+\alpha)H d_i d_{i+1}}>0.
\]
\end{small}
Thus the quantities
\begin{small}
\[
 b_i:=\sum_{j=i}^{N-1}v_{j+1}(u_j-u_{j+1}),~~ B:=\sum_i b_i
\]
\end{small}
satisfy \(b_0\ge\cdots\ge b_{N-1}>0\) and \(b_0\le(c/T)u_0\).
Changing the order of summation yields \(B=\sum_i(i+1)v_{i+1}(u_i-u_{i+1})=\mathcal B\).
Equality in~\eqref{tt:energy-bound} therefore gives
\begin{small}
\begin{equation}\label{tt:negative}
 \begin{aligned}
 Q&:=c^2-2cTB=\frac{c}{(1+\alpha)^2}(H^{-1}-A),\\
 B&=\frac{c^2-Q}{2cT}.
 \end{aligned}
\end{equation}
\end{small}

\paragraph{A lower bound on the worst-case gradient norm.}
Suppose \(s>0\) and \(\gamma>1\) satisfy
\begin{small}
\begin{equation}\label{tt:global-amplitude}
 \begin{gathered}
 \gamma s(c/T)u_0<1,~~
 \frac{\gamma sB}{N}\le1-\frac1\gamma,\\
 \gamma\delta sB u_{N-1}<\frac{\alpha+2}{d_{N-1}H}.
 \end{gathered}
\end{equation}
\end{small}
We will show that for all \(d\ge2\),
\begin{small}
\begin{equation}\label{tt:global-finite-lower}
 W_{N,1,d}(c)\ge\bigl(T^2+sQ+c^2s^2B^2\bigr)^{-1/2}.
\end{equation}
\end{small}

\paragraph{Choosing the first coordinates.}
Consider the closed box \(1-\gamma s b_i\le p_i\le1\) for \(0\le i<N\).
The first condition in~\eqref{tt:global-amplitude} ensures that \(p_i>0\).
For \(p\) in this box, let
\begin{small}
\[
 \begin{gathered}
 r_i:=Nc-i,~~ \beta:=1+\delta\sum_k p_k,\\
 R_i:=R_i(p)=\beta+\sum_{k>i}p_k .
 \end{gathered}
\]
\end{small}
Since the \(b_k\) are nonincreasing, the sum of any suffix of length \(m\) is at most \(mB/N\).
Consequently,
\begin{small}
\[
 0\le r_i-R_i
 \le\gamma sB\left(\delta+\frac{N-i-1}{N}\right)
 =\frac{\gamma sB}{N}(r_i-1).
\]
\end{small}
The second condition in~\eqref{tt:global-amplitude} gives \(r_i/\gamma\le R_i\le r_i\).
Since \(y_{j+1}=r_jv_{j+1}\), the continuous map
\begin{small}
\[
 \mathcal T_i(p):=1-s\sum_{j=i}^{N-1}\frac{y_{j+1}(u_j-u_{j+1})}{R_j(p)}
\]
\end{small}
satisfies \(1-\gamma s b_i\le\mathcal T_i(p)\le1-s b_i\). Brouwer's fixed-point theorem gives a fixed point \(p\) in the box. With \(p_N=1\), its coordinates obey
\begin{small}
\begin{equation}\label{tt:global-normal-equations}
 \begin{gathered}
 R_i(p_i-p_{i+1})+s y_{i+1}(u_i-u_{i+1})=0,\\
 sB\le N-\sum_i p_i\le\gamma sB .
 \end{gathered}
\end{equation}
\end{small}

\paragraph{Realizing the sequence by projections.}
Let \(e:=(1,0)^\top\), \(g_i:=(p_i,\sqrt{s}\,u_i)^\top\) for \(0\le i\le N\), and
\begin{small}
\[
 \begin{gathered}
 x_0:=e+c\sum_{i<N}g_i,~~ x_i:=x_0-\sum_{j<i}g_j,\\
 n_i:=x_i-g_i=(R_i,\sqrt{s}\,y_{i+1})^\top~(i<N).
 \end{gathered}
\]
\end{small}
Here \(g_N=e\) denotes the desired gradient at the extrapolated output \(z=e\).
Equation~\eqref{tt:global-normal-equations} gives \(\langle n_i,g_i-g_{i+1}\rangle=0\).
To show that each \(n_i\) is a supporting normal to the full polygon, put
\(W_i=u_iR_i-p_i y_{i+1}\). Using \(R_i=R_{i+1}+p_{i+1}\) and
\(y_{i+1}=y_{i+2}+u_{i+1}\) in~\eqref{tt:global-normal-equations} gives, for \(i<N-1\),
\begin{small}
\[
 W_i-W_{i+1}=(u_i-u_{i+1})\left(R_i+\frac{s y_{i+1}^2}{R_i}\right)>0.
\]
\end{small}
At the last index \(R_{N-1}=\beta\), \(p_{N-1}=1-s\delta u_{N-1}/\beta\), and
\(1+\alpha-\beta\le\gamma\delta sB\). Hence, by~\eqref{tt:global-endpoints} and~\eqref{tt:global-amplitude},
\begin{small}
\[
 \begin{aligned}
 W_{N-1}&=u_{N-1}\left(\beta+\frac{s\delta^2}{\beta}\right)-\delta\\
 &\ge\frac{\alpha+2}{d_{N-1}H}-\gamma\delta sB u_{N-1}>0.
 \end{aligned}
\]
\end{small}
For \(1\le i<N\), positivity of \(W_i\) means \(y_i/(R_i+p_i)>y_{i+1}/R_i\).
Thus the slopes of the \(n_i\) decrease strictly with \(i\).
Each \(g_j-g_{j+1}\) has positive second coordinate and is orthogonal to \(n_j\).
It follows that \(\langle n_i,g_j-g_{j+1}\rangle\) is negative for \(j<i\) and positive for \(j>i\).
Summing along the edges yields \(\langle n_i,g_i-g_j\rangle\ge0\) for every \(j\le N\).
The origin also lies in the supporting half-space since
\(\langle n_i,g_i\rangle=R_i p_i+s y_{i+1}u_i>0\).

For \(\mathcal K:=\operatorname{conv}\{0,g_0,\ldots,g_N\}\), these inequalities are precisely the projection conditions
\(g_i=\operatorname{proj}_{\mathcal K}(x_i)\) for \(i<N\). The convex function
\begin{small}
\[
 f_{\mathcal K}(x):=\max_{g\in\mathcal K}
 \left\{\langle x,g\rangle-\tfrac12\|g\|^2\right\}
\]
\end{small}
has gradient equal to the unique maximizer \(\operatorname{proj}_{\mathcal K}(x)\), a \(1\)-Lipschitz map.
Since \(0\in\mathcal K\), the origin is a minimizer.
Thus GD on \(f_{\mathcal K}\) generates exactly the points \(x_i\), and the output \(e\in\mathcal K\) has gradient \(e\).
By~\eqref{tt:global-normal-equations} and~\eqref{tt:negative},
\begin{small}
\begin{equation}\label{tt:global-distance}
 \begin{aligned}
 \|x_0\|^2&=\left(1+c\sum_i p_i\right)^2+sc^2\\
 &\le(T-csB)^2+sc^2\\
 &=T^2+sQ+c^2s^2B^2 .
 \end{aligned}
\end{equation}
\end{small}
The quantity \(T-csB\) is positive since it is at least \(1+c\sum_i p_i\).
Writing \(r=\|x_0\|\), the rescaled objective \(r^{-2}f_{\mathcal K}(r\,\cdot)\) with initial point \(x_0/r\) has output gradient norm \(1/r\). Embedding the two coordinates in any higher dimension proves~\eqref{tt:global-finite-lower}.

\subsubsection*{The exact range of the Huber bound}

If \(AH>1\), then \(Q<0\) in~\eqref{tt:negative}. For any fixed \(\gamma>1\) and all sufficiently small \(s>0\), the conditions in~\eqref{tt:global-amplitude} hold and \(sQ+c^2s^2B^2<0\). Thus~\eqref{tt:global-finite-lower} gives \(W_{N,1,d}(c)>1/T\) for every \(d\ge2\). Combining this strict inequality with the interpolation bound gives \(W_{N,1,d}(c)=1/T\) if and only if \(AH\le1\) for \(d\ge2\).

For fixed \(N\), the product \(A_N(\alpha)H_N(\alpha)\) increases strictly on \((0,\infty)\).
Indeed, \(d_i\) is affine in \(\alpha\) with positive constant term, so \(d_i'/d_i<1/\alpha\), whereas \(A_N'/A_N\ge1/\alpha\). Each summand \(A_N T/d_i\) therefore increases strictly.
The product vanishes at \(0\) and exceeds \(1\) at \(\alpha=1\), since \(H\ge T/d_0=1\). Thus \(a_N\) is the unique solution in \((0,1)\) of
\begin{small}
\begin{equation}\label{eq:huber-root}
 A_N(a_N)H_N(a_N)=1.
\end{equation}
\end{small}

Writing \(\rho=(\sqrt{T^2+1}-T+1)/2\), partial fractions give
\begin{small}
\[
 H_N(\alpha)=\frac{T}{2\sqrt{T^2+1}}\left(
 \sum_{j=0}^{N-1}\frac{1}{j+\rho}
 +\sum_{k=1}^{N}\frac{1}{k+\alpha+\rho}\right).
\]
\end{small}
Uniformly for \(0\le\alpha\le1\), both sums equal \(\log N+O(1)\) and the prefactor is \(1/2+O(N^{-2})\).
Hence \(H_N(\alpha)=\log N+O(1)\) throughout this interval.
At the root, \(a_N^2+a_N(1+a_N)^2/N=1/H_N(a_N)\).
The second term is \(O(1/N)\), so \(a_N^2\log N\to1\). This proves the finite-budget assertion of Lemma~\ref{lem:huber}.
\leavevmode\phantomsection\label{pf:pair-interval}For $N=2$ the product $A_2(\alpha)H_2(\alpha)$ is $3312/3875$ at $\alpha=2/5$ and $5/4$ at $\alpha=1/2$. This proves the strict inequalities used in Section~\ref{sec:separation}.

\begin{figure}[!htb]
\centering
\includegraphics[width=0.85\columnwidth]{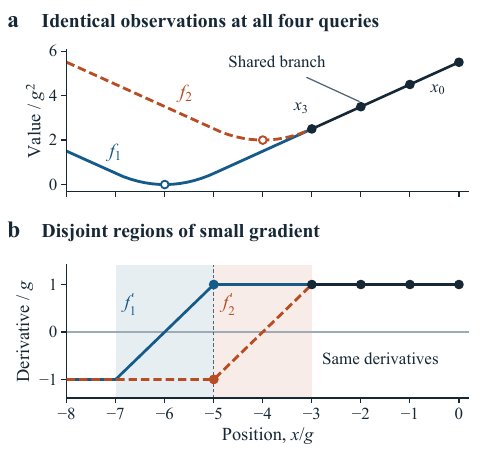}
\caption{Two objectives consistent with the same GD record in Lemma~\ref{lem:record}. We take \(d=1\), \(h=1\), \(N=4\) and \(g=1/6\). \textbf{(a)} The four queries (filled dots) lie on a common linear branch. Open circles mark the minimizers. \textbf{(b)} Each shaded interval contains the points where the corresponding derivative has magnitude strictly below \(g\). At their common boundary \(x=-5g\), the derivatives are \(g\) and \(-g\).}
\label{fig:record}
\end{figure}

\appsection{Fixed trajectories and periodic feedback}\label{app:feedback}
\appsubsection{The limit of postprocessing}\label{app:record}
\begin{proof}[Proof of Lemma~\ref{lem:record}]
In normalized units, take $x_0=0$ and a unit vector $e$. Set $g:=[3+h(N-1)]^{-1}$ and translate the Huber function from Appendix~\ref{app:prelim} to obtain
\begin{small}
\[
 \begin{aligned}
 f_1(x)&:=\phi_g(\langle e,x\rangle+1),\\
 f_2(x)&:=\phi_g(\langle e,x\rangle+1-2g)+2g^2.
 \end{aligned}
\]
\end{small}
Each has a minimizer within distance one, at $-e$ and $(-1+2g)e$, respectively. Along the points $x_i=-ihg e$, $0\le i<N$, the smaller Huber argument is at least $1-2g-(N-1)hg=g$. Thus both gradients are $ge$. The vertical shift cancels the difference in the linear branches, so the values also coincide. Induction gives the same record, including the same implied endpoint $x_N$.

Any deterministic rule returns a common $z$. The two scalar arguments at $z$ differ by $2g$, hence at least one has absolute value at least $g$. The corresponding gradient has norm $g$. The same construction works for any specified starting point by translation. Multiplying the coordinates by $D$ and objective values by $LD^2$ proves~\eqref{eq:record-bound}. The optimal values, which differ by \(2g^2\), are absent from the query record. Figure~\ref{fig:record} illustrates why any common output incurs the lower bound on at least one objective.
\end{proof}

\paragraph{Attainment on the line at the standard step size.}
\leavevmode\phantomsection\label{pf:scalar-rule}For \(h=1\) and \(d=1\), we give a deterministic rule attaining the lower bound in Lemma~\ref{lem:record}. Normalize \(L=D=1\). If a queried derivative is zero, return its query point. Otherwise reflect the line if necessary so that the last query \(x=x_{N-1}\) has derivative \(g>0\). Unit steps stay on one side of a minimizer, with nonincreasing derivatives. Writing \(R:=1-(x_0-x)\), we have
\begin{small}
\[
 g\le R\le 1-(N-1)g,~~ x_\star\in[x-R,x-g].
\]
\end{small}
The upper bound on \(R\) follows by summing the first \(N-1\) derivatives, each at least \(g\). The right endpoint of the interval follows from smoothness, and the left endpoint from the initial radius.

Return \(x-b\), where \(b:=\min\{2g,(R+g)/2\}\). By monotonicity and smoothness, \(g-b\le f'(x-b)\le\min\{g,R-b\}.\)
For the second upper bound, if \(x-b\le x_\star\) then the derivative is nonpositive and \(R-b\ge0\). Otherwise smoothness bounds it by \(x-b-x_\star\le R-b\). Substitution gives
\begin{small}
\[
 \begin{aligned}
 |f'(x-b)| &\le\min\left\{g,\frac{R-g}{2}\right\}\\
 &\le\min\left\{g,\frac{1-Ng}{2}\right\}\le\frac{1}{N+2}.
 \end{aligned}
\]
\end{small}
The last inequality follows by taking the intersection of the increasing and decreasing affine bounds. Restoring units gives \(LD/(N+2)\), the exact minimax value for deterministic postprocessing on the line.

\appsubsection{Additivity across blocks}\label{app:blocks}
We verify~\eqref{eq:shift} for each of the three schedules of Theorem~\ref{thm:additive}. The incoming progress is measured in GD steps, as in Appendix~\ref{app:prelim}.

\subsubsection*{Long blocks}
Proposition~\ref{ap:long} gives the shift for the first block and every subsequent block. All sufficiently large lengths are permitted simultaneously for a fixed $a<C_h$. To attain the leading constant in Theorem~\ref{thm:terminal}, take $a_r:=C_h r/(r+1)$ for $r\ge1$. Choose strictly increasing integer thresholds $K_r$ at least as large as the threshold in Proposition~\ref{ap:long} for $a_r$. For $K_r\le k<K_{r+1}$ choose $k(c-1)=a_r/\sqrt{\log k}$. Each block satisfies the same shift at $t=0$ and at every $t\ge\gamma$, and the first block leaves progress at least $\gamma$. For every fixed $d\ge2$, Theorem~\ref{thm:terminal} now gives $k(c-1)/E_{k,d}(h)\to1$.

\subsubsection*{Arbitrary block lengths}
For an arbitrary block length \(k\), we derive a sufficient condition in terms of the incoming progress \(t\). Use the scaled objective $F$ of Appendix~\ref{app:prelim} and set $\delta:=c-1$, $\alpha:=k\delta$. At the ordinary iterates $x_i$ let $g_i:=\nabla F(x_i)$ for $i<k$, and at the extrapolated output let $g_k:=q=\nabla F(z)$. Define $d_j:=g_{j-1}-g_j$ for $1\le j\le k$ and
\begin{small}
\[
 u_i:=g_i-q,~~ U:=\sum_{i<k}u_i=\sum_{j=1}^k j d_j .
\]
\end{small}
Set $b:=(\lambda-1)_+$ and $\zeta_t:=\kappa-(1-\kappa^2)_+/[2(t+1)]$.
\begin{proposition}\label{pr:test}
For any $t\ge0$, a sufficient condition for~\eqref{eq:shift} is
\begin{small}
\begin{equation}\label{eq:scalar-test}
 \alpha(1+\sqrt{k-1})+
 \frac{\alpha(1+\alpha)k}{t+k+b}\le\zeta_t .
\end{equation}
\end{small}
Once valid, the condition continues to hold at every larger incoming progress.
\end{proposition}

\begin{proof}
Put $W_i:=\|g_i\|^2-\|q\|^2$, $s:=ck$, and write $F_i:=F(x_i)$ for $i<k$, $F_k:=F(z)$. Smooth convex interpolation and cocoercivity imply for $j<k$
\begin{small}
\[
 \begin{aligned}
 2(F_{j-1}-F_j)&\ge\|g_{j-1}\|^2+\|g_j\|^2\\
 &~+(\lambda-1)\|d_j\|^2,\\
 W_{j-1}-W_j&\ge\kappa\|d_j\|^2 .
 \end{aligned}
\]
\end{small}
At $j=k$ the first inequality acquires the additional term $2\delta\langle q,\sum_{i<k}g_i\rangle$, since $x_{k-1}-z=g_{k-1}+\delta\sum_{i<k}g_i$. The last cocoercivity inequality becomes
\begin{small}
\begin{equation}\label{eq:last}
 W_{k-1}\ge\frac{\kappa-\alpha}{1+\alpha}\|d_k\|^2-
 \frac{2\delta}{1+\alpha}\left\langle d_k,\sum_{j<k}j d_j\right\rangle .
\end{equation}
\end{small}
Here and below $j<k$ in sums over differences means $1\le j<k$.

Let $D:=\|x_0\|^2-\Psi_s(z)$ and $H:=F_0-F_k-s\|q\|^2$. The identity
\begin{small}
\[
 \begin{aligned}
 \|x_0\|^2-\|z\|^2
 &=c\sum_{i<k}(2\langle x_i,g_i\rangle-\|g_i\|^2)\\
 &~-c\delta\left\|\sum_{i<k}g_i\right\|^2
 \end{aligned}
\]
\end{small}
and $2\langle x_i,g_i\rangle\ge2F_i+\lambda\|g_i\|^2$ give
\begin{small}
\begin{equation}\label{eq:Dinitial}
 \begin{aligned}
 D/c&\ge 2\sum_{i<k}(F_i-F_k)+(\lambda-1)\sum_{i<k}\|g_i\|^2\\
 &~-\delta\left\|\sum_{i<k}g_i\right\|^2-k(s+\lambda)\|q\|^2.
 \end{aligned}
\end{equation}
\end{small}
Weight the consecutive function inequalities by $j$ in~\eqref{eq:Dinitial} and by one for $2H$. Using $\sum_{i<k}g_i=kq+U$ gives
\begin{small}
\begin{align*}
 D/c &\ge\sum_{i<k}(2i+\lambda)W_i\\
     &~+(\lambda-1)\sum_{j=1}^k j\|d_j\|^2-\delta\|U\|^2,\\
 2H &\ge\sum_{i<k}(2+\delta-\text{\bfseries 1}_{\{i=0\}})W_i\\
    &~+(\lambda-1)\sum_{j=1}^k\|d_j\|^2-\delta\sum_{i<k}\|u_i\|^2.
\end{align*}
\end{small}
Expand $\Delta:=\Psi_t(x_0)-\Psi_{t+s}(z)=D+2tH+t(t+\lambda)W_0$. In both sums use $W_i\ge W_{k-1}+\kappa\sum_{j=i+1}^{k-1}\|d_j\|^2$. Collecting the coefficients of $W_{k-1}$ gives $P:=(t+ck)(t+k-1+\lambda)$. Put $\kappa_j:=\kappa$ for $j<k$ and $\kappa_k:=(\kappa-\alpha)/(1+\alpha)$. Substituting~\eqref{eq:last} gives
\begin{small}
\begin{align*}
 \Delta&\ge\sum_{j=1}^k (t+cj)P_j\|d_j\|^2\\
 &~-\frac{2\delta P}{1+\alpha}\left\langle d_k,\sum_{j<k}j d_j\right\rangle\\
 &~-c\delta\|U\|^2-t\delta\sum_{i<k}\|u_i\|^2 ,
\end{align*}
\end{small}
where $P_j:=\kappa_j(t+j-1+\lambda)+\lambda-1$.
Set $M_j:=(t+cj)(t+j+b)$ and $V:=\sum_{j=1}^kM_j\|d_j\|^2$. Under~\eqref{eq:scalar-test}, the first sum is at least $(\zeta_t-\alpha)V/(1+\alpha)$. For $\lambda\ge1$ this follows by dropping the last $\lambda-1$ in $P_j$. For $\lambda<1$, use $\kappa_j\ge \kappa_k$ and \((1-\lambda)(1+\kappa_k)=\frac{1-\kappa^2}{2(1+\alpha)}\)
to bound $P_j=\kappa_j(t+j-1+\lambda)+\lambda-1$ from below by $(t+j)(\zeta_t-\alpha)/(1+\alpha)$.

Since $P\le M_k$ and $M_k/M_j\le(k/j)^2$, Cauchy--Schwarz gives
\begin{small}
\[
 2P\left|\left\langle d_k,\sum_{j<k}j d_j\right\rangle\right|\le k\sqrt{k-1}\, V.
\]
\end{small}
Finally $\|U\|^2\le k\sum j^2\|d_j\|^2$ and $\sum_{i<k}\|u_i\|^2\le k\sum j\|d_j\|^2$ by applying Cauchy--Schwarz to each suffix. Since $j/(t+j+b)\le k/(t+k+b)$, the final two costs together are at most $\alpha kV/(t+k+b)$. The resulting lower bound is
\begin{small}
\[
 \Delta\ge \frac{V}{1+\alpha}
 \left(\zeta_t-\alpha(1+\sqrt{k-1})-\frac{\alpha(1+\alpha)k}{t+k+b}\right),
\]
\end{small}
as claimed.
\end{proof}

\paragraph{A simple uniform choice.}
For $h\le1$, $\zeta_t=\kappa$ at every $t\ge0$. If $h>1$, then $\kappa(n_h+1)\ge1$. Indeed otherwise $r=h-1>n_h/(n_h+2)$. For $n=n_h=2$ this implies $r^n(1+nh)>1$. For even $n\ge4$ use $(n/(n+2))^n>e^{-2}$ and $1+n(1+n/(n+2))\ge23/3>e^2$ to get the same contradiction. Thus for $t\ge n_h$ and $h>1$, $\zeta_t\ge\kappa/2$.

If $\alpha\le\kappa/(5\sqrt k)$, the left side of~\eqref{eq:scalar-test} is at most
\begin{small}
\[
 \begin{aligned}
 &\alpha(2+\sqrt{k-1})+\frac{\alpha^2 k}{t+k+b}\\
 &~\le\frac{\sqrt{5}}5\kappa +\frac{\kappa^2}{25(t+k+b)} .
 \end{aligned}
\]
\end{small}
When $\lambda\le1$ the last term is at most $\kappa/25$, and when $\lambda\ge1$ it is at most $2\kappa/25$. These bounds prove the arbitrary-length condition of Theorem~\ref{thm:additive}, including the option to start immediately for $h\le1$.

\subsubsection*{The entire Huber interval at \(h=1\)}
Here the matrices and slack variables are those in Appendix~\ref{app:terminal}, with $F=f$.
Consider a block of \(k\) GD steps with input \(x_0\), coefficient \(1\le c\le1+a_k/k\), and output \(z\). Set \(s:=ck\), \(\tau:=s+1\), and \(\alpha:=k(c-1)\).
Use the notation of~\eqref{eq:block-cert-distance} with \(N=k\) and \(T=\tau\). In particular,
\(u_i=g_i-q\) with \(q=\nabla f(z)\), and \(K\succeq0\) by~\eqref{tt:energy-bound}. Thus \(\Phi_s(z)\le\Phi_0(x_0)\).
To compose blocks, we also need two estimates comparing the function values and gradients at their endpoints.

\paragraph{Gradient monotonicity and objective decrease.}
We prove
\begin{small}
\[
 \|g_0\|^2-\|q\|^2\ge0,~~ f_0-f_z-s\|q\|^2\ge0 .
\]
\end{small}
Use superscripts $A,B$ to distinguish the two sets of nonnegative weights in the table below.
\begin{small}
\[
\begin{array}{c|ccc}
 &t_i&r_0&r_i\ (1\le i<k)\\ \hline
 A &2/(s-i)&t_0&t_i-t_{i-1}\\
 B &c(k+i+1)/(s-i)&1/k&t_i-t_{i-1}.
\end{array}
\]
\end{small}
Let $\delta_{i0}$ be the Kronecker delta. Define the symmetric matrices $W_J$, $J\in\{A,B\}$, by
\begin{small}
\begin{align*}
 (W_A)_{ii}&:=t_i^A-cr_i^A+\delta_{i0},\\
 (W_B)_{ii}&:=t_i^B-cr_i^B-\tfrac12\delta_{i0},\\
 (W_J)_{ij}&:=\tfrac12[-c(r_i^J+r_j^J)+r_j^J],~ i<j.
\end{align*}
\end{small}
Then
\begin{small}
\begin{align*}
 \|g_0\|^2-\|q\|^2
      &=\sum_i(t_i^A E_i+r_i^A C_i)+[W_A]_u,\\
 f_0-f_z-s\|q\|^2
      &=\sum_i(t_i^B E_i+r_i^B C_i)+[W_B]_u .
\end{align*}
\end{small}
Indeed $t_i-r_i-t_{i-1}=0$ for $i\ge1$ in both cases, while $t_0-r_0$
equals zero and one respectively. This balances the function values.
For the vector terms, insert $g_i=q+u_i$ as in
\eqref{eq:block-cert-distance}. For $i\ge1$, $r_i^A(s-i)=t_{i-1}^A$
and $r_i^B(s-i)=t_{i-1}^B+c$ cancel the mixed terms containing $q$.
The remaining quadratic coefficients give the displayed matrices.

Write $e:=(1,0,\dots,0)^\top$, $\text{\bfseries 1}:=(1,\dots,1)^\top$ and
$a:=(s+k+1)/(2\tau^2)$. Substitution in the matrix entries gives
$W_A=K/(c\tau^2)+J_A$ and $W_B=aK+J_B$, where
\begin{small}
\begin{align*}
 J_A&:=\frac{2}{\tau}I-\frac{c}{\tau^2}\text{\bfseries 1}\text{\bfseries 1}^\top
       -\frac{c}{\tau}(e\text{\bfseries 1}^\top+\text{\bfseries 1}e^\top)+ee^\top,\\
 J_B&:=\frac{s}{\tau}I-ac^2\text{\bfseries 1}\text{\bfseries 1}^\top
       +\frac{c}{2\tau}(e\text{\bfseries 1}^\top+\text{\bfseries 1}e^\top)-\tfrac12ee^\top.
\end{align*}
\end{small}
We check positivity for $k\ge2$ throughout $0\le\alpha\le1$. For each
scalar coordinate $\xi\in\mathbb R^k$, take the reduced coordinates
$w:=\xi_0$ and $v:=\sum_{i=1}^{k-1}\xi_i$. The identity terms have positive
coefficients. At fixed $w,v$, both forms are minimized at
$\xi_i=v/(k-1)$ for $i\ge1$. Denote the two resulting $2$-by-$2$
matrices in the coordinates $(w,v)$ by $M_A,M_B$.
Their lower-right entries and determinants are
\begin{small}
\begin{align*}
 (M_A)_{22}&=\frac{ck+c+2}{(k-1)\tau^2},\\
 \det M_A&=\frac{-F_A}{k^2(k-1)\tau^3},\\
 (M_B)_{22}&=\frac{s}{(k-1)\tau}-ac^2,\\
 \det M_B&=\frac{-(\alpha+k)F_B}{4k^2(k-1)\tau^3},
\end{align*}
\end{small}
where
\begin{small}
\begin{align*}
 F_A&=(k-1)\alpha^3+(2k^2+k-1)\alpha^2\\
    &~+(k^3+k)\alpha-2k^3-4k^2,\\
 F_B&=(k+1)\alpha^3+(2k^2+k+1)\alpha^2\\
    &~+(k^3-2k^2-k)\alpha-2k^3 .
\end{align*}
\end{small}
Here $F_A\le F_A(1)=-k^3-2k^2+3k-2<0$. For $k\ge3$,
$F_B\le F_B(1)=-k^3+k+2<0$. When $k=2$, $F_B$ is convex in $\alpha$ and
both endpoint values are negative. Finally $(M_B)_{22}$ has the sign of
$2k^2(s+1)-(k-1)s(s+k+1)$. This concave polynomial takes the positive
values $3k^2+k$ and $2(k^2+k+1)$ at $s=k$ and $s=k+1$, respectively.
Thus both reduced forms, and consequently both corrections, are positive
definite. Since $K$ is positive semidefinite, both $W_A$ and $W_B$ are
positive semidefinite.

For $k=1$, $H_1=1$ and $A_1(\alpha)=1$ has the solution
$1+\alpha=\sqrt2$, so $1\le c\le\sqrt2$. Direct substitution in the
original scalar matrices gives $K=2-c^2$, $W_A=2/c-1$, and
$W_B=3/2-c$. All three are nonnegative on this closed interval. This completes the proof of both endpoint estimates.

\paragraph{The shift for every incoming index.}

For any \(t\ge0\), expanding~\eqref{eq:potential} gives
\begin{small}
\begin{align*}
 \Phi_{t+s}(z)-\Phi_t(x_0)
 &=\Phi_s(z)-\Phi_0(x_0)\\
 &~+2t\bigl(f_z-f_0+s\|q\|^2\bigr)\\
 &~+t(t+1)\bigl(\|q\|^2-\|g_0\|^2\bigr).
\end{align*}
\end{small}
All three terms are nonpositive. This proves~\eqref{eq:shift} for every $t\ge0$ throughout the finite Huber interval.

\paragraph{Completion of the proof of Theorem~\ref{thm:additive}.}
\leavevmode\phantomsection\label{pf:last-pair}For the arbitrary-length schedule a positive admissible even prefix has $n\ge n_h$. In the other cases the shift has been proved from index zero or from every nonnegative index. The incoming index at block $j$ is $n+\sum_{i<j}c_i k_i$, so Appendix~\ref{app:prelim} yields both exact values in~\eqref{eq:periodic-bounds}. Since $N$ satisfies the ordinary GD condition, comparison with~\eqref{eq:equivalent-steps} gives~\eqref{eq:additive-gain}. At $h=1$, $k=2$ and $c=6/5$, applying the shift only on the final pair after $N-2$ ordinary steps yields $2/5$ for every $N\ge2$. Applying it to all three pairs at $N=6$ yields $6/5>B_1$. This proves the claimed separation from Lemma~\ref{lem:record}.

\appsection{Periodic extrapolation and convergence}\label{app:rule}
\appsubsection{Warm-up and cycle guarantees}\label{app:general}
\paragraph{Arbitrary periods.}
For the rule in Section~\ref{sec:arbitrary-periods}, the prefix of \(n_h\) steps satisfies~\eqref{ap:residual}. By the uniform bound in Appendix~\ref{app:blocks}, the shift~\eqref{eq:shift} then holds on every subsequent block with
\begin{small}
\[
  1\le c\le c_{h,k},~~ k(c_{h,k}-1)=\frac{B_h}{5\sqrt{k}}.
\]
\end{small}
In particular, for \(c=c_{h,k}\), the \(r\)-th endpoint has index \(n_h+rkc\) in \(\Psi\) and \(h(n_h+rkc)\) in \(\Phi\). Thus the gain at budget \(N=n_h+rk\) is \(rB_h/(5\sqrt{k})\), giving~\eqref{eq:period-gain}. The first cycle at which this gain exceeds the bound \(B_h\) of Lemma~\ref{lem:record} is \(\lfloor5\sqrt{k}\rfloor+1\).

\paragraph{Two-step cycles.}
Theorem~\ref{thm:general} permits \(c\) up to \(c_h\), which exceeds \(c_{h,2}\). The proof below establishes the shift of \(2hc\) in \(\Phi\) over this larger interval. We first determine a sufficient initial index.

\subsubsection*{A sufficient starting index}\label{pf:start}
Normalize \(L=D=1\), \(x_\star=0\), \(f_\star=0\), and put
\begin{small}
\[
 T_h:=\begin{cases}
 2h,&0<h\le 3/2,\\
 (6h-15/2)/(2-h),&3/2<h<2 .
 \end{cases}
\]
\end{small}
By~\eqref{ap:residual}, $\Phi_{hn_h}(x_{n_h})\le\|x_0\|^2$.
The same warm-up satisfies \(hn_h\ge T_h\).
For \(h\le3/2\) one has \(n_h=2\) since \((1-h)^2(1+2h)-1=h^2(2h-3)\).
For \(h>3/2\) let \(V_h:=T_h/h\), which increases in \(h\).
On the three successive intervals \((3/2,13/8]\),
\((13/8,17/10]\), and \((17/10,7/4]\), take \(m=4,6,8\), respectively.
For each such interval $(a,b]$, direct substitution gives $(a-1)^{m-2}(1+(m-2)a)\ge1$ and $V_b\le m$. The first expression increases strictly with $a$, so the preceding even budget fails throughout the interval. Since \(v\mapsto\log(1+hv)/v\) decreases for \(v>0\), all smaller positive even budgets fail as well. Thus $n_h\ge m\ge V_h$.
For \(7/4\le h<2\), write \(\delta=2-h\). Then
\begin{small}
\[
\begin{aligned}
 -V_h\log(1-\delta)
 &\le\frac{9/2-6\delta}{(2-\delta)(1-\delta)}\\
 &<\frac52<\log 13\le\log(1+hV_h).
 \end{aligned}
\]
\end{small}
Here $-\log(1-\delta)\le\delta/(1-\delta)$, the difference between $(5/2)(2-\delta)(1-\delta)$ and $9/2-6\delta$ is $(5/2)(\delta-3/10)^2+11/40$, and $1+hV_h=9/(2\delta)-5\ge13$.
The same monotonicity in \(v\) gives \(n_h>V_h\) on this last interval.

\subsubsection*{The two-step potential inequality}\label{pf:pair-shift}
For any \(c\in[1,c_h]\), put \(w:=hc\), \(s:=2w\), \(\ell :=2w-h\).
With \(p:=\nabla f(x)\), \(y:=x-hp\), \(r':=\nabla f(y)\),
\(z:=x-w(p+r')\), \(q:=\nabla f(z)\), we will prove
\begin{small}
\[
                 \Phi_{t+s}(z)\le\Phi_t(x)~~(t\ge T_h).
\]
\end{small}
The difference \(\Phi_t(x)-\Phi_{t+s}(z)\) equals
\(A+2tB+t(t+1)C\), where
\begin{small}
\begin{align*}
 A&:=\|x\|^2-\Phi_s(z),\\
 B&:=f(x)-f(z)-s\|q\|^2,\\
 C&:=\|p\|^2-\|q\|^2 .
\end{align*}
\end{small}
Write \(g_a:=\nabla f(a)\) and use the interpolation slack
\begin{small}
\[
 I(a,b):=f(a)-f(b)-\langle g_b,a-b\rangle
         -\tfrac12\|g_a-g_b\|^2\ge0 .
\]
\end{small}
Define \(J(a,b):=I(a,b)+I(b,a)\) and
\begin{small}
\[
 \begin{aligned}
 \mathcal I&:=\big(I(0,x),I(0,y),I(z,x),\\
           &\hspace{3em} I(z,y),I(x,y),I(y,z)\big),\\
 R&:=I(x,y)+I(y,z)+I(z,x).
 \end{aligned}
\]
\end{small}
For \(d:=r'-p\), \(e:=q-r'\), write
\begin{small}
\[
 Q(K):=K_{11}\|d\|^2+2K_{12}\langle d,e\rangle+K_{22}\|e\|^2.
\]
\end{small}
Use the constants
\begin{small}
\[
 U:=\frac{4w(1+2w)}{\ell},~ V:=\frac{4w}{\ell},~
 \eta:=\frac{2(w-h)}{\ell},
\]
\end{small}
\begin{small}
\[
 \alpha:=\frac{2(1-w\eta)}h,~~ \theta:=\frac{2}{\ell}-\eta
\]
\end{small}
and the two vectors
\begin{small}
\[
 \begin{aligned}
 a&:=(2w,2w,1,U-1-4w,1+2w,U),\\
 b&:=(0,0,1/2,V-3/2,3/2,V).
 \end{aligned}
\]
\end{small}
Expanding the slacks gives
\begin{small}
\begin{align*}
 A&=\langle a,\mathcal I\rangle+Q(K_A),\\
 B&=\langle b,\mathcal I\rangle+Q(K_B),\\
 C&=\alpha J(x,y)+\theta J(y,z)+\eta R+Q(K_C).
\end{align*}
\end{small}
Here \(K_A,K_B,K_C\) are symmetric. For \(K_A\) and
\(K_B\), the entries are
\begin{small}
\begin{align*}
 (K_A)_{11}&=1+w-w^2,\\
 (K_A)_{12}&=1/2-2w(1+2w)+Uw/2,\\
 (K_A)_{22}&=U-4w-4w^2,\\
 (K_B)_{11}&=1-w/2,\\
 (K_B)_{12}&=1/4-2w+Vw/2,\\
 (K_B)_{22}&=V-2w-1/2.
\end{align*}
\end{small}
The third matrix is diagonal, with
\begin{small}
\[
 (K_C)_{11}=B_h+\eta(1-wB_h),~~
 (K_C)_{22}=(2-\ell)/\ell .
\]
\end{small}

\subsubsection*{Nonnegativity of the decomposition}
The coefficient range gives \(h\le w\le\ell\le(h+2)/2<2\). Hence \(V\ge2\), \(U=V(1+2w)\ge2+4w\), and \(0\le w\eta\le\ell-h\le(2-h)/2<1 .\)
Together with \(\theta=(2-\ell+h)/\ell>0\), these bounds give nonnegative weights for every interpolation slack.

To verify the quadratic part, put
\begin{small}
\begin{align*}
 M_0&:=K_A+2T_h K_B+T_h(T_h+1)K_C,\\
 M_1&:=2K_B+(2T_h+1)K_C.
\end{align*}
\end{small}
For \(u,v>0\), set \(w=h+(2-h)v/[4(1+v)]\) and use the two substitutions
\begin{small}
\[
 \begin{aligned}
 h&=\frac{3u}{2(1+u)} & (0<h<3/2),\\
 h&=\frac{3+4u}{2(1+u)} & (3/2<h<2).
 \end{aligned}
\]
\end{small}
For \(M=K_C,M_0,M_1\), write \(M_{11}\) and \(\det M=M_{11}M_{22}-M_{12}^2\) as reduced fractions \(P(u,v)/Q(u,v)\) of coprime integer polynomials with \(Q(1,1)>0\). The original denominators are products of positive constants and powers of \(h,\ell,2-h\), so \(Q>0\) on the open quadrant. To expand the numerators, use
\begin{small}
\[
 [u^iv^j](AB)=\sum_{r=0}^i\sum_{s=0}^j
 [u^rv^s]A\, [u^{i-r}v^{j-s}]B .
\]
\end{small}
Each pair below gives the number of nonzero coefficients in \(P\) and their minimum.
\begin{small}
\[
\begin{array}{@{}cc|cc@{}}
 h & M & M_{11} & \det M\\ \hline
 (0,3/2) & K_C & (11,48)  & (19,67)\\
         & M_0 & (19,832) & (45,12288)\\
         & M_1 & (14,32)  & (34,1024)\\ \hline
 (3/2,2) & K_C & (9,48)   & (12,67)\\
         & M_0 & (24,6624)& (60,44100)\\
         & M_1 & (12,204) & (30,6913)
\end{array}
\]
\end{small}
Both leading principal minors are positive in the interior. The matrices remain positive semidefinite at the endpoints of the coefficient interval and at \(h=3/2\) by continuity, since \(\ell\ge h>0\) and both formulas for \(T_h\) give \(3\) at \(h=3/2\). Thus for every \(t\ge T_h\) the residual matrix satisfies
\begin{small}
\[
 M_0+(t-T_h)M_1+(t-T_h)^2 K_C\succeq0 .
\]
\end{small}
Together with the nonnegative interpolation terms, this proves \(\Phi_{t+s}(z)\le\Phi_t(x)\).

\paragraph{Completion of the proof.}
The initial index is $hn_h\ge T_h$. A pair advances it by $2hc_j>0$, so induction gives
\begin{small}
\[
 S=hn_h+2h\sum_{j=1}^r c_j=hN+2h\sum_{j=1}^r(c_j-1).
\]
\end{small}
Appendix~\ref{app:prelim} gives both exact worst-case values and the corresponding attaining examples. With $c_j=c_h$ we obtain~\eqref{eq:general-worst-case} and $A_r=rB_h/2$. The first cycle strictly improves on ordinary GD. From the third cycle onward $A_r>B_h$, exceeding the postprocessing bound in Lemma~\ref{lem:record}.

\subsubsection*{GD with a matched step size}\label{pf:matched}
We prove the comparison in Section~\ref{sec:two-step} for both the two-step rule and the arbitrary-period rule. After the common warm-up, let GD take \(k_j\) steps of normalized size \(w_j:=hc_j\) on block \(j\). We consider the two-step schedules of Theorem~\ref{thm:general} and arbitrary block lengths with \(1\le c_j\le c_{h,k_j}\). In either case,
\begin{small}
\[
 h\le w_j\le hc_h=\frac{3h+2}{4}<2 ,
\]
\end{small}
since \(hc_{h,k}=h+(2-h)/(5k^{3/2})\).

For one such step write \(w:=w_j\), \(p:=\nabla f(x)\), \(y:=x-wp\), \(q:=\nabla f(y)\) and \(d:=p-q\). Smooth convex interpolation gives
\begin{small}
\[
\begin{aligned}
 2\langle x,p\rangle&\ge 2f(x)+\|p\|^2,\\
 2(f(x)-f(y))&\ge w(\|p\|^2+\|q\|^2)\\
 &~ +(1-w)\|d\|^2 .
\end{aligned}
\]
\end{small}
Moreover, \(w\langle p,d\rangle\ge\|d\|^2\) by cocoercivity. Expanding the potential in~\eqref{eq:potential} and applying these inequalities yields
\begin{small}
\[
\begin{aligned}
 &\frac{\Phi_t(x)-\Phi_{t+w}(y)}{t+w}\\
 &~\ge(t+1)(\|p\|^2-\|q\|^2)+(1-w)\|d\|^2\\
 &~\ge\frac{t(2-w)+2-w^2}{w}\|d\|^2 .
\end{aligned}
\]
\end{small}
For \(t\ge T_h\) and \(h\le w\le hc_h=(3h+2)/4\), the numerator in the last line is smallest at \(t=T_h\) and \(w=hc_h\). At this point, sixteen times the numerator equals
\begin{small}
\[
 \begin{cases}
  -33h^2+36h+28,&0<h\le3/2,\\
  -9h^2+60h-62,&3/2<h<2 .
 \end{cases}
\]
\end{small}
Both expressions are at least \(31/4\) on their respective intervals. Thus \(\Phi_{t+w}(y)\le\Phi_t(x)\) for every \(t\ge T_h\). The warm-up ends at \(hn_h\ge T_h\), and the matched GD steps advance the index by \(k_jw_j\) per block. At every block endpoint the resulting index \(S_m=hn_h+h\sum_{j=1}^m k_jc_j\)
coincides with the index for feedback. The readout in~\eqref{ap:readout} gives the same upper bounds for the two schedules. On the linear branch of a Huber function, both travel the same distance in each complete block. The two choices of slope in Appendix~\ref{app:prelim} therefore attain the bounds for both schedules, separately for the gradient norm and the objective error. This proves equality of the worst-case values in~\eqref{eq:periodic-bounds}.

\appsubsection{Convergence of the iterates}\label{app:conv}
Fix a convex objective \(f\) and an arbitrary minimizer \(x_\star\). We now work in the original units.

\begin{proposition}[Convergence for a fixed period]\label{ap:convprop}
Let \(0<h<2\), \(k\ge1\) and \(c\ge1\) be fixed. If \(k(c-1)<B_h\), then the block endpoints and all intermediate GD iterates converge to a common minimizer. The conclusion holds from any starting point in \(\mathbb R^d\).
\end{proposition}
\begin{proof}
Consider \(v_0:=x\), \(v_{i+1}:=v_i-(h/L)\nabla f(v_i)\) for \(i<k\), and \(z:=x+c(v_k-x)\). By cocoercivity at \(x_\star\),
\begin{small}
\[
 \|v_{i+1}-x_\star\|^2
 \le\|v_i-x_\star\|^2-B_h\|v_{i+1}-v_i\|^2 .
\]
\end{small}
The affine update satisfies
\begin{small}
\[
\begin{aligned}
 \|z-x_\star\|^2&=(1-c)\|x-x_\star\|^2+c\|v_k-x_\star\|^2\\
 &~+c(c-1)\|v_k-x\|^2 .
 \end{aligned}
\]
\end{small}
Applying Cauchy--Schwarz to the sum of the \(k\) displacements gives \(\|v_k-x\|^2\le k\sum_{i<k}\|v_{i+1}-v_i\|^2\). Hence
\begin{small}
\begin{equation}\label{ap:fejer}
\begin{aligned}
 &\|z-x_\star\|^2\le\|x-x_\star\|^2\\
 &~-c[B_h-k(c-1)]\sum_{i<k}\|v_{i+1}-v_i\|^2 .
 \end{aligned}
\end{equation}
\end{small}
The coefficient is strictly positive. The distances of the endpoints to every minimizer are nonincreasing, and summing~\eqref{ap:fejer} over blocks bounds the sum of the squared inner displacements. In particular the gradients at the block starts tend to zero. The bounded endpoint sequence admits a convergent subsequence in finite dimensions. By continuity of the gradient and convexity its limit \(\bar x\) is a minimizer. Taking \(x_\star=\bar x\) in~\eqref{ap:fejer} shows that the distances to this point decrease to zero along the entire sequence. For each inner iterate the squared distance to its block start is bounded by \(k\) times the sum of squared displacements in that block, which tends to zero.
\end{proof}

Both prescribed rules satisfy \(k(c-1)\le B_h/2\). Hence the coefficient of the sum in~\eqref{ap:fejer} is at least \(B_h/2\), even if feedback begins immediately. The same proof applies to a fixed period with varying coefficients satisfying this uniform bound, including the full interval in Theorem~\ref{thm:general}.

After warm-up, fix \(c=c_{h,k}\) or use \(c=c_h\) when \(k=2\). Write \(N=n_h+rk\) and \(S_r=hn_h+hc(N-n_h)\). Dividing the exact worst-case gradient norm and objective error by the corresponding GD values gives the respective ratios
\begin{small}
\[
 \frac{1+hN}{1+S_r}\longrightarrow\frac1c,
 ~~
 \frac{2+4hN}{2+4S_r}\longrightarrow\frac1c .
\]
\end{small}
Both limits hold as \(r\to\infty\) with \(h\) and \(k\) fixed. The convergence argument applies without a prefix, while the sharp ratios above use the prescribed start.

\appsubsection{Stochastic gradients}\label{app:noise}
Let \(\mathcal F_i\) contain the history before query \(i\), including its location \(v_i\). A call returns \(\widehat g_i=\nabla f(v_i)+\xi_i\), with
\begin{small}
\[
 \mathbb E[\xi_i\mid\mathcal F_i]=0,~~
 \mathbb E[\|\xi_i\|^2\mid\mathcal F_i]\le\sigma^2 .
\]
\end{small}
Each inner step uses a fresh draw whose distribution may depend on the current query. The stochastic Runge--Kutta scheme of \citet{srkcd} shares a draw across stages. Under random reshuffling the conditional mean can depend on which examples remain in the current pass.

\subsubsection*{Average stationarity at the query points}
The following argument allows nonconvex objectives and uses smoothness and a lower bound \(f_{\inf}\). In each block let \(v_0:=x\), \(v_{i+1}:=v_i-\eta\widehat g_i\), \(0\le i<k\), and \(z:=x+c(v_k-x)\). We restart at \(z\) and use \(v_{j,i}\) to distinguish the \(i\)-th query of block \(j\).

\begin{proposition}[Stationarity with periodic feedback]\label{ap:station}
Fix \(k\ge1\), \(c\ge1\), \(N=mk\) and \(\eta>0\). Set \(M:=1+k(c-1)\) and \(a:=1-L\eta M/2\). If \(a>0\), then
\begin{small}
\begin{equation}\label{ap:stationbound}
\begin{aligned}
 &\frac1N\sum_{j=1}^{m}\sum_{i=0}^{k-1}
 \mathbb E\|\nabla f(v_{j,i})\|^2\\
 &~~\le\frac{f(y_0)-f_{\inf}}{c\eta aN}
    +\frac{L\eta M\sigma^2}{2a}.
 \end{aligned}
\end{equation}
\end{small}
Here \(N=mk\) counts only calls after any warm-up, and \(y_0\) denotes the starting point of the first block. For a random start replace \(f(y_0)\) by its expectation.
\end{proposition}

\begin{proof}
Write \(\mathbb E_x\) for expectation conditional on the history at the start of the block and \(H:=\sum_{i<k}\mathbb E_x\|\nabla f(v_i)\|^2\). The one-step smoothness inequality and conditional unbiasedness give
\begin{small}
\[
\begin{aligned}
 \mathbb E_x[f(v_k)-f(x)]&\le-\eta(1-L\eta/2)H\\
 &~+Lk\eta^2\sigma^2/2,\\
 \mathbb E_x\|v_k-x\|^2&\le k\eta^2(H+k\sigma^2).
 \end{aligned}
\]
\end{small}
The second bound follows by Cauchy--Schwarz applied to the sum of sampled gradients, then the conditional second-moment bound at each query. Since \(u\mapsto L\|u\|^2/2-f(u)\) is convex, applying its convexity inequality at \(v_k=(1-1/c)x+z/c\) gives
\begin{small}
\[
 f(z)\le cf(v_k)-(c-1)f(x)+\tfrac12Lc(c-1)\|v_k-x\|^2 .
\]
\end{small}
Substituting the two conditional estimates yields
\begin{small}
\[
 \mathbb E_x[f(z)-f(x)]\le -c\eta aH+\tfrac12Lc k\eta^2M\sigma^2.
\]
\end{small}
Taking expectations, summing over the \(m\) blocks, and using \(f(y_m)\ge f_{\inf}\) proves~\eqref{ap:stationbound}.
\end{proof}

With \(h=L\eta\), the condition \(a>0\) is equivalent to \(k(c-1)<B_h\). For fixed \(k,c\) and \(\eta_N=\Theta(N^{-1/2})\) held constant within each run, \(a\) stays bounded away from zero as \(N\) grows. The average in~\eqref{ap:stationbound} is then \(O(N^{-1/2})\). This rate also holds when the average includes the prescribed warm-up. Eventually \(h\le1\) and \(n_h=2\). Each warm-up step increases the expected objective by at most \(L\eta_N^2\sigma^2/2\). Since \(\|\nabla f(x)\|^2\le 2L(f(x)-f_{\inf})\) by smoothness, the two extra terms in the sum and the expected initial gap for the feedback phase are all \(O(1)\).

\paragraph{Coefficients that depend on the step size.}
The variance term in~\eqref{ap:stationbound} equals \(hM\sigma^2/(2-hM)\). At fixed \(k\), the deterministic choices of Section~\ref{sec:general} give
\begin{small}
\[
 \begin{aligned}
 hM&=h+\frac{2-h}{5\sqrt{k}}
       &&\text{for } c=c_{h,k},\\
 hM&=1+\frac{h}{2}
       &&\text{for } k=2,\ c=c_h.
 \end{aligned}
\]
\end{small}
As \(h\to0\), the corresponding terms in the bound tend to \(\sigma^2/(5\sqrt{k}-1)\) and \(\sigma^2\), respectively. For a fixed \(c\), the variance term instead tends to zero.

\subsubsection*{Finite-budget separation for the last output}
For the convex class of Section~\ref{sec:setup}, couple the noisy and exact runs at the same initial point and with the same prescribed schedule.

\begin{proposition}[Last output under a variance cap]\label{prop:chain-noisy-separation}
Suppose the exact-gradient schedule satisfies~\eqref{eq:periodic-bounds} with prefix length \(n\) and \(b_j:=k_j(c_j-1)\in[0,B_h]\). For \(N:=n+\sum_j k_j\) and \(S_m:=h(N+A_m)\), set
\begin{small}
\[
 R:=n+\sum_{j=1}^m k_j c_j(1+b_j).
\]
\end{small}

For the stochastic output \(\widehat y_m\) at step size \(h/L\),
\begin{small}
\begin{equation}\label{eq:chain-noisy-gradient}
 \mathbb E\|\nabla f(\widehat y_m)\|
 \le\frac{LD}{1+S_m}+h\sigma\sqrt R.
\end{equation}
\end{small}
If \(A_m>B_h\), this bound is strictly below the worst-case expected gradient norm of any deterministic rule applied to the ordinary SGD record whenever
\begin{small}
\begin{equation}\label{ap:noisewindow}
 \frac{\sigma}{LD}<
 \frac{A_m-B_h}{\sqrt R\,(1+S_m)(1+hN+2-h)} .
\end{equation}
\end{small}
Both worst cases use the same objectives, initial points and oracle class. Each rule may use all sampled gradients, exact function values at queries and known parameters.
\end{proposition}

\begin{proof}
For \(G:=I-(h/L)\nabla f\) and \(u:=G(a)-G(a')\), set \(e:=a-a'\). Cocoercivity implies \(\|u\|^2+B_h\|u-e\|^2\le\|e\|^2.\)
Within a block of length \(k\) and coefficient \(c\) let \(e_i\) be the stochastic iterate minus its exact counterpart after \(i\) inner updates. Put \(b:=k(c-1)\). At the next update \(e_{i+1}=u_i-(h/L)\xi_i\), where \(u_i\) is the difference after applying \(G\) to the current inputs. Conditioning on the history just before this call and using \(0\le b\le B_h\) gives
\begin{small}
\[
\begin{aligned}
 &\mathbb E\big[\|e_{i+1}\|^2+b\|e_{i+1}-e_i\|^2\mid\mathcal F_i\big]\\
 &~\le \|e_i\|^2+(1+b)(h/L)^2\sigma^2 .
 \end{aligned}
\]
\end{small}
The difference \(e^+=(1-c)e_0+ce_k\) after feedback satisfies
\begin{small}
\[
 \begin{aligned}
\|e^+\|^2&=(1-c)\|e_0\|^2+c\|e_k\|^2\\
 &~+c(c-1)\|e_k-e_0\|^2\\
 &\le (1-c)\|e_0\|^2+c\|e_k\|^2\\
 &~+cb\sum_{i<k}\|e_{i+1}-e_i\|^2 .
 \end{aligned}
\]
\end{small}
Combining these relations bounds the increase in the expected squared difference by \(kc(1+b)(h/L)^2\sigma^2\). An ordinary prefix contributes \(n(h/L)^2\sigma^2\) by using \(c=1\). Summing and using \(L\)-smoothness gives
\begin{small}
\[
\begin{aligned}
 \mathbb E\|\nabla f(\widehat y_m)-\nabla f(y_m)\|
 &\le L\sqrt{\mathbb E\|\widehat y_m-y_m\|^2}\\
 &\le h\sigma\sqrt R.
 \end{aligned}
\]
\end{small}
The triangle inequality and~\eqref{eq:periodic-bounds} prove~\eqref{eq:chain-noisy-gradient}. Since the exact oracle satisfies the variance bound, Lemma~\ref{lem:record} gives a lower bound of \(LD/(1+hN+2-h)\) for every output rule. Comparing with~\eqref{eq:chain-noisy-gradient} gives~\eqref{ap:noisewindow}.
\end{proof}

\paragraph{Specialization to the prescribed schedules.}
For the arbitrary-period rule, \(b=k(c_{h,k}-1)=B_h/(5\sqrt{k})\). With \(r\) cycles we have \(R=n_h+rkc_{h,k}(1+b)\) and \(A_r=rb\). The right-hand side of~\eqref{ap:noisewindow} is positive for \(r>5\sqrt{k}\).
For Theorem~\ref{thm:general} we have \(b_j\le B_h/2\), so the perturbation bound applies to its entire coefficient interval. With \(c_j=c_h\), the numerator of~\eqref{ap:noisewindow} is positive from the third pair after warm-up. For the immediate schedule of Section~\ref{sec:separation} we have \(h=1\), \(c=6/5\), \(b=2/5\), \(S_m=6N/5\) and \(R=42N/25\). For even \(N=2m\ge6\) we obtain
\begin{small}
\[
\mathbb E\|\nabla f(\widehat y_m)\|\le\frac{LD}{1+6N/5}+\frac{\sqrt{42N}}5\,\sigma.
\]
\end{small}
A sufficient condition for strict separation is
\begin{small}
\[
 \frac{\sigma}{LD}<\frac{5(N-5)}{\sqrt{42N}(N+2)(5+6N)}.
\]
\end{small}
The right-hand side is asymptotic to \(5N^{-3/2}/(6\sqrt{42})\). The deterministic margin is of order \(N^{-1}\), while the noise term in the bound grows as \(\sqrt N\,\sigma\).

\subsubsection*{Noise amplification at fixed variance}\label{pf:noise-example}
Consider $f(x)=\lambda x^2/2$ with centered independent identically
distributed additive errors of positive variance. Write
$\rho:=(1-\eta\lambda)^k$ for the ordinary block multiplier and $v$ for
its fresh noise variance. Extrapolation changes these to
$r:=1-c+c\rho$ and $c^2v$. If $|\rho|,|r|<1$, the ratio of stationary
mean squared gradients of the two schemes, at the same step and period, is
\begin{small}
\[
 \frac{c^2v/(1-r^2)}{v/(1-\rho^2)}
 =\frac{c(1+\rho)}{2-c+c\rho}>1~~(c>1).
\]
\end{small}
Indeed, if $\xi_i$ denotes a scalar noise sample, the ordinary block adds $-\eta\sum_{i=1}^k(1-\eta\lambda)^{k-i}\xi_i$ to $\rho x$. The extrapolated block multiplies this whole sum by $c$. The second moments therefore obey the recursions $V^+=\rho^2V+v$ and $V^+=r^2V+c^2v$, respectively. The comparison follows by solving the two scalar fixed-point equations and using $1-r=c(1-\rho)$.

For \(\lambda=L\), \(\eta=1/L\), \(k=2\), \(c=6/5\) and Gaussian errors of variance \(\sigma^2>0\), the SGD endpoint is \(-\xi_{2t+2}/L\). Feedback gives \(y_{t+1}=-y_t/5-(6/5)\xi_{2t+2}/L\). The stationary gradients are centered Gaussians with variance ratio \(3/2\), so the ratio of expected norms is \(\sqrt{3/2}\).

\clearpage
\appsection{Numerical experiments}\label{app:numerics}
Appendices~\ref{app:standard-pep} and~\ref{app:finite} give the numerical estimates and finite-budget bounds in Figure~\ref{fig:mechanism}. Appendices~\ref{sec:finite} and~\ref{app:launch} examine other step sizes. Appendix~\ref{app:tasks} describes the paired comparisons in Tables~\ref{tab:period} and~\ref{tab:crossings}. Appendix~\ref{app:empirical} examines feedback with stochastic gradients.

\appsubsection{Performance estimation}\label{app:standard-pep}
\paragraph{Formulation.}
For a fixed schedule, the query points and output are linear combinations of \(x_0\) and the gradients. We set \(L=1\), \(x_\star=0\) and \(f_\star=0\), and express gradient norms in units of \(LD\). The performance estimation problem (PEP) uses the Gram matrix of \(x_0/(1+hN)\), the \(N\) queried gradients and the gradient at the output. The output gradient enters the performance measure and the interpolation constraints. For every ordered pair of distinct points among the queries, output and minimizer, smooth convex interpolation \citep{DT,THG} requires
\begin{small}
\[
 f_i-f_j-\langle g_j,x_i-x_j\rangle\ge \tfrac12\|g_i-g_j\|^2 .
\]
\end{small}
We impose positive semidefiniteness on the Gram matrix and leave its rank unrestricted, allowing arbitrary dimension.

By homogeneity, we can normalize the output gradient norm to one and minimize \(\|x_0\|^2/(1+hN)^2\). If \(p\) denotes the optimal value, the normalized worst-case gradient norm and the corresponding gain are
\begin{small}
\[
 W_{\rm PEP}:=\frac{1}{(1+hN)\sqrt p},~~
 G:=\frac{1/W_{\rm PEP}-1-hN}{h}.
\]
\end{small}
At budgets satisfying~\eqref{eq:gd-baseline}, we estimate \(G\) from the primal objective returned by Clarabel \citep{clarabel} through CVXPY. We set the feasibility and duality-gap tolerances (absolute and relative) to \(10^{-9}\) and include solutions reported at reduced accuracy.

\paragraph{Optimizing a single terminal coefficient.}
At \(h=1\), the one-dimensional optimum \(e_N\) solves \(e_N(N+1+e_N)=N\). Table~\ref{tab:terminal-search} compares it with a numerical search in unrestricted dimension. We first evaluate the coefficient at the Huber endpoint \(a_N\) in the parameterization \(\alpha=N(c-1)\). We then minimize the negative estimated gain over
\begin{small}
\[
 \left[a_N,\ \min\!\left\{0.999,\frac{N}{N+1+a_N}\right\}\right].
\]
\end{small}
Below \(a_N\) the gain equals \(\alpha\). Above \(N/(N+1+a_N)\), the quadratic \(x^2/2\) gives an output gradient magnitude of \(\alpha/N\) from \(x_0=1\), ruling out any improvement over \(a_N\). The cutoff \(0.999\) is inactive at all five budgets. We use SciPy's bounded scalar minimizer with absolute tolerance \(3\times10^{-5}\) and at most 25 iterations, retaining the largest gain found, including the initial evaluation.

\begin{table}[htbp]
\centering
\caption{Terminal gains for Figure~\ref{fig:mechanism}(a) at \(h=1\). We compare the scalar optimum \(e_N\), the best parameter \(\widehat\alpha\) and estimated gain \(\widehat G\) from the search, and the Huber endpoint \(a_N\). A dagger denotes reduced solver accuracy.}
\label{tab:terminal-search}
\small\setlength{\tabcolsep}{3pt}
\begin{tabular*}{\linewidth}{@{\extracolsep{\fill}}ccccc@{}}
\toprule
\(N\) & \(e_N\) & \(\widehat\alpha\) & \(\widehat G\) & \(a_N\)\\
\midrule
 2 & 0.5616 & 0.4425 & \(0.4407\) & 0.4391\\
 5 & 0.7417 & 0.4749 & \(0.4702^\dagger\) & 0.4658\\
10 & 0.8443 & 0.4809 & \(0.4761^\dagger\) & 0.4715\\
20 & 0.9127 & 0.4709 & \(0.4673\) & 0.4637\\
40 & 0.9534 & 0.4515 & \(0.4495^\dagger\) & 0.4472\\
\bottomrule
\end{tabular*}
\end{table}

The solver reported reduced accuracy in 40 of the 73 evaluations. Across all evaluations the minimum interpolation slack exceeded \(-1.75\times10^{-8}\) and the minimum Gram eigenvalue exceeded \(-2.46\times10^{-7}\). The estimated gain exceeded \(a_N\) by \(0.0016\) to \(0.0046\) steps at the precision shown in Table~\ref{tab:terminal-search}.

\paragraph{Extrapolating the last pair or every pair.}
\leavevmode\phantomsection\label{pf:pair-pep}For Figure~\ref{fig:mechanism}(b), we fix \(h=1\) and use \(c=6/5\) at budgets \(N=2,4,6,8\). In the last-pair control, the coefficient is one on every earlier pair. With feedback we use \(6/5\) after every pair. At \(N=2\) the schedules coincide, leaving seven distinct programs. The maximum absolute discrepancy from the respective gains \(2/5\) and \(N/5\) in Theorem~\ref{thm:additive} was below \(2.1\times10^{-7}\) equivalent steps. Of the seven problems, the solver reported reduced accuracy for feedback at \(N=8\).

\appsubsection{Terminal gains at large budgets}\label{app:finite}
Figure~\ref{fig:mechanism}(a) brackets the gain from optimizing over all \(c\ge1\). Table~\ref{tab:finite} uses the same bounds to compare this optimum with the gain that can be accumulated across blocks.

\begin{proposition}[Finite-budget bounds at \(h=1\)]
\label{prop:finite}
For every row of Table~\ref{tab:finite}, in each dimension \(d\ge2\) and in unrestricted dimension,
\begin{small}
\[
\begin{gathered}
 L_N\le a_N\le E_{N,d}(1)\le U_N,\\
 0\le E_{N,d}(1)-a_N\le U_N-L_N.
\end{gathered}
\]
\end{small}
The optimal gain decreases strictly across these six budgets. For a block of length \(k=N\) with coefficient \(1+a_k/k\), the fraction of the optimal terminal gain retained under feedback is at least \(L_k/U_k\).
\end{proposition}

\begin{table}[htbp]
\centering
\caption{Bounds on the optimal gain over \(c\ge1\). The width is \(U_N-L_N\), the share is \(100L_N/U_N\) rounded down, and \(J\) counts closed subintervals of \([U_N,1]\).}
\label{tab:finite}
\footnotesize\setlength{\tabcolsep}{1.6pt}
\begin{tabular*}{\linewidth}{@{\extracolsep{\fill}}cccccc@{}}
\toprule
\(N\) & \(L_N\) & \(U_N\) & Width & Share & \(J\)\\
\midrule
        \(100\) & 0.42029084 & 0.449740 & 0.02944916 & 93.45\% & 548\\
        \(320\) & 0.38695203 & 0.396775 & 0.00982297 & 97.52\% & 268\\
    \(10^3\) & 0.35885206 & 0.362215 & 0.00336294 & 99.07\% & 219\\
    \(10^4\) & 0.31544889 & 0.315832 & 0.00038311 & 99.87\% & 109\\
    \(10^5\) & 0.28445547 & 0.284500 & 0.00004453 & 99.984\% & 48\\
    \(10^6\) & 0.26109217 & 0.261098 & 0.00000583 & 99.997\% & 31\\
\bottomrule
\end{tabular*}
\end{table}

\begin{proof}
At \(h=1\), write \(G(c):=1/W_{N,1,d}(c)-(N+1)\) and \(\alpha=N(c-1)\). We enclose the unique root of \(A_N(\alpha)H_N(\alpha)=1\) between \(L_N\) and \(L_N+10^{-8}\) by verifying the signs at both endpoints. Lemma~\ref{lem:huber} gives \(G(1+a_N/N)=a_N\), proving the lower bound.

For \(0\le\alpha\le U_N\), the Huber instance gives \(G(c)\le\alpha\le U_N\). For \(\alpha\ge 1\), the quadratic \(x^2/2\) started at \(x_0=1\) gives \(W_{N,1,d}(c)\ge\alpha/N\ge 1/N\), so \(G(c)\le-1\). It remains to cover the closed interval \([U_N,1]\). On each subinterval we choose a single amplitude \(s>0\) for the planar construction in Appendix~\ref{app:terminal}. For every coefficient in that subinterval, the construction gives an instance with unit output gradient norm and initial distance at most \(N+1+U_N\). The instance may vary with the coefficient. Rescaling to unit initial distance gives \(G(c)\le U_N\).

\paragraph{Conditions on the amplitude.}
Set \(\delta:=\alpha/N\), \(c:=1+\delta\), \(T:=N+1+\alpha\), and \(d_j:=(2j+1)T-2j(j+1)\). We use the quantities
\begin{small}
\[
\begin{aligned}
 H &:= \sum_{j=0}^{N-1}\frac{T}{d_j}, &
 A &:= \alpha^2+\frac{\alpha(1+\alpha)^2}{N},\\
 Q &:= \frac{c(H^{-1}-A)}{(1+\alpha)^2}, &
 B &:= \frac{c^2-Q}{2cT}.
\end{aligned}
\]
\end{small}
The endpoints in~\eqref{tt:global-endpoints} are
\begin{small}
\[
\begin{aligned}
 u_0&=\frac cT+\frac{1-1/T}{(1+\alpha)H},\\
 u_{N-1}&=\frac{\delta+(\alpha+2)/(d_{N-1}H)}{1+\alpha}.
\end{aligned}
\]
\end{small}
With \(\gamma=11/10\), the sufficient conditions in \eqref{tt:global-amplitude} become
\begin{small}
\[
\begin{gathered}
 \gamma s(c/T)u_0<1,~~ \frac{\gamma sB}{N}\le 1-\frac1\gamma,\\
 \gamma\delta sB\,u_{N-1}<\frac{\alpha+2}{d_{N-1}H}.
\end{gathered}
\]
\end{small}
Under these conditions, \eqref{tt:global-distance} bounds the squared initial distance by \(T^2+sQ+s^2c^2B^2\). We require this expression to be at most \((N+1+U_N)^2\) throughout the subinterval.

\paragraph{Rational verification.}
Write \(\lfloor x\rfloor_m\) and \(\lceil x\rceil_m\) for rounding down and up to the mesh \(m=10^{-24}\). For a rational argument \(a\), compute the sum defining \(H_N(a)\) by rounding each term down with integer arithmetic. Denote the result by \(\underline H(a)\). Then \(\overline H(a)=\underline H(a)+Nm\) is an upper bound. We use these two bounds for the root test above. On a closed subinterval \([\ell,r]\), the sum is nonincreasing, so
\begin{small}
\[
 H_-=\underline H(r)\le H_N(\alpha)\le \overline H(\ell)=H_+.
\]
\end{small}
Subscripts \(-\) and \(+\) on \(c,T,A,d_{N-1}\) denote evaluation at \(\ell\) and \(r\), respectively. Write \(d_-=d_{N-1}(\ell)\), \(d_+=d_{N-1}(r)\), using \(d_{N-1}(\alpha)=(3+2\alpha)N-(1+\alpha)\).

First require \(\nu:=1/H_- - A_-<0\). With this sign, outward bounds for \(Q,B\) and the endpoint terms are
\begin{small}
\[
\begin{aligned}
 \overline Q&:=\left\lceil \frac{c_-\nu}{(1+r)^2}\right\rceil_m,\\
 \overline B&:=\left\lceil
 \frac{c_++\max\{0,A_+-1/H_+\}/(1+\ell)^2}{2T_-}\right\rceil_m,\\
 \overline u_0&:=\left\lceil\frac{c_+}{T_-}+
 \frac{1-1/T_+}{(1+\ell)H_-}\right\rceil_m,\\
 \overline u_{N-1}&:=\left\lceil
 \frac{r/N+(r+2)/(d_-H_-)}{1+\ell}\right\rceil_m,\\
 \overline P&:=\left\lceil\frac{c_+\overline u_0}{T_-}\right\rceil_m,~~
 \underline J:=\left\lfloor\frac{\ell+2}{d_+H_+}\right\rfloor_m .
\end{aligned}
\]
\end{small}
For example, \(1/H-A\le\nu<0\), and \(c/(1+\alpha)^2\ge c_-/(1+r)^2\). Their product is at most \(\overline Q\). For \(\overline B\) we first cancel the factor of \(c\) in \(Q/(2cT)\) and then bound each positive term separately. We choose
\begin{small}
\[
\begin{aligned}
 s_{\max}&:=\min\left\{\frac{1}{\gamma\overline P},\
 \frac{(1-1/\gamma)N}{\gamma\overline B},\
 \frac{N\underline J}{\gamma r\overline B\,\overline u_{N-1}}\right\},\\
 \overline C&:=\left\lceil(c_+\overline B)^2\right\rceil_m,\\
 s&:=\left\lfloor\min\left\{(1-10^{-9})s_{\max},\
 -\frac{\overline Q}{2\overline C}\right\}\right\rfloor_m .
\end{aligned}
\]
\end{small}
The factor \(1-10^{-9}\) preserves the strict inequalities. We accept the subinterval only if \(s>0\) and
\begin{small}
\[
 (r-U_N)\bigl[2(N+1)+r+U_N\bigr]+s\overline Q+s^2\overline C\le 0.
\]
\end{small}
The left side bounds the excess squared distance uniformly over the subinterval. If any test fails, we bisect and test both closed halves. All arithmetic after the directed rounding uses rational numbers. Starting from \([U_N,1]\) in each row, the procedure verified \(1{,}223\) subintervals in total, with at most 20 successive bisections. This proves the upper bounds. Each successive \(U_N\) is smaller than the preceding \(L_N\), giving the claimed ordering. Theorem~\ref{thm:additive} gives the block gain \(a_k\), so its ratio to \(E_{k,d}(1)\) is at least \(L_k/U_k\).
\end{proof}

\appsubsection{Finite budgets at general step sizes}\label{sec:finite}
For fixed \(h\) and \(N\), we test whether a given coefficient attains the Huber bound in~\eqref{eq:huber-bound}. The test reduces to a matrix inequality whose size depends on the number of final gradients we retain.

\paragraph{A comparison at the last ordinary prefix.}
Return to $F=hf$ and the notation of Appendix~\ref{sec:tail}. Use $1\le m<N$, $t:=N-m$, $T:=N+\alpha+\lambda$, $\delta:=\alpha/N$, $\tau:=T\delta$, $q:=\nabla F(z_c)$ and $Y:=w+\sum_{j=1}^m u_j$. Then $x_t=z_c+(m+\alpha)q+Y$. Expanding $\Psi_t$ gives
\begin{small}
\begin{equation}\label{ap:finpot}
 \Psi_t(x_t)-T^2\|q\|^2\ge2T\langle q,Y\rangle+t(t+\lambda)G_m .
\end{equation}
\end{small}
Indeed, the difference of the two sides equals
\begin{small}
\[
\begin{aligned}
 &\|z_c-\lambda q+Y\|^2\\
 &~+2(m+\alpha+\lambda)(\langle q,z_c\rangle-\lambda\|q\|^2)\\
 &~+2t\left(F_t-\langle q,x_t-z_c\rangle-\tfrac\lambda2\|q\|^2\right),
\end{aligned}
\]
\end{small}
which is nonnegative by cocoercivity, convexity and $F(z_c)\ge\lambda\|q\|^2/2$.
\paragraph{Weights.}
Apply Appendix~\ref{sec:history} with $n=t$ and a separate prefix length $p<t$. For $\lambda\ge1$ take $p=0$ and $k_i=2i+\lambda$. Otherwise choose $H=2/(\lambda+1/2)$ and an integer $p>\gamma+1$ with $(H-1)^p(1+pH)<1$. Then $h<H<\bar h_p$. We can decrease the prefix weight to $\eta=\lambda-1/H$ and use $k_i=\eta$ for $i<p$, $k_i=2i+\lambda-\gamma$ for $i\ge p$. Indeed the discarded coefficient of $W_p$ is $p(p+\lambda-1-\gamma-\eta)\ge0$ even with this smaller prefix weight.

\paragraph{Scalar reduction.}
Form $D_i$ from the suffix weights of Appendix~\ref{sec:history} using $v_i=k_i$ and write $n_i:=t-i$, $A_t:=\sum_{i<t}(g_i-g_t)$, $X_t:=\|x_0\|^2-\Psi_t(x_t)\ge R_t$. If $D_i':=D_i-\tau n_i(n_i-1)>0$ for all $i<t$, the variance identity and weighted Cauchy--Schwarz give
\begin{small}
\[
\begin{gathered}
 X_t-\tau\sum_{i<t}\|g_i-g_t\|^2\ge Q_A\|A_t\|^2,\\
 Q_A:=\left(t^2\sum_{i<t}\frac1{D_i'}\right)^{-1}-\frac{\tau}{t}.
\end{gathered}
\]
\end{small}
Write \(A:=A_t\) and \(w:=\delta(A+t u_m+\sum_{j=1}^m u_j)\). For probability weights \(\omega_j\) on \(1,\ldots,m\), set
\begin{small}
\[
\begin{aligned}
 Z_j &:= w+\sum_{k<j}u_k,\\
 J_j&:=\frac{(2\lambda+j+\alpha-2)\|u_j\|^2-2\ip{u_j}{Z_j}}{j+\alpha},\\
 b_j&:=[t(t+\lambda)+\tau t]\omega_j+T(1+\delta).
\end{aligned}
\]
\end{small}
By~\eqref{eq:reverse}, \(G_j\ge J_j\). In~\eqref{ap:finpot}, expand \(2\ip{q}{Y}\), use \(G_j\ge G_m\) for \(j>m\), and then apply \(G_m\ge\sum_{j=1}^m\omega_j J_j\). Combining these inequalities with
\begin{small}
\[
 \sum_{j>m}\|u_j\|^2=\sum_{i<t}\|g_i-g_t\|^2+2\ip{A}{u_m}+t\|u_m\|^2
\]
\end{small}
gives
\begin{small}
\begin{equation}\label{eq:finite}
\begin{aligned}
 &\|x_0\|^2-T^2\|q\|^2\\
 &~\ge Q_A\|A\|^2+\sum_{j=1}^m b_jJ_j\\
 &~~ -T(1+\delta)\sum_{j=1}^m\|u_j\|^2\\
 &~~ -\tau\left(t\|u_m\|^2+2\ip{A}{u_m}\right).
\end{aligned}
\end{equation}
\end{small}
The right side is a sum over coordinates of the same quadratic form in $m+1$ scalar variables. Positive semidefiniteness therefore suffices for exact equality $W_{N,h,d}(1+\alpha/N)=1/(1+hN+h\alpha)$ in every dimension.

\paragraph{Finite examples.}
Table~\ref{tab:certgen} gives values of $\alpha$ at which the preceding sufficient test passes. The coefficient is $1+\alpha/N$ in every entry. For $h<1$ we set $\omega_j$ proportional to $j(1-h)^{j-1}$. Otherwise $m=1$.
\begin{table}[htbp]
\centering
\caption{Certified gains \(\alpha\) in GD steps. The prefix and tail lengths are \(p\) and \(m\). Each entry gives a lower bound on the optimal terminal gain for that budget.}
\label{tab:certgen}
\small\setlength{\tabcolsep}{2.1pt}
\begin{tabular*}{\linewidth}{@{\extracolsep{\fill}}cccccc@{}}
\toprule
$h$ & $p$ & $m$ & $N=10^4$ & $N=10^5$ & $N=10^6$\\
\midrule
$0.5$ & 0 & 2 & 0.57522635 & 0.52717955 & 0.48885048\\
$1$ & 0 & 1 & 0.2607476 & 0.24247772 & 0.22747514\\
$1.221$ & 3 & 1 & 0.096821454 & 0.095774957 & 0.094714005\\
$1.5$ & 8 & 1 & 0.038711988 & 0.038571469 & 0.038420279\\
$1.9$ & 101 & 1 & 0.0022744622 & 0.0022773998 & 0.0022774679\\
\bottomrule
\end{tabular*}
\end{table}

Every displayed decimal was treated as an exact rational. Each positive $t^2/D_i'$ was rounded upward to a multiple of $2^{-80}$ by integer division. This yields a lower bound on $Q_A$. Using that bound, all rational $LDL^\top$ pivots of the matrix of~\eqref{eq:finite} divided by $N^2$ in coordinates $(A/N,u_1,\ldots,u_m)$ were positive.

\paragraph{Checks of the planar construction.}
We evaluated 24 planar instances at \(h\in\{0.5,0.8,1,1.221,1.5,1.9\}\), \(N\in\{10^4,10^5\}\) and \(\alpha\sqrt{\log N}/C_h\in\{2,2.5\}\). For each instance \(Q<0\), and we took \(s=2.5N\alpha/(-Q)\). We checked positivity, slope ordering, edge orthogonality and the strict distance inequality in floating point. The largest absolute residual in the normalized edge equations \(p_i-p_{i+1}+sT_i\Delta u_i=0\) was below \(1.4\times10^{-15}\). The smallest distance margin \(N+\lambda-\|x_0\|\) exceeded \(0.0338\).

\appsubsection{Additivity and warm-up}\label{app:launch}
\paragraph{Schedules.}
At each of the seven step sizes in Table~\ref{tab:launch-pep}, we evaluate GD at \(h/L\) and the seven extrapolation schedules in Table~\ref{tab:task-ablation} at \(N\in\{2,n_h,n_h+2,n_h+6\}\). We merge repeated budgets and solve a single PEP for schedules that coincide at the same \(h,N\). This gives 24 step-size and budget combinations and 113 distinct semidefinite programs. The solver reported reduced accuracy in 17 cases. The largest absolute gap between the scaled primal and dual objectives was below \(2.04\times10^{-9}\). The smallest interpolation slack and Gram eigenvalue were above \(-2.79\times10^{-9}\) and \(-6.18\times10^{-9}\), respectively.

\paragraph{Warm-up and cycle endpoints.}
\leavevmode\phantomsection\label{pf:warmup-pep}For the two-step rule with coefficient \(c_h\), we compare the PEP estimate with \(1/(1+hn_h+2hrc_h)\) at \(r=0,1,3\). The largest relative discrepancy over these 21 cases was below \(1.39\times10^{-7}\). At each step size, the estimate after the first cycle was below the GD value at the same budget. After the third cycle it was below \(W_{\mathrm{rec}}=1/[1+hN+(2-h)]\), the normalized lower bound in Lemma~\ref{lem:record} for deterministic postprocessing of the original GD record. At \(h=1.5\), the estimated ratios to GD at \(N=2,4,8\) were \(1.0000,0.9655,0.9455\) for the prescribed rule and \(1.2000,0.9333,0.9286\) for immediate feedback.

\paragraph{Varying the coefficients.}
At \(N=n_h+6\) we compare four schedules with the same warm-up. Put \(c':=1+(c_h-1)/2\). For the three subsequent pairs, the four respective choices of \((c_1,c_2,c_3)\) are
\begin{small}
\[
 (1,1,c_h),~ (1,c_h,c_h),~
 (c_h,c_h,c_h),~ (c',c',c').
\]
\end{small}
For a normalized worst-case gradient norm estimate \(\widehat W\), we express the estimated gain in units of the bound \(B_h\) of~\eqref{eq:record-cap}. The estimate and prediction are
\begin{small}
\[
  \frac{\widehat G}{B_h}=\frac{1/\widehat W-1-hN}{2-h},
  ~~
  \frac{A_3}{B_h}=\frac{2}{B_h}\sum_{j=1}^3(c_j-1).
\]
\end{small}
The four predictions are \(0.5,1,1.5,0.75\). The last column of Table~\ref{tab:launch-pep} gives the maximum absolute discrepancy at each \(h\). The solver reported reduced accuracy in six of these 28 problems. The largest discrepancy, \(8.396\times10^{-5}\) to four significant digits, occurred at \(h=1.9\) for \((1,c_h,c_h)\). At larger \(h\), taking the reciprocal of a small \(\widehat W\) and normalizing by \(2-h\) magnifies the effect of solver error.

\begin{table}[htbp]
\centering
\caption{Feedback at \(N=n_h+6\). The columns \(\widehat W_{\mathrm{fb}}\) and margin \(1-\widehat W_{\mathrm{fb}}/W_{\mathrm{rec}}\) refer to three cycles with \(c_h\) after warm-up. The last column covers all four coefficient schedules.}
\label{tab:launch-pep}
\small\setlength{\tabcolsep}{2.7pt}
\begin{tabular*}{\linewidth}{@{\extracolsep{\fill}}cccccc@{}}
\toprule
\(h\) & \(n_h\) & \(N\) & \(\widehat W_{\mathrm{fb}}\) & Margin & Max.\ error\\
\midrule
0.5   &  2 &  8 & 0.137931 & 10.345\% & \(3.37\times10^{-8}\)\\
1     &  2 &  8 & 0.095238 &  4.762\% & \(2.81\times10^{-7}\)\\
1.221 &  2 &  8 & 0.083777 &  3.263\% & \(1.71\times10^{-7}\)\\
1.5   &  2 &  8 & 0.072727 &  1.818\% & \(7.54\times10^{-7}\)\\
1.6   &  4 & 10 & 0.056818 &  1.136\% & \(2.57\times10^{-6}\)\\
1.75  & 12 & 18 & 0.030418 &  0.380\% & \(9.66\times10^{-6}\)\\
1.9   & 42 & 48 & 0.010828 &  0.054\% & \(8.396\times10^{-5}\)\\
\bottomrule
\end{tabular*}
\end{table}

\paragraph{Short-horizon counterexamples.}
Two individual objectives illustrate the roles of the starting time and the coefficient. Set \(L=D=x_0=1\) on the line and \(0<h\le3/2\), so \(n_h=2\). For immediate feedback on \(\phi_q\) with \(q=1/(1+h)\), the first two GD steps reach \(q\) and \((1-h)q\). Using \(c_h\) moves the output to \(-hq/2\), inside the quadratic region. The ratio of its gradient norm to the two-call GD worst case is \(\frac{h(1+2h)}{2(1+h)}.\)
This exceeds one for \(h>(1+\sqrt{17})/4\) in the stated range and equals \(1.2\) at \(h=3/2\).

Now keep the warm-up but double the increment, using \(c'=1+2(c_h-1)\). On \(f(x)=x^2/2\) the initial two steps reach \((1-h)^2\), and the first active pair multiplies this value by \(1-c'h(2-h)=h^2/2-1\). At \(h=1/4\), the ratio to the four-call GD worst case is \((1+4h)(1-h)^2\lvert 1-h^2/2\rvert=279/256>1 .\)
Thus either change can cost the early improvement on an individual smooth convex example.

\appsubsection{Period length and gradient calls}\label{app:tasks}
We use the same objectives for the fixed-budget comparison in Table~\ref{tab:period} and the first-crossing comparison in Table~\ref{tab:crossings}. In both experiments the warm-up consists of \(n_h\) ordinary steps of size \(h/L\), except when we vary the starting time explicitly.

\paragraph{Objectives.}
We use the Wisconsin breast cancer, diabetes and handwritten digits datasets from scikit-learn \citep{scikit} for binary logistic, ridge and softmax regression, respectively. For each task, seeds 0 through 4 define five random \(80\%\) subsets, stratified by class for classification. We reuse the subsets across methods and step sizes. Within each subset we center and scale each nonconstant feature to unit variance, set constant features to zero and standardize the response for ridge regression. We fit without an intercept, initialize all parameters at zero and evaluate the full gradient on the subset defining the objective.

Let \(X\) have rows \(x_i^\top\) and responses \(y_i\), for \(i=1,\ldots,n\). We minimize the mean loss plus \(\lambda\|w\|^2/2\), stacking the class weights in \(w\) for softmax regression. With logits \(v:=x_i^\top w\) and \(v_j:=x_i^\top w_j\), the losses and smoothness factors are
\begin{small}
\[
\begin{array}{@{}llc@{}}
\text{Task} & \text{Loss on row }i & b\\[2pt]
\text{Logistic} & \log(1+\exp(v))-y_i v & 1/4\\[2pt]
\text{Ridge} & (v-y_i)^2/2 & 1\\[2pt]
\text{Softmax} & \log\bigl(\sum_j\exp(v_j)\bigr)-v_{y_i} & 1/2 .
\end{array}
\]
\end{small}
We set \(M:=b\lambda_{\max}(X^\top X/n)\), \(\lambda:=M/1000\), and \(L:=M+\lambda\). For softmax, the Hessian with respect to logits is \(\operatorname{diag}(p)-pp^\top\), where \(p\) is the class probability vector. Its maximum absolute row sum is at most \(\max_j 2p_j(1-p_j)\le1/2\), giving the stated bound.

\paragraph{Paired comparisons.}
For the three objectives, the subset sizes are \(455\), \(353\) and \(1{,}437\), respectively. For each subset we use eight values of \(h\), namely \(0.5\), \(1\), \(1.221\), \(1.5\), \(1.6\), \(1.75\), \(1.9\) and \(1.99\).
A setting is a task, subset and step size. We compute the warm-up in~\eqref{eq:warmup} treating each displayed \(h\) as an exact rational. We reuse the same 120 settings across windows and methods.

\paragraph{Varying the period.}
Let \(G_M(N)\) denote the norm of the true gradient at the output of method \(M\) after \(N\) calls. For a period \(k\) and coefficient \(c\), let \(G_{k,c}\) denote this quantity for periodic feedback after warm-up. At \(N=n_h+160\) we measure the percentage reduction
\begin{small}
\[
 R_k(c):=100\left(1-\frac{G_{k,c}(N)}{G_{\rm GD}(N)}\right).
\]
\end{small}
We run \(160/k\) cycles for each \(k\in\{2,4,8,16,32\}\). The first row of Table~\ref{tab:period} uses \(c_{h,k}\) from~\eqref{eq:period-coefficient}, including \(c_{h,2}\) for the shortest period. The second row uses \(c_{h,32}\) for all \(k\). The rows coincide at \(k=32\).

Each cell is a median of 120 reductions. For the paired difference in Section~\ref{sec:experiments}, we instead compute \(\lvert R_2-R_{32}\rvert\) within each setting before taking the median. The median falls from \(1.939\) to \(0.00361\) percentage points when we fix the coefficient. The maximum falls from \(16.395\) to \(0.088\) percentage points.

\begin{figure}[!htb]
\centering
\includegraphics[width=0.85\columnwidth]{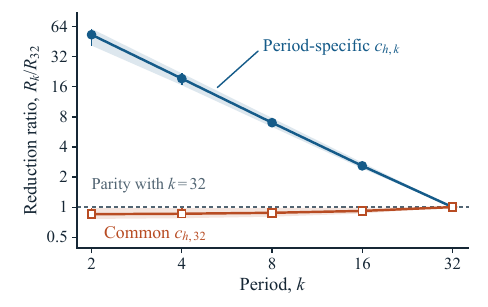}
\caption{Effect of the period within each setting. Each reduction is divided by the reduction at \(k=32\) for the same problem and step size. Markers give the median ratio, with shading from minimum to maximum across 120 settings. The vertical scale is logarithmic. The dashed line denotes equal reductions.}
\label{fig:period-ratio}
\end{figure}

Figure~\ref{fig:period-ratio} compares the periods on a common relative scale. The denominator \(R_{32}\) is positive in every setting. At \(k=2\) the median ratio is \(53.33\) with the prescribed coefficients and \(0.849\) with a common coefficient. In the latter case both periods have the same worst-case guarantee. The small differences in Table~\ref{tab:period} reflect differences between their trajectories on individual objectives.

\paragraph{Targets and first crossings.}
For the remainder of this subsection we use the sharper two-step coefficient \(c_h\) in~\eqref{eq:general-coefficient} unless specified otherwise. With \(W\) even, define \(N_0:=n_h+W\) and the target \(G_{\rm GD}(N_0)\) separately in each setting. For each method \(M\) we record the first even budget at which it reaches the target,
\begin{small}
\[
 \tau_M(W):=\min\{N\in2\mathbb N_0\colon
             G_M(N)\le G_{\rm GD}(N_0)\}.
\]
\end{small}
We evaluate the norms offline, including the initial point, and count only the calls used to generate the iterates. For \(W=40,160\) we continue past \(N_0\) whenever necessary until the method reaches the target. Ordinary GD first reaches it at \(N_0\) throughout. A positive saving \(N_0-\tau_M(W)\) means that \(M\) reached the target earlier than GD.

\paragraph{The first pair saved.}
A cycle advances the guarantee by \(2c_h\) equivalent steps. Matching the worst-case bound after \(W\) ordinary steps beyond the prefix requires \(2rc_h\ge W\). The saving at complete cycles is therefore \(W-2\lceil W/(2c_h)\rceil\). This is at least two exactly when \((W-2)c_h\ge W\). The first such even window is
\begin{small}
\[
 W_1(h)=2\left\lceil\frac{c_h}{c_h-1}\right\rceil
       =2\left\lceil\frac{2+3h}{2-h}\right\rceil .
\]
\end{small}
We evaluate both ceilings in rational arithmetic.

\begin{table}[!htb]
\centering
\caption{First window with a saving of at least two calls. \(W_1\) compares worst-case guarantees. Observed ranges cover the 15 settings per \(h\), with a longer search at \(h=1.99\). The last two columns report median savings against GD at the original windows.}
\label{tab:task-savings}
\small\setlength{\tabcolsep}{1.8pt}
\renewcommand{\arraystretch}{1.12}
\begin{tabular*}{\linewidth}{@{\extracolsep{\fill}}cccccc@{}}
\toprule
 & & \multicolumn{2}{c}{First window} & \multicolumn{2}{c}{Calls saved}\\
\(h\) & \(n_h\) & \(W_1\) & Observed & \(W=40\) & \(W=160\)\\
\midrule
0.5   & 2   & 6    & 4--6    & 18 & 68\\
1     & 2   & 10   & 8--10   & 8 & 32\\
1.221 & 2   & 16   & 12--14  & 4 & 22\\
1.5   & 2   & 26   & 26      & 2 & 12\\
1.6   & 4   & 34   & 34      & 2 & 8\\
1.75  & 12  & 58   & 58      & 0 & 4\\
1.9   & 42  & 154  & 154     & 0 & 2\\
1.99  & 724 & 1594 & 1584--1592 & 0 & 0\\
\bottomrule
\end{tabular*}
\end{table}

We scan every even \(W\) from 2 through 160 on each trajectory. For \(h=1.221\), the first saving occurs at \(W=12\) on all five ridge subsets and at \(W=14\) on the ten classification subsets, ahead of the reference value of 16 (Table~\ref{tab:task-savings}).

Only \(h=1.99\) has \(W_1(h)>160\). For this step size we extend the search for the first saving to \(W_1=1594\), retaining the same subsets and the same 724 warm-up calls. The five ridge problems first save a pair at \(W=1584\) and the ten classification problems at \(W=1592\). At \(W=1594\), all 15 save exactly two calls. The two fixed-window comparisons in Section~\ref{sec:experiments} use the original budgets throughout.

At \(W=40\), all ten differences from \(\Delta_{\mathrm{wc}}(h,W)\) occur at \(h=0.5\), where feedback saves 18 calls instead of 16. At \(W=160\), all 120 savings agree with the reference.

\begin{figure}[!htb]
\centering
\includegraphics[width=0.85\columnwidth]{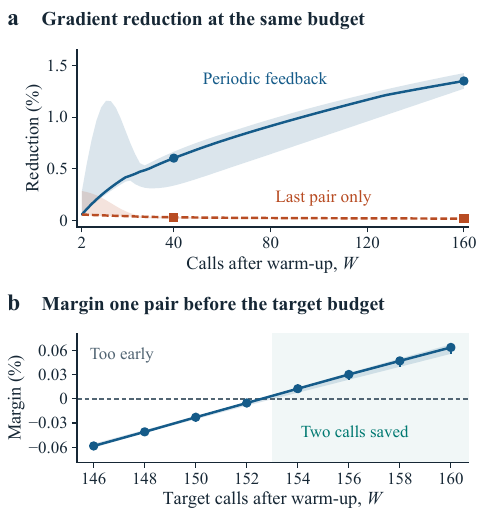}
\caption{The first pair saved at \(h=1.9\). Curves show medians and bands show ranges over the same 15 settings. \textbf{(a)} Gradient norm reductions relative to GD at equal budgets, with markers at \(W=40,160\). \textbf{(b)} The margin \(D_2(W)\) compares feedback two calls earlier with GD at the target budget. All 15 margins change sign between \(W=152\) and \(154\).}
\label{fig:threshold}
\end{figure}

\paragraph{An improvement before a saving.}
For \(h=1.9\) we have \(n_h=42\) and \(c_h=77/76\). To compare the last two eligible checkpoints, define
\begin{small}
\[
 D_s(W):=100\left(1-
 \frac{G_{\rm fb}(n_h+W-s)}{G_{\rm GD}(n_h+W)}\right),
 ~ s\in\{0,2\}.
\]
\end{small}
The same-budget margin \(D_0(W)\) is positive at every measured window in all 15 settings. The last-pair control also lowers the gradient norm at every window, but never reaches a target early. With feedback, \(D_2(W)\) is negative through \(W=152\) and positive from \(154\) through \(160\) (Figure~\ref{fig:threshold}). The first-crossing records show a saving of exactly one pair over these last four windows.

\paragraph{Ablations.}
Put \(j:=n_h/2\). In a start-time comparison we vary the number of ordinary pairs before feedback while keeping \(c_h\) fixed. For the coefficient comparison we retain \(j\) ordinary pairs and replace \(c_h\) by \(1+\gamma(c_h-1)\) for \(\gamma=1/2\) or \(2\). The last-pair control extrapolates only for scoring at each eligible checkpoint after warm-up. Its next query always follows GD. Matched GD switches from \(h/L\) to \(hc_h/L\) after the common prefix.

\begin{table}[!htb]
\centering
\caption{First crossings relative to ordinary GD at \(h/L\). Each triple counts earlier, equal and later crossings for the indicated method. Med.\ is the median number of calls saved. Table~\ref{tab:crossings} uses the prescribed feedback rule as its reference for pairwise comparisons.}
\label{tab:task-ablation}
\small\setlength{\tabcolsep}{1.3pt}
\renewcommand{\arraystretch}{1.13}
\begin{tabular*}{\linewidth}{@{\extracolsep{\fill}}lcccc@{}}
\toprule
Schedule & \(W=40\) & Med. & \(W=160\) & Med.\\
\midrule
After \(j\) pairs & 75/45/0 & 2 & 105/15/0 & 10\\
Last pair only & 0/120/0 & 0 & 0/120/0 & 0\\
Immediate & 75/45/0 & 2 & 105/15/0 & 10\\
After \(\lfloor j/2\rfloor\) pairs & 75/45/0 & 2 & 105/15/0 & 10\\
After \(j+1\) pairs & 75/45/0 & 2 & 105/15/0 & 10\\
Half increment & 45/75/0 & 0 & 90/30/0 & 5\\
Double increment & 85/30/5 & 4 & 105/15/0 & 20\\
\midrule
Matched GD & 75/35/10 & 2 & 105/10/5 & 10\\
\bottomrule
\end{tabular*}
\end{table}

Equal counts against GD can conceal differences in the number of calls saved. The immediate and prescribed starts have identical counts in Table~\ref{tab:task-ablation}. In direct comparisons the immediate start saves one more pair in 15 settings at \(W=40\) and 20 at \(W=160\). The larger increment doubles the median saving at both windows. Its five delays at \(W=40\) occur on ridge regression at \(h=0.5\), where it takes 16 or 18 extra calls. The short-horizon examples in Appendix~\ref{app:launch} illustrate how these changes affect the guarantee.

\paragraph{A spectral comparison on ridge regression.}
For a Hessian eigenvalue \(uL\), the corresponding component of the gradient after warm-up is multiplied over one block by
\begin{small}
\[
 \begin{aligned}
 P_{\rm fb}(u)&=1-c+c(1-hu)^k,\\
 P_{\rm matched}(u)&=(1-hcu)^k.
 \end{aligned}
\]
\end{small}
Indeed the gradient of a quadratic is affine, so it obeys the same affine extrapolation identity as the iterates. Raising \(P_{\rm fb}(u)\) to the power \(160/k\) in each eigendirection and recombining gives an independent evaluation of the ridge norms in Table~\ref{tab:period}. Across both coefficient choices, the relative discrepancy in all 400 ratios to GD was below \(10^{-10}\).

The two multipliers explain how matched GD can differ from feedback despite the identical worst-case values proved in Appendix~\hyperref[pf:matched]{\ref*{app:general}}. With \(h=1.99\), \(k=2\) and \(c=c_h\), the largest eigenvalue gives multipliers \(0.980075\) and \(0.98505625\), respectively. The ratio of these components after 80 pairs is about \(0.667\). The ratios of the full gradient norms across the five ridge subsets range from \(0.668\) to \(0.671\) at \(W=160\). These five subsets account for all five earlier crossings by feedback against matched GD at \(W=160\) in Table~\ref{tab:crossings}. The difference is 54 calls in each case.

The ordering can reverse on other quadratics. For \(k=2\), \(h=3/2\) and \(c=c_h=13/12\), a component with \(u=8/13\) vanishes in one matched pair, while \(P_{\rm fb}(u)=-1/13\). At \(u=1\) the two factors are instead \(P_{\rm fb}(1)=3/16\) and \(P_{\rm matched}(1)=25/64\).

\appsubsection{Feedback with stochastic gradients}\label{app:empirical}
Consider \(f(x)=x^2/2\) with \(x_0=1\). Each query returns \(x+\sigma Z\), with an independent standard normal \(Z\). We use \(c=6/5\) from the first pair and compare feedback at inner step \(h\) with ordinary SGD at \(h\) and at \(ch\). We take \(0<h<2/c\), so all three recursions are stable on this objective.

Write \(q\) for the multiplier of the starting point over one pair, and \(S\sigma^2\) for the stationary mean squared gradient. At \(N=2m\) calls the recursion in Appendix~\ref{app:noise} gives
\begin{small}
\[
  M_N:=\mathbb E\lvert f'(x_N)\rvert^2
       =q^{2m}+(1-q^{2m})S\sigma^2 .
\]
\end{small}
Here \(x_N\) denotes the corresponding method's output. For ordinary SGD at step \(s\in\{h,ch\}\), \(q=(1-s)^2\) and \(S=s/(2-s)\). For feedback the pair adds noise of variance \(c^2h^2[1+(1-h)^2]\sigma^2\), giving
\begin{small}
\[
 \begin{aligned}
 q_{\rm fb}&=1-c+c(1-h)^2,\\
 S_{\rm fb}&=\frac{ch[1+(1-h)^2]}{(2-h)[2-ch(2-h)]}.
 \end{aligned}
\]
\end{small}

\begin{figure}[!htb]
\centering
\includegraphics[width=0.85\columnwidth]{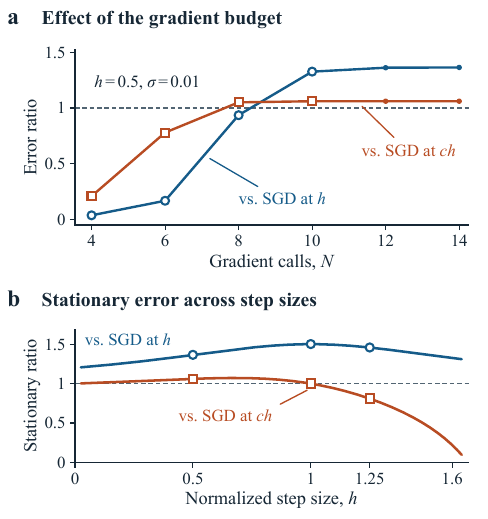}
\caption{Mean squared gradient under feedback divided by that of SGD at \(h\) (circles) or \(ch\) (squares). Values below one favor feedback. \textbf{(a)} Lines join the exact ratios at even budgets. \textbf{(b)} Curves give the stationary ratios. Open markers show paired Monte Carlo estimates at \(\sigma=0.01\), using the indicated budgets in (a) and 40 calls in (b).}
\label{fig:noise-control}
\end{figure}

At \(h=1/2\), feedback has \(q_{\rm fb}=1/10\), smaller than \(1/4\) and \(4/25\) for the two SGD controls. Its stationary factor \(5/11\) exceeds both \(1/3\) and \(3/7\). At \(\sigma=0.01\), the faster decay of the initial error gives feedback a smaller \(M_N\) than either control at six calls. Its advantage disappears at eight calls against the larger step and at ten against the original step (Figure~\ref{fig:noise-control}(a)). At a fixed budget of six calls, equality occurs at \(\sigma\approx0.02464\) and \(0.04477\), respectively.

The stationary comparison with the larger step depends on \(h\). Direct substitution gives
\begin{small}
\[
 \frac{S_{\rm fb}}{S_{\rm SGD}(ch)}-1
 =\frac{2h(1-h)(c-1)}{(2-h)[2-ch(2-h)]}.
\]
\end{small}
The ratio is \(35/33\), \(1\) and \(17/21\) at \(h=1/2,1,5/4\), respectively. Relative to SGD at the original step, feedback increases the stationary error throughout the range in Figure~\ref{fig:noise-control}(b), as predicted in Appendix~\ref{app:noise}. For the Monte Carlo estimates in Figure~\ref{fig:noise-control}, we use \(2^{20}\) independent Gaussian paths (seed 20261212), sharing the same draws across methods within a path. Each marker is a ratio of sample means of squared gradients. The relative standard error of each mean is below \(0.14\%\).

\end{document}